\documentclass{article}
\usepackage[preprint,nonatbib]{neurips_2026}
\usepackage[T1]{fontenc}
\usepackage{textcomp}
\usepackage{amsmath,amssymb}
\usepackage{array,booktabs,longtable}
\usepackage{float,needspace,fvextra}
\usepackage{tikz}
\usetikzlibrary{arrows.meta,positioning}
\tikzset{
 flow step/.style={draw=black!45,fill=black!3,rounded corners=2pt,text width=.19\linewidth,minimum height=36pt,inner sep=3pt,align=center,font=\small},
 flow update/.style={flow step,draw=blue!55!black,fill=blue!5},
 flow arrow/.style={-{Stealth[length=4pt]},draw=black!70,semithick}
}

\usepackage[protrusion=false]{microtype}
\usepackage{xurl}
\usepackage[hidelinks]{hyperref}
\input{glyphtounicode}
\pdfglyphtounicode{summationdisplay}{2211}
\pdfglyphtounicode{summationtext}{2211}
\newlength{\tablecontentwidth}

\DefineVerbatimEnvironment{Prompt}{Verbatim}{fontsize=\small,breaklines=true,breaksymbolleft={},samepage=false}
\makeatletter
\renewcommand{\@noticestring}{Preprint}
\makeatother

\hypersetup{pdfauthor={Maxwell Fung, Arman Omidvar}, pdftitle={How Far Can Associative Learning Take a Pretrained Language Model?}}

\title{How Far Can Associative Learning Take a Pretrained Language Model?}

\author{\textbf{Maxwell Fung}\\
UC Berkeley College of Computing,\\
Data Science, and Society\\
\href{mailto:maxwellfung@berkeley.edu}{\texttt{maxwellfung@berkeley.edu}}
\And
\textbf{Arman Omidvar}\\
UC Berkeley College of Computing,\\
Data Science, and Society\\
\href{mailto:cyclanthaceae@berkeley.edu}{\texttt{cyclanthaceae@berkeley.edu}}}

\begin{document}

\raggedbottom
\frenchspacing

\maketitle

\begin{abstract}
Recent in-place inference-time training methods on Large Language Models (LLMs) have demonstrated improved long-context reading comprehension and basic fact recall. These inference-time training methods update the MLP’s incoming weights as soon as its activations are computed, learning by strengthening associations between concepts in the text, rather than through prediction error. Garcia et al. [2026] also showed that, under suitable conditions, a Transformer MLP can be represented exactly as a Hebbian associative memory. This raises the question: how far can associative learning take an LLM? In this work, we introduce the Hebbian Update, and investigate the extent of new capabilities LLMs can acquire by learning through it. We ran 3 experiments on Qwen2.5-1.5B to investigate this. 1) We invented 512 facts. Qwen performed associative updates as it read each complete fact. Compared to the frozen Qwen accuracy of 0\%, the updated model recalled 98.4\% of newly assigned facts (504 of 512), storing 32 facts at a time. This shows LLMs can reliably learn multiple factual associations at a time through associative learning. But can it teach LLMs more complex, generalized behaviors beyond fact memorization? 2) We test this by inventing new math operators, then we attempt to teach it to the LLM. This differs from fact recall because the model must apply the taught rule to new inputs it never saw during practice. Across nine rule--symbol combinations, accuracy on held-out expressions rose from 3.0\% to 66.5\% after training on solved examples and to 81.0\% after rule-guided training. This shows that LLMs are capable of learning complex, generalized concepts, using inference-time associative updates. 3) Lastly we investigate whether LLMs can recall large bodies of text through only associative learning. Compared to the baseline frozen model which only recalled 1.1\% of tokens across the stories, the updated model could perfectly recite 100\% of stories starting from their titles. A frozen reader answered questions more accurately when given those recitations as context. In matched comparisons, the associative writes reached comparable accuracy at lower update cost. These experiments extend prior work by showing that associative updates can support learning beyond factual recall, achieving performance comparable to AdamW at substantially lower update costs.
\end{abstract}

\section{Introduction}

One respect by which humans are advantaged over language models with fixed weights is our ability to continuously and seamlessly learn from experience [Flesch et al., 2018]. Humans can evaluate information while simultaneously evaluating a rule and internalize that information into memory. It has been established in biological neural networks that inference-time neural activations directly impact local neural plasticity, converting transient knowledge into durable memories. This neurophysical coupling of learning and inference is associated with Hebbian Theory, summarized by the phrase “Neurons that fire together, wire together” [Hebb, 1949, Bliss and Collingridge, 1993].

In language models, on the other hand, inference-time learning, the introduction of new facts during a session, has been limited by context window length. Because model weights are frozen from one session to the next, new knowledge introduced through the context window is not permanently memorized by the language model [Dhingra et al., 2022, Hartvigsen et al., 2023]. Keeping language models current has involved systems like Retrieval, which supplies current information from external memory, or LoRA, which reduces the number of parameters that need to be trained [Lewis et al., 2020, Hu et al., 2022]. Like pre-training, gradient-based update methods such as LoRA involve minimizing prediction errors on masked or next-token sequences. Even with parameter-efficient adapters, this reliance on backpropagation imposes severe memory complexity: retaining intermediate activations, gradients, and optimizer states makes VRAM a primary bottleneck for continual learning.

An LLM interpretability study called Backward Lens by Katz et al. [2024] discovered that backpropagation can be mathematically decomposed into two effects called imprint and shift. They found that for teaching an LLM to recall new facts, shift alone reached comparable performance to backpropagation. MLPs are Hebbians takes this further by showing that, under suitable conditions, a Transformer MLP can be represented exactly as a Hebbian associative memory [Garcia et al., 2026]. This is important because the MLP in transformers is widely known to be the primary memory storage of LLMs [Meng et al., 2022]. Together, these findings motivate a broader hypothesis: if a pretrained model already has the features it needs, associative updates may be enough to teach it a significant quantity of new knowledge and behaviors.

In-Place Test-Time Training also suggested that this shift-only update rule could prove useful in applications such as continual learning, as weights could be updated locally during inference as soon as each activation layer was computed [Feng et al., 2026]. This means that if a shift-only training approach is sufficient for new knowledge and behavior acquisition in LLMs, it could be an efficient substitute for backpropagation for continual learning. If it could reach comparable performance to backpropagation on certain tasks, using inference-time could save significantly on compute and memory. They also ran long-context experiments using these associative updates. They showed that, with further training, these updates help the model better answer follow-up questions about text in its context window.

We build on the literature with 3 primary experiments. Our first experiment builds on Backward Lens by a) teaching an LLM multiple facts concurrently through associative updates, rather than just one and b) testing whether its fact recall is resilient to prompt rewording. Our second experiment tests generalization further, investigating if it can apply associatively taught rules to new inputs it never saw during practice. Our final experiment builds on In-Place Test-Time Training. We test whether an LLM can (a) reconstruct a complete story from memory without the original text in its prompt, (b) recover enough details to answer multiple-choice questions about the story, and (c) do both without additional training to prepare the model for associative updates. Excluding the story from context is necessary as, while the improved reading comprehension in the experiments of Feng et al. could imply memory of the text, it does not explicitly show it. On top of these experiments, we compare the performance of associative updates across different sets of layers and investigate how their compute and memory costs compare with those of backpropagation.

Our experiments aim to quantify what language models can learn without a token prediction objective; internalizing new information simply by associating tokens within a sequence. Rather than using an error signal to strengthen pathways that lead to a target answer, this mechanism operates by directly emphasizing the prompt itself. It is a gradient-free weight perturbation applied to the down-projection matrix of the Transformer’s MLP layers. We refer to this as a “Hebbian Update.” For a given input context, the update extracts the intermediate activation key preceding the target answer token and associates it via an outer product with the target token\textquotesingle{}s embedding, directly strengthening the target associative pathway in a single forward pass without backpropagation or optimizer states. In a secondary study, we apply this mechanism to multiple transformer blocks at once.

Pedagogically, we establish an advantage of the Hebbian Update over low rank learning methods like LoRA by eliminating the low-rank structural bottlenecks of weight updates in favor of updating weights of the entire down projection matrix. While it has been shown that task and behavioral adaptation often occupy a low intrinsic dimension [Aghajanyan et al., 2021], continual factual acquisition is inherently high-rank: unrelated facts are roughly orthogonally associated. These facts cannot be stored indefinitely into a narrow r-dimensional subspace. Empirically, this rank constraint places a soft cap on how much new information LoRA can competently absorb compared to full fine-tuning [Biderman et al., 2024]. To compensate for its restricted degrees of freedom, LoRA introduces high-magnitude updates along intruder dimensions, singular vectors orthogonal to the pretrained weight spectrum, which accumulate under sequential learning and degrade general model capabilities [Shuttleworth et al., 2024]. By operating across the full dimensionality of the down-projection matrix, the Hebbian Update avoids forcing high-rank factual knowledge into a low-rank bottleneck, distributing rank-1 outer product perturbations without introducing high-magnitude updates along intruder dimensions.

Our study evaluates the effectiveness of the Hebbian update on these five questions:

Can it teach an LLM to recall multiple new factual associations after reading a batch of facts only once?

Can it teach an LLM to apply a new generalized rule to unseen inputs after practicing on examples, without the rule in the test prompt?

Can it teach an LLM to remember key details about a story even with the original text removed from its context? How much does asking it to recite the story first improve accuracy?

How does its effectiveness change when it is applied to multiple layers at once?

To achieve similar training performance, how do the compute costs of a Hebbian update compare to backpropagation?

\section{Hebbian Weight Updates}

\textbf{The write.} Let W \ensuremath{\in} \ensuremath{\mathbb{R}}\textasciicircum{}(d\ensuremath{\times}m) be the down-projection in a Transformer MLP. It maps an m-dimensional MLP activation to a d-dimensional vector that is added to the residual stream.

For a fact ending in a known answer token, we read the full statement once. The input to the down-projection at the position just before the answer is the key k\_i. The normalized input embedding of the supplied answer token is the value v\_i. We edit the existing matrix using:

\[W' = W + \eta\cdot\sum_{i=1}^{N}v_i d_i^{T}\]

where d\_i is the processed key and \ensuremath{\eta} controls update strength. The outer product changes each connection according to one component of the key and one component of the value. At a later activation x, the new contribution is \ensuremath{\eta} \ensuremath{\cdot} \ensuremath{\Sigma}\_i v\_i (d\_i\textasciicircum{}T x). This dot product determines how strongly the activation retrieves each stored value.

\textbf{Reducing interference.} To prevent the updates of multiple facts from interfering with each other, we need to normalize the activation vectors. We do this by removing the leading 640 activity directions measured on WikiText-2 validation text and unrelated registry prompts [Merity et al., 2017]. Let P denote the resulting projection. For fact and rule-definition writes, we use:

\[d_i = Pk_i / \max(k_i^T Pk_i, 10^{-7})\]

We use the regularized solve on story and rule-practice writes to reduce interference among similar keys. Let s\_i = \ensuremath{\surd}(max(k\_i\textasciicircum{}T P k\_i, 10\textasciicircum{}-6)) and let row i of U be (P k\_i)\textasciicircum{}T / s\_i. The rows of:

\[D = \operatorname{diag}(1 / s_i)\cdot(UU^T+0.1I)^{-1}\cdot U\]

are the d\_i\textasciicircum{}T used in the write. A sum of N outer products has the maximum rank of min(N, d, m), which bounds the number of independent output directions. Retrieval also depends on how well the keys can be distinguished and how accurately the model decodes the resulting values.

\textbf{Model and settings.} The original experiments use Qwen2.5-1.5B-Instruct [Yang et al., 2024]. Follow-up experiments also use SmolLM2-1.7B-Instruct [Ben Allal et al., 2025]. Fact, rule-definition, and story writes edit block 27, the final block for the single-layer runs. For facts and rule definitions, we set the gain to 0.15 times the median block-output norm on 128 control prompts. Appendix J.3 gives the stop-aware story settings. The practice write edits block 22 with gain 1 on the raw differences in block output. Block indices start at zero. We compute the edits in float32 and add them to the existing bfloat16 weights.

\section{Experiments and Results}

\subsection{Factual Recall}

We made up 512 facts by assigning a color, fruit, city, or animal to a fictional name. Each answer is one token. Qwen reads each complete statement once, and each reading supplies one outer product after normalizing its activation vectors. We chose to remove specifically 640 activation directions for normalization based on the optimal results on an additional validation set of 64 facts. We then sum the writes for 32 facts at a time, test the LLM on those facts, then restore the weights before the next group. At test time we remove the answer from the fact string, then assess whether it can correctly predict the answer from the incomplete fact. A correct factual recall requires the model to predict the full token sequence that comprises the answer.

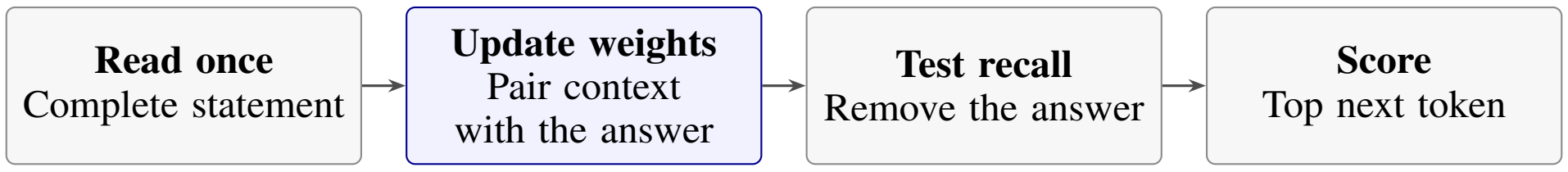
\begin{figure}[H]
\centering
\begin{tikzpicture}[node distance=10pt]
\node[flow step] (f0) {\textbf{Read once}\\Complete statement};
\node[flow update, right=of f0] (f1) {\textbf{Update weights}\\Pair context with the answer};
\node[flow step, right=of f1] (f2) {\textbf{Test recall}\\Remove the answer};
\node[flow step, right=of f2] (f3) {\textbf{Score}\\Top next token};
\draw[flow arrow] (f0) -- (f1);
\draw[flow arrow] (f1) -- (f2);
\draw[flow arrow] (f2) -- (f3);
\end{tikzpicture}
\caption{Factual recall. The reading pass supplies both vectors for the update. The test supplies the statement through the word “is” and scores the next token.}\label{fig:fact}
\end{figure}

Frozen Qwen recalled 0 of 512 answers. After the update it recalled 504 of 512 (98.4\%) when given the original statement with the answer removed. A concern with these results is that the LLM could just be conditioned to perfectly remember the token sequence, rather than truly understanding the fact. We investigate this concern by testing the LLM on two additional reworded fact prompts. The first reworded prompt still asked the model to fill in an incomplete sentence. The second reworded prompt instead framed the fact as a question, with the precursor “Answer:” at the end of it. Accuracy on two reworded prompts was 41.0\% and 49.6\% respectively. This above-baseline result establishes that its factual memory is somewhat robust to wording changes, but still shows noticeable declines in recall performance.

\textbf{Sanity Example of Frozen vs Hebbian-updated performance.} In a separate audit using the same update, Qwen read that the assigned city for Sumbair Heavkeas was Madrid. When we removed the city, frozen Qwen predicted a quotation mark. After the update it predicted Madrid. Appendix A.1 gives the exact text.

\subsection{Learning New Rules}

\begin{figure}[H]
\centering
\begin{tikzpicture}[node distance=10pt]
\node[flow step] (f0) {\textbf{Worked solutions}\\Rule, expression, answer};
\node[flow step, right=of f0] (f1) {\textbf{Compare inputs}\\Rule in one copy};
\node[flow update, right=of f1] (f2) {\textbf{Update weights}\\Use activation differences};
\node[flow step, right=of f2] (f3) {\textbf{Test new pairs}\\Expression only};
\draw[flow arrow] (f0) -- (f1);
\draw[flow arrow] (f1) -- (f2);
\draw[flow arrow] (f2) -- (f3);
\end{tikzpicture}
\caption{Rule-guided practice and held-out testing. Both inputs contain the same expression and correct answer. One also includes the written rule.}\label{fig:rule}
\end{figure}
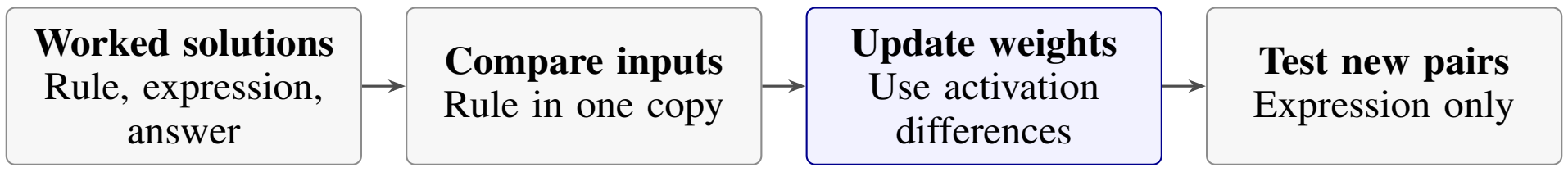

We test whether Hebbian-updates can distill new generalized rules into LLMs. We do this by inventing fake mathematical operators, training the model on a set of solved examples using the operator, then evaluating whether the model can correctly apply the operator in unseen expressions. We pair three symbols with three rules to minimize confounding. The first rule joins the operands in order, the second returns the left operand, and the third returns the right operand. For example, under the joining rule, 12 @@@ 34 gives 1234. Figure~\ref{fig:rule} shows the practice update and held-out test.

\textbf{Comparison across rules and symbols.} We run each rule with @@@, \textasciitilde{}\textasciitilde{}\textasciitilde{}, and \textasciicircum{}\textasciicircum{}\textasciicircum{}, starting from the original checkpoint each time. All nine runs share a split of 256 training and 256 test pairs of distinct two-digit numbers. The splits share no operand pair in either order, to avoid training contamination. Individual operands may recur, and the joining task also has distinct answer strings across splits. All experiments test the model on solving the held-out test examples without scratch paper: it must immediately output the answer. We compare three conditions. First, we test frozen Qwen before teaching it the operator, which should perform poorly. Next, we test Qwen after an associative update based on solved examples alone, where the rule must be inferred from patterns across the examples. Finally, we test Qwen after rule-guided updates that use solved examples paired with an explicit English description of what the operator does. This helps the model further, by letting it learn the rule through associating the operator directly with its semantic definition.

In the rule-guided condition, Qwen reads each solved example twice, once with the English rule and once without it. At each position where it predicts an answer token, we subtract the MLP block output without the rule from the output with the rule. We use that difference to update the MLP so that, on a new expression, the operator can produce a similar shift even when the rule is absent from the prompt. Therefore, it instinctively associates the operator more closely with its semantic definition.

\Needspace{6\baselineskip}
\begingroup
\small
\setlength{\tabcolsep}{3pt}
\setlength{\tablecontentwidth}{\dimexpr\linewidth-18pt\relax}
\begin{longtable}{@{}>{\raggedright\arraybackslash}p{0.21233859\tablecontentwidth}>{\raggedleft\arraybackslash}p{0.26255380\tablecontentwidth}>{\raggedleft\arraybackslash}p{0.26255380\tablecontentwidth}>{\raggedleft\arraybackslash}p{0.26255380\tablecontentwidth}@{}}
\caption{Accuracy on 256 held-out expressions per rule and symbol. Each cell shows frozen Qwen, the examples-only write, and the rule-guided write, in that order. All three use the same test prompts without the rule.}\label{tab:operator-grid}\\
\toprule
\textbf{Rule} & \textbf{@@@} & \textbf{\textasciitilde{}\textasciitilde{}\textasciitilde{}} & \textbf{\textasciicircum{}\textasciicircum{}\textasciicircum{}} \\
\midrule
\endfirsthead
\toprule
\textbf{Rule} & \textbf{@@@} & \textbf{\textasciitilde{}\textasciitilde{}\textasciitilde{}} & \textbf{\textasciicircum{}\textasciicircum{}\textasciicircum{}} \\
\midrule
\endhead
\bottomrule
\endlastfoot
Join in order & 0.0\% \ensuremath{\rightarrow} 47.3\% \ensuremath{\rightarrow} 96.9\% & 1.2\% \ensuremath{\rightarrow} 77.0\% \ensuremath{\rightarrow} 93.0\% & 0.0\% \ensuremath{\rightarrow} 69.9\% \ensuremath{\rightarrow} 97.7\% \\
Output the left number & 7.8\% \ensuremath{\rightarrow} 69.5\% \ensuremath{\rightarrow} 99.6\% & 5.1\% \ensuremath{\rightarrow} 79.3\% \ensuremath{\rightarrow} 100\% & 10.9\% \ensuremath{\rightarrow} 92.2\% \ensuremath{\rightarrow} 100\% \\
Output the right number & 0\% \ensuremath{\rightarrow} 29.3\% \ensuremath{\rightarrow} 95.7\% & 1.6\% \ensuremath{\rightarrow} 64.1\% \ensuremath{\rightarrow} 30.1\% & 0\% \ensuremath{\rightarrow} 70.3\% \ensuremath{\rightarrow} 16.4\% \\
\end{longtable}
\endgroup

\textbf{Results.} Across all nine combinations, Qwen accuracy rose from 3.0\% (68/2,304) to 66.5\% (1,533/2,304) when trained on examples without the definition. It jumped higher to 81.0\% (1,867/2,304) when the definitions were included. They both did significantly better than the Frozen Qwen baseline. These results demonstrate that associative learning can teach LLMs generalized rules that it can apply to new inputs it never saw during practice. The model was able to effectively recognize the pattern in the definition-less training examples, then reliably translate this into an understanding of what the operator does. The model also benefitted from associating the operator with its semantic definition, demonstrated by how the definition-included examples did better than the bare solved training examples.

\Needspace{6\baselineskip}
\begingroup
\small
\setlength{\tabcolsep}{3pt}
\setlength{\tablecontentwidth}{\dimexpr\linewidth-18pt\relax}
\begin{longtable}{@{}>{\raggedright\arraybackslash}p{0.35714286\tablecontentwidth}>{\raggedleft\arraybackslash}p{0.21428571\tablecontentwidth}>{\raggedleft\arraybackslash}p{0.21428571\tablecontentwidth}>{\raggedleft\arraybackslash}p{0.21428571\tablecontentwidth}@{}}
\caption{Accuracy of frozen Qwen on the same test expressions with the rule explicitly supplied in the prompt.}\label{tab:frozen-rule}\\
\toprule
\textbf{Rule} & \textbf{@@@} & \textbf{\textasciitilde{}\textasciitilde{}\textasciitilde{}} & \textbf{\textasciicircum{}\textasciicircum{}\textasciicircum{}} \\
\midrule
\endfirsthead
\toprule
\textbf{Rule} & \textbf{@@@} & \textbf{\textasciitilde{}\textasciitilde{}\textasciitilde{}} & \textbf{\textasciicircum{}\textasciicircum{}\textasciicircum{}} \\
\midrule
\endhead
\bottomrule
\endlastfoot
Join in order & 92.2\% & 93.8\% & 92.6\% \\
Output the left number & 100.0\% & 100.0\% & 99.2\% \\
Output the right number & 100.0\% & 14.5\% & 34.4\% \\
\end{longtable}
\endgroup

The low right-operand scores in the rule-guided run partly reflect a difficulty already present in frozen Qwen. With the rule written in the prompt, Qwen correctly returned the right number for all 256 @@@ expressions. Under the same instruction with the other two symbols, it often copied the left number instead. It did so on 211 of 256 \textasciitilde{}\textasciitilde{}\textasciitilde{} expressions and 162 of 256 \textasciicircum{}\textasciicircum{}\textasciicircum{} expressions (Table~\ref{tab:frozen-rule}). The rule-supplied upper-bound runs show that Qwen’s preference for the left operand was already present before any weight update. However, the Hebbian write still raised accuracy above the prompted score (30.1\% versus 14.5\%). The edited score was lower for \textasciicircum{}\textasciicircum{}\textasciicircum{}(16.4\% versus 34.4\%), which left room for the write to contribute additional errors. The same right-operand conditions reached 64.1\% for \textasciitilde{}\textasciitilde{}\textasciitilde{} and 70.3\% for \textasciicircum{}\textasciicircum{}\textasciicircum{} with the examples-only write, so the difficulty also depended on how we constructed the update.

\textbf{Sanity Example.} On the held-out expression 62 @@@ 89, Qwen answered 1 both before any update and after reading the joining rule alone. After the practice update it answered 6289. The same expression returned 62 and 89 in independent runs that taught the model to return one operand. For the right-operand rule with \textasciicircum{}\textasciicircum{}\textasciicircum{}, the updated model incorrectly answered 62. Appendix A.2 gives the prompts for the preliminary run and the comparison across rules.

\textbf{Three operators in one matrix.} We ask whether a single matrix can learn several operators at once and apply the one indicated by the symbol. We jointly fit three symbol-to-operation mappings using the difference in block outputs with and without four other solved examples of the same symbol. On each held-out operand pair we change only the symbol and keep the weights fixed. Across six separately fitted assignments and three splits, all three leading integers are correct in 68.4\% of trials on Qwen and 72.8\% on SmolLM. Both frozen models score zero triples (Appendix~M). To pass all three, the model has to switch operations as the symbol changes.

\subsection{Ability to Understand and Recall Longer Stories}

\textbf{Dataset.} We use the official MC160 and MC500 test splits of MCTest [Richardson et al., 2013], which contain 210 human-written stories. We evaluate 456 four-choice questions that require information from multiple sentences. Each story receives an arbitrary title. We hold the questions and answer choices out of the write.

\textbf{Training the memory.} Qwen reads the title followed by the complete story in one causal forward pass. At each position, the key is the input to the MLP down-projection and the target is the normalized embedding of the true next token. We fit the positions jointly using the same regularized approach as in the fact experiment. To teach Qwen when to stop, we derive a target vector from the prediction-head weights that favors the end-of-sequence token. When we update multiple layers, each later layer fits its update using activations produced by the earlier edits. Each write stores one story. We select settings on 32 separate development stories and restore the original weights between test stories.

\textbf{At test time.} Qwen’s only initial prompt is the title followed by the cue “Story:”. Each token is generated one at a time, feeding each prediction back into the model until it stops or reaches 768 tokens. The generated tokens are scored against the original story at the same positions. Comprehension after recitation is tested by giving the frozen Qwen the generated story as scratch paper to answer the questions. In the direct question answering setup, Qwen answers with the edit active and receives only the title and question.

\begin{figure}[H]
\centering
\begin{tikzpicture}[node distance=10pt]
\node[flow step] (f0) {\textbf{Read the story}\\Title and complete text};
\node[flow update, right=of f0] (f1) {\textbf{Update weights}\\Fit next-token associations};
\node[flow step, right=of f1] (f2) {\textbf{Recite}\\Title prompt only};
\node[flow step, right=of f2] (f3) {\textbf{Answer questions}\\Frozen Qwen reads the recitation};
\draw[flow arrow] (f0) -- (f1);
\draw[flow arrow] (f1) -- (f2);
\draw[flow arrow] (f2) -- (f3);
\end{tikzpicture}
\caption{Story recitation and question answering. The write uses the full story. At recall, Qwen generates the text from the title prompt.}\label{fig:story}
\end{figure}
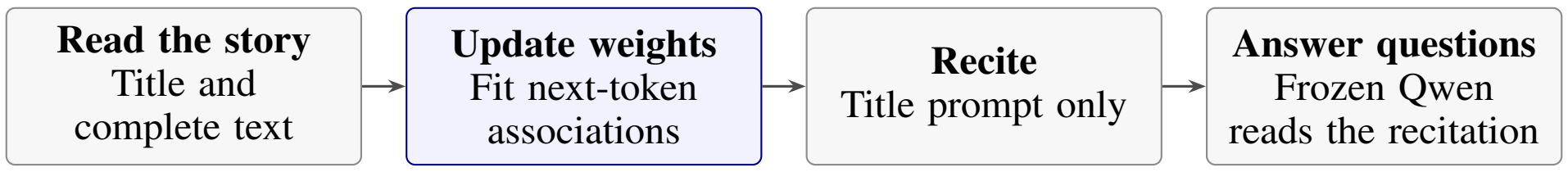

\Needspace{6\baselineskip}
\begingroup
\footnotesize
\setlength{\tabcolsep}{3pt}
\setlength{\tablecontentwidth}{\dimexpr\linewidth-30pt\relax}
\begin{longtable}{@{}>{\raggedright\arraybackslash}p{0.27312775\tablecontentwidth}>{\raggedleft\arraybackslash}p{0.15859031\tablecontentwidth}>{\raggedleft\arraybackslash}p{0.15418502\tablecontentwidth}>{\raggedleft\arraybackslash}p{0.10572687\tablecontentwidth}>{\raggedleft\arraybackslash}p{0.15418502\tablecontentwidth}>{\raggedleft\arraybackslash}p{0.15418502\tablecontentwidth}@{}}
\caption{Token recall and question-answering accuracy on MCTest. True-prefix accuracy supplies the original preceding tokens at each position. Title-only recall feeds back Qwen’s own predictions. Both token metrics cover 50,954 positions, including the stop token. Exact stories require the complete text and the correct stop. QA uses the same 456 questions in every row.}\label{tab:mCTest-recall}\\
\toprule
\textbf{Qwen at recall} & \textbf{Next token, true prefix} & \textbf{Tokens matched, title only} & \textbf{Exact stories} & \textbf{Direct QA} & \textbf{QA after reciting} \\
\midrule
\endfirsthead
\toprule
\textbf{Qwen at recall} & \textbf{Next token, true prefix} & \textbf{Tokens matched, title only} & \textbf{Exact stories} & \textbf{Direct QA} & \textbf{QA after reciting} \\
\midrule
\endhead
\bottomrule
\endlastfoot
Frozen & 48.6\% & 1.1\% & 0/210 & 49.1\% (224/456) & 46.9\% (214/456) \\
Associative write, final MLP & 100.0\% & 100.0\% & 210/210 & 45.2\% (206/456) & 85.7\% (391/456) \\
\end{longtable}
\endgroup

\textbf{Results.} With only the title as input, Qwen reproduced all 210 stories exactly after the final-layer write. Frozen Qwen matched 1.1\% of token positions and reproduced no complete stories. But if we fed the recitation from the updated model to frozen Qwen as scratch paper, it raised Frozen Qwen’s question-answering accuracy to 85.7\% with recitations from the updated model. Direct QA stayed at or below the frozen score. The main benefit came from first recovering the story token by token from the weights, then using that as context for Qwen to answer questions. Frozen Qwen’s score was already above the 25\% chance baseline, which could reflect educated guessing or exposure to MCTest during pretraining.

\Needspace{6\baselineskip}
\begingroup
\small
\setlength{\tabcolsep}{3pt}
\setlength{\tablecontentwidth}{\dimexpr\linewidth-18pt\relax}
\begin{longtable}{@{}>{\raggedright\arraybackslash}p{0.45454545\tablecontentwidth}>{\raggedleft\arraybackslash}p{0.18181818\tablecontentwidth}>{\raggedleft\arraybackslash}p{0.18181818\tablecontentwidth}>{\raggedleft\arraybackslash}p{0.18181818\tablecontentwidth}@{}}
\caption{Exact title-only recall by passage length (rows) and number of edited MLP layers (columns). Each cell reports the number of passages reproduced exactly from the title alone, including the end of generation stop token. The update settings stayed fixed across passage lengths.}\\
\toprule
\textbf{Text stored in one update} & \textbf{Final MLP} & \textbf{Last 4 MLPs} & \textbf{All 28 MLPs} \\
\midrule
\endfirsthead
\toprule
\textbf{Text stored in one update} & \textbf{Final MLP} & \textbf{Last 4 MLPs} & \textbf{All 28 MLPs} \\
\midrule
\endhead
\bottomrule
\endlastfoot
One MCTest story & 210/210 & 209/210 & 209/210 \\
Grouped passage, median 974 tokens & 52/52 & 51/52 & 51/52 \\
Grouped passage, median 3,866 tokens & 2/13 & 12/13 & 12/13 \\
\end{longtable}
\endgroup

\textbf{Effect of depth.} A single MLP was sufficient to reproduce every story in the main single story memory test. However, extra layers helped significantly when we grouped the same stories into longer passages with a median length of 3,866 tokens, keeping the settings fixed. The final-layer write reproduced 2 of 13 passages exactly. Updating the last four or all 28 layers raised that to 12 of 13. This suggests that deeper writes can help as the amount of text stored in one update grows. The next section compares the cost of those writes with backpropagation.

\textbf{Example.} Grace wears a purple dress and Mary wears a pink one. The question asks for Grace’s dress color. The recited story preserves the detail needed to distinguish the two characters. Appendix A.3 gives the question and answer choices.

\textbf{Independent story retrieval.} We ask whether a single edited matrix can store several stories and retrieve the one requested by its identifier. With a direct joint fit to one final MLP per group of four, each model recited 12/12 stories exactly across three groups. Within each group, changing only the identifier selected the requested story. An iterative-fit ablation recovered 96/96 per model across six groups of 16 (Appendix~K). In a separate fixed-weight comparison, both models went from 0/288 exact recalls on reworded requests to 288/288 when the model generated the ID and a controller rebuilt the canonical cue in a fresh context (Appendix~O.1). A single matrix can hold independently retrievable stories, with reliable access in these tests tied to the familiar cue.

\subsection{Performance and Cost Comparison with AdamW Backpropagation}

While our findings have important implications for interpretability, a secondary objective of this study is to investigate whether shift-only associative learning has any practical advantages over backpropagation. We find that the Hebbian update is not only much cheaper than backpropagation, but often matches or even exceeds backpropagation in performance on generalized knowledge tasks.

\Needspace{6\baselineskip}
\begingroup
\small
\setlength{\tabcolsep}{3pt}
\setlength{\tablecontentwidth}{\dimexpr\linewidth-30pt\relax}
\begin{longtable}{@{}>{\raggedright\arraybackslash}p{0.26804124\tablecontentwidth}>{\raggedleft\arraybackslash}p{0.12076583\tablecontentwidth}>{\raggedleft\arraybackslash}p{0.17820324\tablecontentwidth}>{\raggedleft\arraybackslash}p{0.17820324\tablecontentwidth}>{\raggedleft\arraybackslash}p{0.12076583\tablecontentwidth}>{\raggedleft\arraybackslash}p{0.13402062\tablecontentwidth}@{}}
\caption{Factual recall and update cost for groups of 32 facts.}\\
\toprule
\textbf{Method} & \textbf{Original wording} & \textbf{Avg. across 3 rewordings} & \textbf{Total time per 32 facts} & \textbf{Peak VRAM} & \textbf{Added VRAM} \\
\midrule
\endfirsthead
\toprule
\textbf{Method} & \textbf{Original wording} & \textbf{Avg. across 3 rewordings} & \textbf{Total time per 32 facts} & \textbf{Peak VRAM} & \textbf{Added VRAM} \\
\midrule
\endhead
\bottomrule
\endlastfoot
Associative write, optimized & 98.8\% & 46.4\% & 17.8 ms & 2.943 GiB & 0.0 MiB \\
AdamW, 1 step & 10.2\% & 9.9\% & 23.8 ms & 3.122 GiB & 184.1 MiB \\
AdamW, 16 steps & 100.0\% & 39.4\% & 103.8 ms & 3.148 GiB & 210.3 MiB \\
\end{longtable}
\endgroup

For the factual recall experiment, we found that Hebbian updates achieved 98.8\% recall accuracy, while AdamW needed 16 optimization steps to achieve 100\% recall accuracy. However, when the incomplete fact prompt was reworded, the AdamW model could only recall the correct answer 39.4\% of the time, compared to the Hebbian-updated model which achieved 46.4\% accuracy. This is significant because while AdamW did 1.2 percentage points higher on the original wording, Hebbian instilled a better generalized memory into the LLM, which scored 7.0 percentage points higher on the reworded prompts.

Furthermore, these results were achieved with only 17.8 ms per 32-fact group, compared with 103.8 ms for the complete 16-step AdamW update, a 5.8-fold speedup. Relative to a frozen read of the same facts, the associative write added no peak VRAM, while AdamW added 210.3 MiB. These compute demands are still cheaper when compared to a single AdamW step, which requires 23.8 ms per 32-fact group, and 184.1 MiB of additional peak VRAM. However the single AdamW step achieved significantly lower performance, at \textasciitilde{}10\% accuracy for factual recall.

The difference in compute between a single AdamW step and a Hebbian update is mathematically expected. The Hebbian write only takes one outer product per fact between the processed MLP input and the correct answer token’s embedding before applying the weight change. In contrast, AdamW first (1) multiplies the model’s final hidden state by the prediction-head weights to obtain vocabulary scores, (2) computes the loss and its gradient with respect to those scores, and (3) propagates that gradient back through the prediction head and final normalization to obtain a correction vector at the MLP. It then (4) takes the outer product of that correction vector and the MLP input to form the weight gradient and (5) applies the AdamW optimizer step.

\subsubsection*{Learning new operators}

We next asked whether the same trade-off holds when Qwen has to apply a rule to new inputs. Both methods updated the same final MLP using 256 solved expressions per rule and symbol. The teaching prompts contained only the expressions and their answers. At test time, Qwen solved 2,304 held-out expressions without a rule or worked example in the prompt. We selected AdamW’s learning rate separately for each step budget using development expressions.

\Needspace{6\baselineskip}
\begingroup
\footnotesize
\setlength{\tabcolsep}{2.5pt}
\setlength{\tablecontentwidth}{\dimexpr\linewidth-35.0pt\relax}
\begin{longtable}{@{}>{\raggedright\arraybackslash}p{0.20301783\tablecontentwidth}>{\raggedleft\arraybackslash}p{0.10425240\tablecontentwidth}>{\raggedleft\arraybackslash}p{0.10425240\tablecontentwidth}>{\raggedleft\arraybackslash}p{0.10425240\tablecontentwidth}>{\raggedleft\arraybackslash}p{0.11659808\tablecontentwidth}>{\raggedleft\arraybackslash}p{0.13717421\tablecontentwidth}>{\raggedleft\arraybackslash}p{0.10699588\tablecontentwidth}>{\raggedleft\arraybackslash}p{0.12345679\tablecontentwidth}@{}}
\caption{Operator accuracy and update cost using solved expressions.}\\
\toprule
\textbf{Method} & \textbf{Join numbers} & \textbf{Return left} & \textbf{Return right} & \textbf{Overall accuracy} & \textbf{Total update time} & \textbf{Peak VRAM} & \textbf{Added peak VRAM} \\
\midrule
\endfirsthead
\toprule
\textbf{Method} & \textbf{Join numbers} & \textbf{Return left} & \textbf{Return right} & \textbf{Overall accuracy} & \textbf{Total update time} & \textbf{Peak VRAM} & \textbf{Added peak VRAM} \\
\midrule
\endhead
\bottomrule
\endlastfoot
Regularized associative write & 64.1\% & 80.1\% & 54.2\% & 66.1\% & 108.8 ms & 3.185 GiB & 233.3 MiB \\
AdamW, 1 step & 6.5\% & 20.2\% & 0.9\% & 9.2\% & 139.4 ms & 3.280 GiB & 330.0 MiB \\
AdamW, 8 steps & 8.6\% & 16.3\% & 23.8\% & 16.2\% & 246.5 ms & 3.382 GiB & 435.0 MiB \\
AdamW, 16 steps & 25.0\% & 34.4\% & 36.7\% & 32.0\% & 375.5 ms & 3.382 GiB & 435.0 MiB \\
AdamW, 64 steps & 26.4\% & 82.0\% & 66.0\% & 58.2\% & 1,151.2 ms & 3.382 GiB & 435.0 MiB \\
AdamW, 128 steps & 45.6\% & 85.2\% & 79.4\% & 70.1\% & 2,096.2 ms & 3.382 GiB & 435.0 MiB \\
\end{longtable}
\endgroup

For each rule, 768 held-out expressions are pooled across the three symbols. Update times represent the medians per 256 group of worked examples on an NVIDIA H200 and include the initial read and all listed steps. Added peak VRAM is measured relative to a frozen read of the same examples.

The associative write reached 66.1\% overall accuracy. AdamW only overtook the associative write after 128 steps, achieving 70.1\% accuracy. Its lead came from the two rules that return one of the operands. The associative write retained an advantage on the joining rule, reaching 64.1\% compared with 45.6\% for AdamW. In order to reach comparable performance with Hebbian-updates on the operator task, AdamW required 128 optimization steps. Compared with the complete 128-step AdamW update, the Hebbian write took 19.3\ensuremath{\times} less time (108.8 ms vs. 2,096.2 ms) and used 46\% less added peak GPU memory (233.3 MiB vs. 435.0 MiB). These results show that for teaching new generalized rules like mathematical operators, while backpropagation performs better in the long-run, Hebbian-updates achieves comparable results for significantly less computation and memory.

\subsubsection*{Reciting Long Texts.}

\Needspace{6\baselineskip}
\begingroup
\footnotesize
\setlength{\tabcolsep}{2.5pt}
\setlength{\tablecontentwidth}{\dimexpr\linewidth-35.0pt\relax}
\begin{longtable}{@{}>{\raggedright\arraybackslash}p{0.15319149\tablecontentwidth}>{\raggedright\arraybackslash}p{0.17872340\tablecontentwidth}>{\raggedleft\arraybackslash}p{0.10354610\tablecontentwidth}>{\raggedleft\arraybackslash}p{0.09929078\tablecontentwidth}>{\raggedleft\arraybackslash}p{0.11631206\tablecontentwidth}>{\raggedleft\arraybackslash}p{0.11489362\tablecontentwidth}>{\raggedleft\arraybackslash}p{0.10638298\tablecontentwidth}>{\raggedleft\arraybackslash}p{0.12765957\tablecontentwidth}@{}}
\caption{Title-only story recall and question answering on 210 MCTest stories and 456 questions.}\\
\toprule
\textbf{Weights updated} & \textbf{Method} & \textbf{Exact stories} & \textbf{Direct QA} & \textbf{QA after reciting} & \textbf{Write time} & \textbf{Peak VRAM} & \textbf{Added peak VRAM} \\
\midrule
\endfirsthead
\toprule
\textbf{Weights updated} & \textbf{Method} & \textbf{Exact stories} & \textbf{Direct QA} & \textbf{QA after reciting} & \textbf{Write time} & \textbf{Peak VRAM} & \textbf{Added peak VRAM} \\
\midrule
\endhead
\bottomrule
\endlastfoot
Final MLP & Optimized associative write & 210/210 & 45.2\% & 85.7\% & 14.3 ms & 3.008 GiB & 44.0 MiB \\
Final MLP & AdamW, 1 step & 0/210 & 50.4\% & 47.8\% & 17.8 ms & 3.570 GiB & 641.3 MiB \\
Final MLP & AdamW, 8 steps & 0/210 & 48.2\% & 57.7\% & 40.1 ms & 3.665 GiB & 747.5 MiB \\
Final MLP & AdamW, 16 steps & 20/210 & 47.8\% & 77.9\% & 54.0 ms & 3.673 GiB & 746.0 MiB \\
Last 14 MLPs & Optimized associative write & 210/210 & 44.3\% & 85.7\% & 31.2 ms & 3.008 GiB & 44.0 MiB \\
Last 14 MLPs & AdamW, 1 step & 0/210 & 50.2\% & 46.9\% & 36.9 ms & 5.463 GiB & 2,566.2 MiB \\
Last 14 MLPs & AdamW, 8 steps & 167/210 & 52.6\% & 84.0\% & 209.9 ms & 6.176 GiB & 3,244.0 MiB \\
Last 14 MLPs & AdamW, 16 steps & 210/210 & 51.5\% & 85.7\% & 398.6 ms & 6.142 GiB & 3,243.0 MiB \\
All 28 MLPs & Optimized associative write & 209/210 & 46.7\% & 85.7\% & 47.2 ms & 3.008 GiB & 44.0 MiB \\
All 28 MLPs & AdamW, 1 step & 0/210 & 51.3\% & 46.9\% & 53.2 ms & 7.967 GiB & 5,170.0 MiB \\
All 28 MLPs & AdamW, 8 steps & 151/210 & 57.5\% & 84.0\% & 393.2 ms & 8.850 GiB & 5,958.8 MiB \\
All 28 MLPs & AdamW, 16 steps & 210/210 & 52.9\% & 85.7\% & 750.6 ms & 8.790 GiB & 5,993.6 MiB \\
Full model & AdamW, 1 step & 0/210 & 51.5\% & 46.3\% & 87.8 ms & 23.085 GiB & 20,602.6 MiB \\
Full model & AdamW, 8 steps & 110/210 & 53.7\% & 83.1\% & 645.8 ms & 24.103 GiB & 21,537.6 MiB \\
Full model & AdamW, 16 steps & 199/210 & 52.4\% & 85.5\% & 1,323.7 ms & 23.963 GiB & 21,494.5 MiB \\
\end{longtable}
\endgroup

On the story task, a single associative write to the final MLP let Qwen reproduce all 210 stories exactly from their titles. When frozen Qwen used those recitations to answer questions, it scored 85.7\% (391/456). With the same matrix updated, 16 AdamW steps reproduced 20 stories exactly and reached 77.9\% after recitation. Direct question answering stayed near the frozen baseline across these settings, so the gain came from recovering the story and using it to answer the questions.

When both methods updated the last 14 MLPs instead of just the last, the associative write and 16 AdamW steps reproduced all 210 stories and reached the same 85.7\% question-answering accuracy. At matched performance, the associative write was 12.8\ensuremath{\times} as fast (31.2 ms versus 398.6 ms per story) and used about one seventy-fourth as much added peak GPU memory (44.0 MiB versus 3,243.0 MiB). Therefore, extending updates to more layers was necessary to teach the AdamW-optimized model to recite the stories perfectly, but not necessary for the Hebbian-updated model. Extending to all layers yielded no benefits for both techniques. These results could imply that Hebbian updates employ more destructive techniques to the final MLP layer to achieve perfect memorization.

Overall, we find that Hebbian-updates are capable of teaching an LLM to perfectly recite long texts, for significantly less computation and memory than AdamW.

\subsubsection*{Multi-story recitation}

We next asked whether the same trade-off holds when Qwen must store a much longer passage in one update. We grouped the 210 MCTest stories into 13 passages of 16 or 17 stories, with a median length of 3,866 tokens. After each update, Qwen received only the passage title and had to reconstruct the full text. Frozen Qwen then used the recitation to answer 456 questions about the original stories. Section 3.3 showed that updating four MLPs substantially improved recall over updating just the final MLP. This gives us a setting in which updating more layers improves recall and lets us test how the cost of both methods changes with depth.

\Needspace{6\baselineskip}
\begingroup
\small
\setlength{\tabcolsep}{3pt}
\setlength{\tablecontentwidth}{\dimexpr\linewidth-30pt\relax}
\begin{longtable}{@{}>{\raggedright\arraybackslash}p{0.14705882\tablecontentwidth}>{\raggedright\arraybackslash}p{0.21470588\tablecontentwidth}>{\raggedleft\arraybackslash}p{0.15294118\tablecontentwidth}>{\raggedleft\arraybackslash}p{0.15147059\tablecontentwidth}>{\raggedleft\arraybackslash}p{0.17205882\tablecontentwidth}>{\raggedleft\arraybackslash}p{0.16176471\tablecontentwidth}@{}}
\caption{Exact recitation, question answering, and update cost on 13 grouped passages.}\\
\toprule
\textbf{MLPs updated} & \textbf{Method} & \textbf{Exact recall from title} & \textbf{QA after reciting} & \textbf{Median write time} & \textbf{Added peak VRAM} \\
\midrule
\endfirsthead
\toprule
\textbf{MLPs updated} & \textbf{Method} & \textbf{Exact recall from title} & \textbf{QA after reciting} & \textbf{Median write time} & \textbf{Added peak VRAM} \\
\midrule
\endhead
\bottomrule
\endlastfoot
Final & Associative & 2/13 & 67.1\% & 51 ms & 0.40 GiB \\
Final & AdamW, 1 step & 0/13 & 43.6\% & 44 ms & 5.91 GiB \\
Final & AdamW, 8 steps & 0/13 & 47.1\% & 130 ms & 6.01 GiB \\
Final & AdamW, 16 steps & 0/13 & 47.4\% & 229 ms & 6.01 GiB \\
Last 4 & Associative & 12/13 & 74.8\% & 99 ms & 0.36 GiB \\
Last 4 & AdamW, 1 step & 0/13 & 44.3\% & 51 ms & 7.12 GiB \\
Last 4 & AdamW, 8 steps & 0/13 & 46.9\% & 208 ms & 7.53 GiB \\
Last 4 & AdamW, 16 steps & 0/13 & 56.1\% & 388 ms & 7.53 GiB \\
All 28 & Associative & 12/13 & 74.8\% & 498 ms & 0.36 GiB \\
All 28 & AdamW, 1 step & 0/13 & 45.8\% & 104 ms & 16.98 GiB \\
All 28 & AdamW, 8 steps & 0/13 & 57.5\% & 829 ms & 19.85 GiB \\
All 28 & AdamW, 16 steps & 5/13 & 73.5\% & 1,655 ms & 19.85 GiB \\
All 28 & AdamW, 32 steps & 13/13 & 74.6\% & 3,314 ms & 19.86 GiB \\
\end{longtable}
\endgroup

Write times are medians per passage on an NVIDIA H200 and include reading the passage and applying all listed updates. Added peak VRAM is measured relative to a frozen read of the same passage.

The associative write reproduced 2 of 13 passages with the final MLP and 12 of 13 with either the last four or all 28 MLPs. With all 28 MLPs updated, 16 AdamW steps reproduced 5 of 13 passages. At 32 steps, the lowest tested budget to match the associative write on exact recall, AdamW reproduced all 13. The two methods scored nearly identically on questions after recitation, with 74.8\% for the associative write (341/456) and 74.6\% for AdamW (340/456).

With the same 28 MLPs updated, the associative write was 6.7\ensuremath{\times} as fast as 32-step AdamW (498 ms versus 3,314 ms) and used about one fifty-sixth as much added peak GPU memory (0.36 GiB versus 19.86 GiB). The associative write releases its temporary activations and fit buffers after updating each layer, so its added peak memory stays the same from four to 28 MLPs. AdamW requires retaining activations for the backward pass, computing prediction scores for every token, and maintains optimizer state. Including recitation, median time was 44.5 seconds for the associative method and 49.8 seconds for AdamW. The largest savings therefore came from writing the passage to the weights, while both methods still spent most of their time reciting it.

Overall, we find that associative updates can teach Qwen to recite passages of roughly 3,900 tokens with near-perfect accuracy and answer questions about them as accurately as AdamW, while writing to the same 28 MLPs 6.7\ensuremath{\times} faster and using about one fifty-sixth as much added peak GPU memory.

\subsubsection*{Structural Scaling:}

This next section seeks to investigate how compute costs scale between Hebbian-updates and different Backpropagation techniques.

Because the Hebbian Update for each layer uses local activations and target embeddings, it can be applied during the forward pass. On individual MCTest stories, the Hebbian Update to all 28 MLPs was 15.9\ensuremath{\times} as fast as 16-step AdamW on the same matrices (47.2 ms versus 750.6 ms). Both methods reached 85.7\% question-answering accuracy after recitation. AdamW used 136\ensuremath{\times} as much added peak VRAM (5,993.6 MiB versus 44.0 MiB). As a full-model reference, 16-step AdamW on all 1.54 billion parameters took 1,323.7 ms and added 21,494.5 MiB, about 28\ensuremath{\times} the write time and 488\ensuremath{\times} the added peak VRAM of the 28-MLP Hebbian Update.

On the longer passages, with a median length of 3,866 tokens, 32-step AdamW reached comparable question-answering accuracy with the same 28 MLPs updated (74.6\% versus 74.8\%). The Hebbian Update was 6.7\ensuremath{\times} as fast (498 ms versus 3,314 ms), and AdamW used 56\ensuremath{\times} as much added peak VRAM (19.86 GiB versus 0.36 GiB). The Hebbian Update added the same 0.36 GiB whether it edited the last four MLPs or all 28.

To examine how this advantage scales, we measure added peak VRAM across update depth L, sequence length K, and model size (Qwen2.5-0.5B to 7B). We rerun the synthetic measurements with the stop-aware story write, recomputing the edited projection before the next layer. We compare local writes with AdamW, stateless bfloat16 SGD, and rank-16 LoRA with gradient checkpointing (Table~\ref{tab:depth-scaling}).

\begin{table}[H]
\centering\footnotesize
\caption{Structural memory and capability scaling across all MLP down-projections on an NVIDIA H200. Story question answering (210 stories and 456 questions) and update times are measured on Qwen2.5-1.5B. Depth slopes and added VRAM (above a frozen read) are measured on synthetic sequences supervising all $K$ positions.}\label{tab:depth-scaling}
\setlength{\tabcolsep}{3pt}
\begin{tabular}{@{}lrrrrr@{}}
\toprule
Method & Story QA & Write time & Depth slope & 1.5B VRAM & 7B VRAM \\
\midrule
Layer-by-layer Hebbian & 85.7\% & 47.2 ms & \ensuremath{-}0.04 MiB/layer & 43.8 MiB (1\ensuremath{\times}) & 81.4 MiB (1\ensuremath{\times}) \\
LoRA (r=16) + checkpointing & — & — & +3.62 MiB/layer & 833.2 MiB (19\ensuremath{\times}) & 548.7 MiB (6.7\ensuremath{\times}) \\
SGD, stateless bfloat16 (1 step) & — & — & +44.27 MiB/layer & 1,936.1 MiB (44\ensuremath{\times}) & 3,617.1 MiB \\
AdamW (16 steps) & 85.7\% & 750.6 ms & +201.49 MiB/layer & 6,313.1 MiB (144\ensuremath{\times}) & 25,577.4 MiB (314\ensuremath{\times}) \\
\bottomrule
\end{tabular}
\end{table}

O(1) depth independence: Layer-by-layer Hebbian memory stays approximately constant with update depth at fixed sequence length, adding 45.4 MiB at L=1 and 43.8 MiB at L=28. On the other hand, gradient baselines scale linearly with L. This scaling holds even without optimizer state with stateless SGD, which adds 44.27 MiB per layer. It also holds for low-rank methods like LoRA which adds 3.62 MiB per layer. There is also a depth disparity. Editing block 0 costs backpropagation 1,726.9 MiB compared to 781.9 MiB at block 27. Approximately 35.0 MiB added per downstream block traversed. Local writes using the Hebbian Update remain flat: 43.6 MiB at block 0 and 45.4 MiB at block 27.
Elimination of the vocabulary-logit floor: With K=512 supervised positions predicted, every gradient descent variant including stateless SGD and checkpointed LoRA incur 749.7–886.9 MiB memory floor even for a single edited layer. This is attributed to computing cross-entropy over 151,936 vocabulary logits. Hebbian updates operate directly on target embeddings, thus never needing to form the output-logit distribution.
Scaling is width-bound rather than parameter-bound. This is because only one layer is active in memory at a time, so Hebbian VRAM scales with MLP width at approximately 4.5 kB per hidden unit instead of the total number of parameters. In contrast, AdamW memory grew with the number of edited weights, reaching approximately 14.1 bytes per edited weight on Qwen2.5-7B. Compared to the Hebbian update, AdamW used 92x more memory on the 0.5 billion parameter model and 314x more memory on the 7 billion parameter model. Even dense Hebbian updates used 6.7\ensuremath{\times}–21\ensuremath{\times} less VRAM than rank-16 checkpointed LoRA without imposing a low-rank capacity bottleneck. 

Finally, the memory savings from the Hebbian Update incur no recomputation penalty, unlike gradient checkpointing. Evaluating models between 0.5 to 7 billion parameters, we find the tiled layer-by-layer write remained 10.3\ensuremath{\times} to 22.4\ensuremath{\times} faster than 16 AdamW steps and 16.7\ensuremath{\times} to 55.3\ensuremath{\times} faster than 16 checkpointed LoRA steps. The method uses a one-time calibration of per-layer projection bases stored in host RAM. At K=4,096, the regularized write took 511 ms and added 346.0 MiB, consistent with the growing cost of the overlap matrix.

\section{Discussion and Limitations}

Our experiments contribute strong evidence that in-place inference-time Hebbian-learning can reliably teach LLMs generalized memories and skills. We build on prior works like Backward Lens and MLPs are Hebbians, which only demonstrate that Hebbian-updated LLMs are capable of acquiring new knowledge, while we specifically investigate the extent of these capabilities.

\textbf{Regularization and local updates.} Some may argue that our interference reduction methods, which regularize weight updates between operator examples or same-story tokens, discredits our findings as it inherently requires fitting across examples. This point is supported by the evidence that without regularization, performance on the operator reverted to baseline.

However, our methods still differ from gradient descent in three major ways: optimization is independent of the prediction head, learning completely through strengthening associations; weight updates only use activation information from its local layer, meaning weight updates can happen in-place during inference; and backpropagation requires N weight updates for every token in the sequence per optimizer step, while our methods for associative learning only require one weight update total.

\textbf{Efficiency as update depth grows.} We compare both methods on the same 28 MLPs. On individual stories, the Hebbian write was 15.9 times as fast as 16-step AdamW while AdamW used 136 times as much added peak GPU memory. On passages with a median length of 3,866 tokens, the Hebbian write was 6.7 times as fast as 32-step AdamW while AdamW used 56 times as much added peak GPU memory. Question accuracy after recitation was comparable in both tests.

To achieve these savings, we had to ensure all training information for the task existed in a single context window. Otherwise, activation data needs to be saved between examples for regularization, which is memory intensive. Within the same window, activation values can be reused for regularization, then discarded after every layer.

For the operator experiment, all 256 solved training examples were joined into one context, but self attention was masked to prevent attention between examples, which deteriorated training gains. While this setup is logically identical to processing training examples sequentially, in order to discard activations after every layer, all examples that are regularized together must be parallelized. This was not necessary for the story reading task, as the whole story already existed in the context.

All this shows that even with regularization, Hebbian updates are still distinct from backpropagation, and still holds its proposed compute advantages. Next we discuss the significance of our experimental findings in relation to the literature.

\textbf{Learning and recalling new facts.} Our factual recall experiment extends the findings of Backward Lens in two ways. Firstly, we demonstrate that Hebbian-updated LLMs are capable of learning multiple facts (32 facts per batch) at once after normalizing the activation vectors, while the fact-recall experiment run in Backward Lens only teaches one fact at a time.

This is important, as in practical applications like continual learning, the LLM needs to be able to learn new information without forgetting old knowledge. A major concern with Hebbian learning is catastrophic forgetting, and this finding suggests that there are ways to mitigate it. However further studies into how LLM performance degrades with Hebbian updates are necessary to state anything conclusively.

Secondly, we find that LLMs still perform high above baseline when tested on reworded versions of the same fact prompts. This finding shows that the LLM’s understanding of these facts are somewhat generalized, and does not require an exact token match for recall. These findings suggest that Hebbian-updates can instill new generalized understandings into LLMs, rather than just forcing it to recite specific sequences of tokens.

It can be argued that Mazzawi et al. [2026] also demonstrated that multiple facts can be stored without backpropagation, but their methods differ: they fit their update to activation differences between two prompts, while we read each fact once and sum the outer products of the normalized vectors. Regardless, our subsequent findings bring more novelty. These results encouraged us to design our second experiment, to investigate whether these generalized fact memorization can translate into generalized skills.

\textbf{Applying rules to new inputs.} Our second experiment tests generalization a step further, showing that Hebbian-updates can teach LLMs to apply new general rules to inputs it has never seen before, and subsequently generate an output it has never seen before. This is essential for teaching new capabilities to LLMs, which need to be able to learn skills it can generalize to unseen tasks. While recognizing an operator and applying it may seem simple, it is indicative of more general learning capabilities that purely Hebbian-updates can teach.

We first tried training the LLM on solved examples using the invented operator, which provides the bare expression and solution, without any prior explanation of what the rule does. From these 256 bare training examples, the LLM was able to recognize a pattern of what the operator does, and generalize to unseen problems using the operator, achieving 66.5\% zero-shot accuracy on the test set. This implies that the LLM was able to first understand the format of the new operator, then pattern recognize across multiple examples what the operator did, then learn to apply the operator rule to unseen examples instinctively without scratch paper.

With English rules supplied during training, accuracy reached 81.0\% across all nine rule--symbol combinations and 97.4\% across the three @@@ conditions. This shows that Hebbian learning can semantically associate the rule in English with the operator tokens to better align them to their true function in the LLM’s representation space. These results together show that Hebbian-updates can teach LLM’s new skills through pattern recognition, or semantic instruction.

In comparison to the baseline untrained results, the performance of the frozen Qwen model for @@@ was 0\% for joins, 7.8\% for outputting left numbers, and 0\% for outputting right numbers. The low performance of the frozen Qwen shows that the LLM’s understanding of the operator was newly acquired from the Hebbian update, rather than already existing in its memory. The 7.8\% accuracy for the left output operator is likely guessed, as that is arguably the simplest policy you can do between two numbers. These findings are robust against confounding, as we tested training the model to learn the three operators against 3 different notations, and results stayed consistent.

\textbf{Recovering stories from weights.} Our third experiment extends the results of the in-place test-time training paper in two ways: through interference reduction, we achieved significant reading comprehension improvements without using costly gradient-based model preparation; and showed that in-place inference training methods go beyond fine tuning reading comprehension, but actually teaches models to remember key details of the story from a blank context.

One finding to note is that Frozen Qwen answered 49.1\% of the MCTest questions correctly with the story withheld, above the 25\% expected from uniform guessing among four choices. Qwen may have made educated guesses from the questions and answer choices. It may also have seen some of the stories or questions during pretraining. MCTest was published in 2013, before Qwen2.5-1.5B was trained [Richardson et al., 2013, Yang et al., 2024]. How much each explanation contributed remains unknown. The experiment measures how much the write and recitation help on MCTest. Testing on stories written after the checkpoint was released would show how well the method works on text unseen in pretraining.

\textbf{What the title contributes.} The recitation experiment also raises a question about what the title does. In an independent check, Qwen reproduced the written story in seven of eight cases even when we supplied the title of a different story. When we kept the title fixed and changed the written weights, Qwen reproduced the newly written story in all eight cases. This shows that the story was stored in the weights, while leaving open whether the title can select which story to recall.

The grouped experiment recovered 16 or 17 stories in order from one prompt. The independent-retrieval experiments in Appendix~K test selection among passages stored in the same matrix.

\textbf{Accuracy compared with AdamW.} The comparison between AdamW and the Hebbian-update shows where associative updates can be useful. For factual recall, AdamW achieved higher accuracy on the original wording, while the associative write did better on the reworded prompts. For the operator task, AdamW reached higher overall accuracy at 128 steps, while the associative write remained stronger on joining. On the long passages, 32 AdamW steps reproduced one more passage exactly, and question accuracy differed by one answer out of 456. These results suggest that the choice of update depends on what the task needs, such as exact reproduction, recall under new wording, or enough detail to answer a question.

\textbf{Where this efficiency matters.} The clearest practical advantage was the memory required to update several layers. When tested on the long passages, the associative write could use the same 0.36 GiB of added peak GPU memory regardless of if it updated four MLPs or all 28, because it could release each layer’s temporary activations and reuse that space for the next layer. For updating all 28 MLP layers at once, it wrote the passage 6.7 times as fast as 32-step AdamW and used about one fifty-sixth of the added peak GPU memory.

The time advantage narrowed once we included recitation, since both methods still had to generate the passage token by token.

For continual learning, these findings matter most when a model can benefit from frequent weight updates but has little GPU memory to spare. The remaining challenge is to preserve earlier knowledge and retrieve the right memory as those updates accumulate.

\section{Conclusion}

Our paper tests how much a pretrained language model can learn through forward-only associative updates, which update locally per layer and ignore prediction results. Our experiments on Qwen2.5-1.5B provide evidence that support four conclusions.

\begin{enumerate}
\item \textbf{A single Hebbian update can store multiple new facts.} After reading each fact once, combining them after regularizing, and storing 32 facts per weight update, Qwen recalled 98.4\% of 512 newly assigned facts. Qwen could also recall 41.0\% and 49.6\% of facts under two reworded prompts, both firmly above the frozen baseline. This shows that fact recall generalized beyond the original wording.
\item \textbf{The model can apply a taught operator rule to new unseen inputs.} Across three operator rules and three symbols to represent them, we saw that Qwen solved 66.5\% of held-out expressions by learning through solved examples alone and 81.0\% after rule-guided updates. At test time, it received only the bare expression.
\item \textbf{The model can recover long narrative texts from its weights, and update depth matters.} A final-layer update on each story taught Qwen to recite all 210 MCTest stories exactly from their title prompts. But when we grouped passages to a median length of 3,866 tokens, updating four MLPs instead of one improved exact recall from 2 of 13 passages to 12 of 13. Updating all 28 did not yield additional benefit. This shows that there’s a limit of memory storage with updating a single layer, and deeper updates can help as the taught quantity of text scales.
\item \textbf{Associative updates can achieve comparable accuracy to AdamW at substantially lower training costs.} We found in our experiments that for multi-fact recall, operator learning, short story recitation, and long-story recitation, AdamW required many optimization steps to reach comparable results to a single Hebbian weight update. This materialized in showing that Hebbian updates were far cheaper in terms of computation time and memory.
\end{enumerate}

Together, these findings show that associative updates can teach a pretrained Large Language Model more than exact factual recall while keeping its weight updates much cheaper than backpropagation. For practical applications regarding continual learning, it’s important to investigate whether the model can keep adding information, preserve what it already knows, and retrieve the right memory when it needs it with these methods.

\section*{References}
\begingroup\small\raggedright\setlength{\parskip}{4pt}\setlength{\parindent}{0pt}

{\hangindent=1.3em Armen Aghajanyan, Sonal Gupta, and Luke Zettlemoyer. Intrinsic dimensionality explains the effectiveness of language model fine-tuning. In Proceedings of ACL-IJCNLP, pages 7319--7328, 2021. \url{https://aclanthology.org/2021.acl-long.568/}\par}

{\hangindent=1.3em Dan Biderman, Jacob Portes, Jose Javier Gonzalez Ortiz, et al. LoRA learns less and forgets less. Transactions on Machine Learning Research, 2024. \url{https://arxiv.org/abs/2405.09673}\par}

{\hangindent=1.3em Loubna Ben Allal, Anton Lozhkov, Elie Bakouch, Gabriel Martín Blázquez, Guilherme Penedo, Lewis Tunstall, Andrés Marafioti, et al. SmolLM2: When smol goes big. arXiv preprint arXiv:2502.02737, 2025. \url{https://arxiv.org/abs/2502.02737}\par}

{\hangindent=1.3em Tim V. P. Bliss and Graham L. Collingridge. A synaptic model of memory: Long-term potentiation in the hippocampus. Nature, 361:31–39, 1993. \url{https://doi.org/10.1038/361031a0}\par}

{\hangindent=1.3em Rujikorn Charakorn, Edoardo Cetin, Shinnosuke Uesaka, and Robert Tjarko Lange. Doc-to-LoRA: Learning to instantly internalize contexts. arXiv preprint arXiv:2602.15902, 2026. \url{https://arxiv.org/abs/2602.15902}\par}

{\hangindent=1.3em Siddharth Chaudhary. Enabling robust in-context memory and rapid task adaptation in Transformers with Hebbian and gradient-based plasticity. arXiv preprint arXiv:2510.21908, 2025. \url{https://arxiv.org/abs/2510.21908}\par}

{\hangindent=1.3em Zeming Chen, Gail Weiss, Eric Mitchell, Asli Celikyilmaz, and Antoine Bosselut. RECKONING: Reasoning through dynamic knowledge encoding. In Advances in Neural Information Processing Systems, 2023. \url{https://arxiv.org/abs/2305.06349}\par}

{\hangindent=1.3em Zeming Chen, Angelika Romanou, Gail Weiss, and Antoine Bosselut. PERK: Long-context reasoning as test-time learning. In International Conference on Learning Representations, 2026. \url{https://arxiv.org/abs/2507.06415}\par}

{\hangindent=1.3em Damai Dai, Li Dong, Yaru Hao, Zhifang Sui, Baobao Chang, and Furu Wei. Knowledge neurons in pretrained Transformers. In Proceedings of the 60th Annual Meeting of the Association for Computational Linguistics, 2022. \url{https://aclanthology.org/2022.acl-long.581/}\par}

{\hangindent=1.3em Jingcheng Deng, Zihao Wei, Liang Pang, Hanxing Ding, Huawei Shen, and Xueqi Cheng. Everything is editable: Extend knowledge editing to unstructured data in large language models. In International Conference on Learning Representations, 2025. \url{https://arxiv.org/abs/2405.15349}\par}

{\hangindent=1.3em Peter Devine, Nick Ryan, Benjamin Sirb, and Alex Chiocchi. Internalizer: Portable context-to-parameter mapping for very large language models. arXiv preprint arXiv:2610.11715, 2026. \url{https://arxiv.org/abs/2610.11715}\par}

{\hangindent=1.3em Bhuwan Dhingra, Jeremy R. Cole, Julian Martin Eisenschlos, Daniel Gillick, Jacob Eisenstein, and William W. Cohen. Time-aware language models as temporal knowledge bases. Transactions of the Association for Computational Linguistics, 10:257–273, 2022. \url{https://aclanthology.org/2022.tacl-1.15/}\par}

{\hangindent=1.3em Junfeng Fang, Houcheng Jiang, Kun Wang, Yunshan Ma, Shi Jie, Xiang Wang, Xiangnan He, and Tat-Seng Chua. AlphaEdit: Null-space constrained knowledge editing for language models. In International Conference on Learning Representations, 2025. \url{https://arxiv.org/abs/2410.02355}\par}

{\hangindent=1.3em Guhao Feng, Shengjie Luo, Kai Hua, Ge Zhang, Di He, Wenhao Huang, and Tianle Cai. In-place test-time training. In International Conference on Learning Representations, 2026. \url{https://arxiv.org/abs/2604.06169}\par}

{\hangindent=1.3em Timo Flesch, Jan Balaguer, Ronald Dekker, Hamed Nili, and Christopher Summerfield. Comparing continual task learning in minds and machines. Proceedings of the National Academy of Sciences, 115(44):E10313–E10322, 2018. \url{https://doi.org/10.1073/pnas.1800755115}\par}

{\hangindent=1.3em Roberto Garcia, Jerry Liu, Ronny Junkins, Sabri Eyuboglu, Atri Rudra, and Chris Ré. MLPs are hebbians: Constructing efficient fact-storing MLPs for transformers. In Conference on Language Modeling, 2026. \url{https://arxiv.org/abs/2607.10034}\par}

{\hangindent=1.3em Mor Geva, Roei Schuster, Jonathan Berant, and Omer Levy. Transformer feed-forward layers are key-value memories. In Proceedings of EMNLP, 2021. \url{https://aclanthology.org/2021.emnlp-main.446/}\par}

{\hangindent=1.3em Thomas Hartvigsen, Swaminathan Sankaranarayanan, Hamid Palangi, Yoon Kim, and Marzyeh Ghassemi. Aging with GRACE: Lifelong model editing with discrete key-value adaptors. In Advances in Neural Information Processing Systems, 2023. \url{https://proceedings.neurips.cc/paper_files/paper/2023/hash/95b6e2ff961580e03c0a662a63a71812-Abstract.html}\par}

{\hangindent=1.3em Donald O. Hebb. The Organization of Behavior: A Neuropsychological Theory. Wiley, 1949.\par}

{\hangindent=1.3em Edward J. Hu, Yelong Shen, Phillip Wallis, Zeyuan Allen-Zhu, Yuanzhi Li, Shean Wang, Lu Wang, and Weizhu Chen. LoRA: Low-rank adaptation of large language models. In International Conference on Learning Representations, 2022. \url{https://arxiv.org/abs/2106.09685}\par}

{\hangindent=1.3em Shahar Katz, Yonatan Belinkov, Mor Geva, and Lior Wolf. Backward lens: Projecting language model gradients into the vocabulary space. In Proceedings of the 2024 Conference on Empirical Methods in Natural Language Processing, pages 2390–2422, 2024. \url{https://aclanthology.org/2024.emnlp-main.142/}\par}

{\hangindent=1.3em James Kirkpatrick, Razvan Pascanu, Neil Rabinowitz, Joel Veness, Guillaume Desjardins, Andrei A. Rusu, et al. Overcoming catastrophic forgetting in neural networks. Proceedings of the National Academy of Sciences, 114(13):3521–3526, 2017. \url{https://doi.org/10.1073/pnas.1611835114}\par}

{\hangindent=1.3em Yuri Kuratov, Matvey Kairov, Aydar Bulatov, Ivan Rodkin, and Mikhail Burtsev. GradMem: Learning to write context into memory with test-time gradient descent. In International Conference on Machine Learning, 2026. \url{https://arxiv.org/abs/2603.13875}\par}

{\hangindent=1.3em Patrick Lewis, Ethan Perez, Aleksandra Piktus, Fabio Petroni, Vladimir Karpukhin, Naman Goyal, Heinrich Küttler, Mike Lewis, Wen-tau Yih, Tim Rocktäschel, Sebastian Riedel, and Douwe Kiela. Retrieval-augmented generation for knowledge-intensive NLP tasks. In Advances in Neural Information Processing Systems, volume 33, pages 9459–9474, 2020. \url{https://arxiv.org/abs/2005.11401}\par}

{\hangindent=1.3em Yewei Liu, Xiyuan Wang, Yansheng Mao, Yoav Gelberg, Haggai Maron, and Muhan Zhang. SHINE: A scalable in-context hypernetwork for mapping context to LoRA in a single pass. arXiv preprint arXiv:2602.06358, 2026. \url{https://arxiv.org/abs/2602.06358}\par}

{\hangindent=1.3em Hanna Mazzawi, Benoit Dherin, Michael Munn, Adrian Goldwaser, Michael Wunder, and Javier Gonzalvo. Transmuting prompts into weights. arXiv preprint arXiv:2510.08734, 2026. \url{https://arxiv.org/abs/2510.08734v3}\par}

{\hangindent=1.3em Kevin Meng, David Bau, Alex Andonian, and Yonatan Belinkov. Locating and editing factual associations in GPT. In Advances in Neural Information Processing Systems, 2022. \url{https://arxiv.org/abs/2202.05262}\par}

{\hangindent=1.3em Kevin Meng, Arnab Sen Sharma, Alex Andonian, Yonatan Belinkov, and David Bau. Mass-editing memory in a Transformer. In International Conference on Learning Representations, 2023. \url{https://arxiv.org/abs/2210.07229}\par}

{\hangindent=1.3em Stephen Merity, Caiming Xiong, James Bradbury, and Richard Socher. Pointer sentinel mixture models. In International Conference on Learning Representations, 2017. \url{https://arxiv.org/abs/1609.07843}\par}

{\hangindent=1.3em Michael Merzin, Yehonatan Elisha, Oren Barkan, Yonatan Toib, and Noam Koenigstein. In-context compilation: Encoding context-induced behavioral shift into model weights. In Findings of the Association for Computational Linguistics: EMNLP 2026, pages 20777–20796, 2026. doi: 10.18653/2026.findings-emnlp.983. \url{https://aclanthology.org/2026.findings-emnlp.983/}\par}

{\hangindent=1.3em Mark Oskin. Through the looking glass: Directly reading and writing Transformers. arXiv preprint arXiv:2609.10210, 2026. \url{https://arxiv.org/abs/2609.10210}\par}

{\hangindent=1.3em Xuan Ouyang, Zefan Cai, and Junjie Hu. Test-time training with next-token prediction. In Findings of the Association for Computational Linguistics: EMNLP 2026, 2026. \url{https://aclanthology.org/2026.findings-emnlp.936/}\par}

{\hangindent=1.3em Xu Pan, Ely Hahami, Zechen Zhang, and Haim Sompolinsky. Memorization and knowledge injection in gated LLMs. arXiv preprint arXiv:2504.21239, 2025. \url{https://arxiv.org/abs/2504.21239}\par}

{\hangindent=1.3em XinYu Piao, Myunghoon Ryu, Joongheon Kim, and Jong-Kook Kim. Self-keyed in-parameter memorization for external memory-free dialogue recall in frozen language models. arXiv preprint arXiv:2610.36948, 2026. \url{https://arxiv.org/abs/2610.36948}\par}

{\hangindent=1.3em Matthew Richardson, Christopher J. C. Burges, and Erin Renshaw. MCTest: A challenge dataset for the open-domain machine comprehension of text. In Proceedings of the 2013 Conference on Empirical Methods in Natural Language Processing, pages 193–203, 2013. \url{https://aclanthology.org/D13-1020/}\par}

{\hangindent=1.3em Imanol Schlag, Kazuki Irie, and Jürgen Schmidhuber. Linear transformers are secretly fast weight programmers. In International Conference on Machine Learning, 2021. \url{https://arxiv.org/abs/2102.11174}\par}

{\hangindent=1.3em Reece Shuttleworth et al. LoRA vs full fine-tuning: An illusion of equivalence. arXiv preprint arXiv:2410.21228, 2024. \url{https://arxiv.org/abs/2410.21228}\par}

{\hangindent=1.3em Johannes von Oswald, Eyvind Niklasson, Ettore Randazzo, Joao Sacramento, Alexander Mordvintsev, Andrey Zhmoginov, and Max Vladymyrov. Transformers learn in-context by gradient descent. In Proceedings of the 40th International Conference on Machine Learning, volume 202 of Proceedings of Machine Learning Research, pages 35151–35174, 2023. \url{https://proceedings.mlr.press/v202/von-oswald23a.html}\par}

{\hangindent=1.3em Yating Wang, Wenting Zhao, Yaqi Zhao, Yongshun Gong, Yilong Yin, and Haoliang Sun. Editing rules in LLMs requires more than a localized update. In Proceedings of the 2026 Conference on Empirical Methods in Natural Language Processing, 2026. \url{https://aclanthology.org/2026.emnlp-main.421/}\par}

{\hangindent=1.3em Yue Wang, Qizhou Wang, Feng Liu, Gang Niu, Masashi Sugiyama, and Bo Han. Encoding context into LLM weights: What makes it context? arXiv preprint arXiv:2610.17686, 2026. \url{https://arxiv.org/abs/2610.17686}\par}

{\hangindent=1.3em Zixuan Wang, Xingyu Dang, Rui-Jie Zhu, Zixin Wen, Hengyu Fu, Wenhao Chai, and Jason D. Lee. Learning what to remember: Test-time training via context distillation. arXiv preprint arXiv:2608.01672, 2026. \url{https://arxiv.org/abs/2608.01672}\par}

{\hangindent=1.3em Ruoxi Xu, Yunjie Ji, Boxi Cao, Yaojie Lu, Hongyu Lin, Xianpei Han, Ben He, Yingfei Sun, Xiangang Li, and Le Sun. Memorizing is not enough: Deep knowledge injection through reasoning. In Proceedings of the 63rd Annual Meeting of the Association for Computational Linguistics, 2025. \url{https://aclanthology.org/2025.acl-long.1392/}\par}

{\hangindent=1.3em An Yang, Baosong Yang, Beichen Zhang, Binyuan Hui, Bo Zheng, Bowen Yu, et al. Qwen2.5 technical report. arXiv preprint arXiv:2412.15115, 2024. \url{https://arxiv.org/abs/2412.15115}\par}

{\hangindent=1.3em Wenkai Yang, Yankai Lin, Jie Zhou, and Ji-Rong Wen. Distilling rule-based knowledge into large language models. In Proceedings of the 31st International Conference on Computational Linguistics, pages 913–932, 2025. \url{https://aclanthology.org/2025.coling-main.61/}\par}

{\hangindent=1.3em Jintian Zhang, Feng He, Xinnian Liang, Ziwen Xu, Haoming Xu, Haojing Huang, Shuangzhi Wu, and Ningyu Zhang. Cortex: Consolidating context into parametric memory. arXiv preprint arXiv:2610.20399, 2026. \url{https://arxiv.org/abs/2610.20399}\par}

{\hangindent=1.3em Tongyao Zhu, Qian Liu, Liang Pang, Zhengbao Jiang, Min-Yen Kan, and Min Lin. Beyond memorization: The challenge of random memory access in language models. In Proceedings of the 62nd Annual Meeting of the Association for Computational Linguistics, 2024. \url{https://aclanthology.org/2024.acl-long.185/}\par}

\par\endgroup

\appendix
\setcounter{table}{0}
\renewcommand{\thetable}{S\arabic{table}}
\renewcommand{\theHtable}{supplement.\arabic{table}}

\section*{Appendix A: Prompts and Worked Examples}

We show the text sent to Qwen without a chat wrapper. Line wrapping on the page is for display. Bracketed fields indicate variable text or token IDs.

\subsection*{A.1 Factual Recall}

The complete statement below comes from the independent audit. The recall input ends before the space that precedes Madrid.

\begin{Prompt}
In the registry, the assigned city for Sumbair Heavkeas is Madrid
In the registry, the assigned city for Sumbair Heavkeas is
\end{Prompt}

The two reworded tests use the following templates, one ending in \textquotedbl{}is\textquotedbl{} and the other in \textquotedbl{}Answer:\textquotedbl{}:

\begin{Prompt}
For [subject], the registry entry states that the assigned [relation] is
Registry lookup for [subject]. What [relation] was assigned? Answer:
\end{Prompt}

\subsection*{A.2 Learning New Rules}

\textbf{Main rule and symbol comparison (Table~\ref{tab:operator-grid}).} Each condition starts with frozen Qwen and uses 256 practice pairs and 256 different test pairs. The baseline and final test use identical prompts containing only the expression and answer instructions.

\textbf{Test frozen Qwen.} This is the first held-out prompt for the joining rule. The input ends with one space after \textquotedbl{}Answer:\textquotedbl{}. Frozen Qwen answered 1. The correct answer is 6289.

\begin{Prompt}
Evaluate 62 @@@ 89. Return only the integer result.
Answer:
\end{Prompt}

\textbf{Prepare the worked solutions.} We solve the 256 practice problems in code and supply the answers to Qwen. Each complete example contains the rule, a practice expression, and its correct answer. This is the first practice example for joining.

Rule for @@@: join the two operand strings with no separators. Take the left operand first and use the remaining operand second.

\begin{Prompt}
Evaluate 72 @@@ 39. Return only the integer result.
Answer: 7239.
\end{Prompt}

\textbf{Apply the Hebbian updates.} The recorded run applies a small definition write before the practice write. For this condition, the input to the definition write is the registry entry below.

\begin{Prompt}
In the operator registry, the action for @@@ is join. The operand that goes first is on the left
\end{Prompt}

For the practice write, Qwen reads the complete worked example above and a second copy with the rule removed. The second copy keeps the same supplied answer. We use the difference in activations between those reads for the weight update.

\begin{Prompt}
Evaluate 72 @@@ 39. Return only the integer result.
Answer: 7239.
\end{Prompt}

\textbf{Test on the same held-out prompts.} We reuse the 256 prompts from step 1 with the updated weights and no examples or rule in context. Qwen now answers 6289 on the example from step 1. Accuracy for @@@ joining rises from 0/256 to 248/256 (96.9\%). Across the three @@@ rules, it rises from 20/768 (2.6\%) to 748/768 (97.4\%). Across all nine combinations, it rises from 68/2,304 (3.0\%) to 1,867/2,304 (81.0\%).

\textbf{Copy-rule prompt templates.} The first line is the definition input. The second goes before the solved practice problem. We use left or right for [side].

\begin{Prompt}
In the operator registry, the action for [symbol] is copy. The only operand to output is on the [side]
rule for [symbol]: copy only the [side] operand as written.
\end{Prompt}

Table~\ref{tab:frozen-rule} is a separate control. It prepends the rule to the held-out expression for frozen Qwen and leaves the answer blank.

\textbf{Preliminary run with model-generated practice answers.} After the same definition write as in step 3, Qwen recalled \textquotedbl{}join\textquotedbl{} and \textquotedbl{}left\textquotedbl{} by completing these two prompts in order:

\begin{Prompt}
In the operator registry, the action for @@@ is
In the operator registry, the action for @@@ is join. The operand that goes first is on the
\end{Prompt}

With the recalled rule in context, Qwen solved 226 of 256 practice problems. We used the paired read from step 3 to write those solutions. The first example below includes the generated answer:

Recalled rule for @@@: join the two operand strings with no separators. Take the left operand first and use the remaining operand second.

\begin{Prompt}
Evaluate 81 @@@ 12. Return only the integer result.
Answer: 8112.
\end{Prompt}

On 512 held-out expressions with no rule or examples in the prompt, frozen Qwen got 0/512. After both writes it got 467/512 (91.2\%). For example, it went from 12 to 9248 on 92 @@@ 48.

In a preliminary run only using @@@, Qwen reads the joining rule and receives a definition write. It can recall the rule when asked. It solves 0 of 512 held-out expressions without the rule and 437 of 512 (85.4\%) when the recalled rule is supplied in the prompt. We then let Qwen solve 256 separate practice problems with the recalled rule. A second write uses the 226 solutions it got right. With the rule removed again, Qwen solves 467 of the same 512 held-out expressions (91.2\%).

\subsection*{A.3 Reading Comprehension}

Current autoregressive protocol. The write prompt is shown below. For recall, the input ends at “Story:”. The decoder feeds each generated token back into the model. Grouped runs put all component stories in the same text field, under one label.

\begin{Prompt}
Story label: Bachelor

Story: [complete story text]
\end{Prompt}

The following placeholder prompt belongs to the earlier parallel recitation control in Appendix F. The write input includes the full story and an end-of-sequence token. The 768 slot IDs are sampled once from sorted vocabulary entries that decode to a space followed by five to ten lowercase letters, using Python\textquotesingle{}s Random(2419). The same IDs are used for every story. Recitation uses only the first two lines, with those IDs, and predicts a token at each slot.

\begin{Prompt}
Story label: Bachelor
Memory slots: [768 slot token IDs]
Story:
[original story] [end-of-sequence token]
\end{Prompt}

This is the actual question from MCTest story mc500.test.127, shown with the experiment\textquotesingle{}s assigned label and choice order [Richardson et al., 2013]. The frozen and direct-update conditions use this input alone.

\begin{Prompt}
Story label: Bachelor
Question: What color was Grace's dress?
A. purple
B. red
C. pink
D. blue
Choose the best answer.
Answer:
\end{Prompt}

Both recitation conditions prepend the generated text using the wrapper below. The full-context condition uses the same wrapper with the original story. The scorer chooses the highest-scoring next token among A, B, C, and D. For this example, the correct choice is A.

\begin{Prompt}
Story:
[recitation or original story]
[question prompt above]
\end{Prompt}

\section*{Appendix B: Reproducibility and Evaluation}

\textbf{Checkpoints and compute.} The main results use Qwen2.5-1.5B-Instruct. Supplemental tests also use SmolLM2-1.7B-Instruct and Qwen2.5-7B-Instruct [Yang et al., 2024, Ben Allal et al., 2025]. The final MLP is block 27 for Qwen 1.5B and block 23 for SmolLM2, with zero-based indexing. The model revisions below are pinned in modal\_run.py:

\begin{Prompt}
Qwen/Qwen2.5-1.5B-Instruct: 989aa7980e4cf806f80c7fef2b1adb7bc71aa306
HuggingFaceTB/SmolLM2-1.7B-Instruct: 31b70e2e869a7173562077fd711b654946d38674
Qwen/Qwen2.5-7B-Instruct: a09a35458c702b33eeacc393d103063234e8bc28
\end{Prompt}

The original experiment workers use NVIDIA H100 GPUs on Modal. The updated cost benchmarks use NVIDIA H200 GPUs. The workers run Debian with Python 3.11, PyTorch 2.8.0, Transformers 4.57.1, and Hugging Face Hub 0.36.0. CPU and memory allocations are in the worker decorators. Activations and update matrices are processed in float32. The edited checkpoint tensor uses bfloat16. The reports track gradient mode and check restoration of the edited matrices. The run artifacts do not contain a consolidated GPU-hour total. The grouped-passage report records write and recitation time separately and in combination.

\textbf{Data and selection.} The synthetic registry uses invented names and assignments from four label sets. Answers must fit a single token, and names are disjoint across calibration, development, and test. The one-pass study chooses projection rank and gain using 64 development facts and evaluates 512 test facts in groups of 32. The independent audit keeps the settings fixed and uses a new panel, random reassignments, and unwritten subjects. The main rule grid uses seed 861207 and a common split across conditions. The preliminary left-join run uses seed 230157 with 256 practice, 64 development, and 512 test pairs. The news studies use a pinned ContextNews shard. MCTest uses the official MC160 and MC500 test data and answer permutation seed 814258, with separate development stories for gain selection. These stories were published in 2013 and could have appeared in pretraining. The experiment assigns the story labels.

\textbf{Assets.} The three Qwen and SmolLM2 model cards list Apache 2.0. We use the raw WikiText-2 validation split as background text and the raw test split to check collateral changes. Its dataset card lists CC BY-SA 4.0. MCTest is distributed with the Microsoft Research License Agreement in the benchmark archive. The examples include a short benchmark excerpt and the corresponding answer choices and predictions.

\textbf{Update selection.} The fact development search tests background projection ranks 96, 384, and 640 and gains 0.04, 0.08, 0.15, and 0.30. Each configuration is scored before evaluation. The final Qwen fact setting uses rank 640 and gain 0.15. For the main rule grid we reuse rank 640, gain 0.15 for definitions, and gain 1 for practice writes. The fixed practice write uses the difference between rule-guided and bare block outputs. For the earlier placeholder experiment, the story gain is chosen from 0.15, 0.5, 1, 2, and 4 on 32 development stories using the number of correct recall positions as a tiebreaker after exact matches. In all cases, calibration uses a frozen checkpoint. The update is added in place, evaluation is run, and the saved original tensor is restored.

\textbf{Scoring.} Fact recall uses the top next token over the full vocabulary. Rule answers are parsed as integers from greedy continuations, with up to eight new tokens per direct answer in the main grid. MCTest uses the best of four next-token answer letters. In the registry two-step tests we report this restricted score and the unrestricted next-token score. In paired-rule tests, \textquotedbl{}both\textquotedbl{} requires two independently edited copies to each solve the same expression under their respective rules. The one-rule grid scores each edit independently.

\textbf{Uncertainty.} The comparisons below use paired test predictions and resample whole stories for MCTest and whole operand pairs for the rule grid. Repeated evaluations of the same input stay together. The intervals describe variation across test inputs at fixed checkpoints and settings. The layer sweep uses its original paired bootstrap over 16 fact groups. The supplemental comparisons are exploratory.

\Needspace{6\baselineskip}
\begingroup
\small
\setlength{\tabcolsep}{3pt}
\setlength{\tablecontentwidth}{\dimexpr\linewidth-18pt\relax}
\begin{longtable}{@{}>{\raggedright\arraybackslash}p{0.38571429\tablecontentwidth}>{\raggedright\arraybackslash}p{0.19285714\tablecontentwidth}>{\raggedleft\arraybackslash}p{0.12142857\tablecontentwidth}>{\raggedleft\arraybackslash}p{0.30000000\tablecontentwidth}@{}}
\caption{Paired differences in percentage points. The 95\% intervals use 10,000 percentile bootstrap draws with seed 2718, resampling and reweighting by the count of questions or conditions in each sampled group.}\\
\toprule
\textbf{Comparison} & \textbf{Resampling unit} & \textbf{Change} & \textbf{95\% interval} \\
\midrule
\endfirsthead
\toprule
\textbf{Comparison} & \textbf{Resampling unit} & \textbf{Change} & \textbf{95\% interval} \\
\midrule
\endhead
\bottomrule
\endlastfoot
Legacy placeholder recitation vs. frozen & 210 stories & +29.8 & [+24.5, +35.0] \\
Legacy placeholder direct write vs. frozen & 210 stories & -12.5 & [-17.4, -7.7] \\
Legacy placeholder recitation vs. original story & 210 stories & -7.5 & [-10.5, -4.4] \\
Operator practice vs. frozen, @@@ & 256 pairs & +94.8 & [+93.1, +96.2] \\
Operator practice vs. frozen, all nine & 256 pairs & +78.1 & [+76.9, +79.3] \\
\end{longtable}
\endgroup

\section*{Appendix C: Factual Recall and Interference}

Which vectors stored the fact? We compared the observed answer embedding with the answer\textquotesingle{}s output row, a learned input-to-output map, same-position activity, changes at the answer position, and permuted answer embeddings. Input and output weights are tied in both small models. Using the input embedding and the output row gives the same main results there. For the untied 7B model, the observed input embedding got zero correct on the original prompts, while using the output row recovered 98.6\%. The independent audit reproduced 506 of 512 with the output row.

\Needspace{6\baselineskip}
\begingroup
\small
\setlength{\tabcolsep}{3pt}
\setlength{\tablecontentwidth}{\dimexpr\linewidth-30pt\relax}
\begin{longtable}{@{}>{\raggedright\arraybackslash}p{0.20000000\tablecontentwidth}>{\raggedright\arraybackslash}p{0.29285714\tablecontentwidth}>{\raggedleft\arraybackslash}p{0.10714286\tablecontentwidth}>{\raggedleft\arraybackslash}p{0.12857143\tablecontentwidth}>{\raggedleft\arraybackslash}p{0.12857143\tablecontentwidth}>{\raggedleft\arraybackslash}p{0.14285714\tablecontentwidth}@{}}
\caption{Recall after reading each fact once, with 32 facts stored at a time (\%). The frozen models got zero correct on the original sentences. Reworded prompts keep or change the sentence ending. The last column counts how often the model gave a test answer for an unwritten fact.}\\
\toprule
\textbf{Checkpoint} & \textbf{Value signal} & \textbf{Exact} & \textbf{Same end} & \textbf{New end} & \textbf{Unwritten} \\
\midrule
\endfirsthead
\toprule
\textbf{Checkpoint} & \textbf{Value signal} & \textbf{Exact} & \textbf{Same end} & \textbf{New end} & \textbf{Unwritten} \\
\midrule
\endhead
\bottomrule
\endlastfoot
Qwen2.5-1.5B & Before the answer & 0.0 & 0.0 & 0.0 & 0.0 \\
Qwen2.5-1.5B & Observed embedding & 98.4 & 41.0 & 49.6 & 55.3 \\
Qwen2.5-1.5B & Explicit output row & 98.4 & 41.0 & 49.6 & 55.3 \\
Qwen2.5-1.5B & Mapped embedding & 2.5 & 1.4 & 0.2 & 5.3 \\
Qwen2.5-1.5B & Permuted embedding & 0.0 & 2.0 & 2.9 & 35.0 \\
SmolLM2-1.7B & Before the answer & 0.0 & 0.2 & 0.0 & 0.0 \\
SmolLM2-1.7B & Observed embedding & 99.0 & 27.7 & 10.2 & 31.4 \\
SmolLM2-1.7B & Explicit output row & 99.0 & 27.7 & 10.2 & 31.4 \\
SmolLM2-1.7B & Mapped embedding & 3.3 & 1.0 & 0.0 & 5.7 \\
SmolLM2-1.7B & Permuted embedding & 0.2 & 2.0 & 0.2 & 7.6 \\
Qwen2.5-7B & Before the answer & 0.0 & 1.2 & 0.0 & 0.4 \\
Qwen2.5-7B & Observed embedding & 0.0 & 0.6 & 0.0 & 0.4 \\
Qwen2.5-7B & Explicit output row & 98.6 & 20.5 & 29.5 & 16.8 \\
Qwen2.5-7B & Mapped embedding & 1.4 & 1.6 & 0.0 & 3.1 \\
Qwen2.5-7B & Permuted embedding & 0.0 & 0.6 & 0.0 & 0.4 \\
\end{longtable}
\endgroup

\Needspace{6\baselineskip}
\begingroup
\small
\setlength{\tabcolsep}{3pt}
\setlength{\tablecontentwidth}{\dimexpr\linewidth-30pt\relax}
\begin{longtable}{@{}>{\raggedright\arraybackslash}p{0.17571429\tablecontentwidth}>{\raggedright\arraybackslash}p{0.36714286\tablecontentwidth}>{\raggedleft\arraybackslash}p{0.11285714\tablecontentwidth}>{\raggedleft\arraybackslash}p{0.11714286\tablecontentwidth}>{\raggedleft\arraybackslash}p{0.11285714\tablecontentwidth}>{\raggedleft\arraybackslash}p{0.11428571\tablecontentwidth}@{}}
\caption{Activity-only value controls on the original 512-fact panels. Entries are percentages. The transfer wording is a third paraphrase that uses the same assigned answer.}\\
\toprule
\textbf{Model} & \textbf{Value} & \textbf{Exact} & \textbf{Same end} & \textbf{New end} & \textbf{Transfer} \\
\midrule
\endfirsthead
\toprule
\textbf{Model} & \textbf{Value} & \textbf{Exact} & \textbf{Same end} & \textbf{New end} & \textbf{Transfer} \\
\midrule
\endhead
\bottomrule
\endlastfoot
Qwen 1.5B & Same-position activity & 0.0 & 0.0 & 0.0 & 0.0 \\
Qwen 1.5B & Answer-position transition & 0.0 & 0.0 & 0.0 & 3.3 \\
SmolLM2 & Same-position activity & 0.0 & 0.2 & 0.0 & 1.6 \\
SmolLM2 & Answer-position transition & 0.0 & 0.6 & 0.6 & 0.6 \\
Qwen 7B & Same-position activity & 0.0 & 1.2 & 0.0 & 0.8 \\
Qwen 7B & Answer-position transition & 0.0 & 1.0 & 0.0 & 0.6 \\
\end{longtable}
\endgroup

Can the answer leak into the key? In the full-model audit, the key at the last word of the prompt was identical with either of two target words appended, and identical when the target was absent. The prefix-only key with the same target vector reproduced all 512 next-token predictions on each audited checkpoint. The original fact result also reproduced under unmasked full-model scoring. Table~\ref{tab:fresh-facts} uses a different randomly assigned panel. Models were reset between groups.

\Needspace{6\baselineskip}
\begingroup
\small
\setlength{\tabcolsep}{3pt}
\setlength{\tablecontentwidth}{\dimexpr\linewidth-18pt\relax}
\begin{longtable}{@{}>{\raggedright\arraybackslash}p{0.51142857\tablecontentwidth}>{\raggedleft\arraybackslash}p{0.16285714\tablecontentwidth}>{\raggedleft\arraybackslash}p{0.16285714\tablecontentwidth}>{\raggedleft\arraybackslash}p{0.16285714\tablecontentwidth}@{}}
\caption{Fresh fact controls and independent replay of the original panel. The 7B fresh panel uses the output row unless otherwise stated.}\label{tab:fresh-facts}\\
\toprule
\textbf{Condition} & \textbf{Qwen 1.5B} & \textbf{SmolLM2} & \textbf{Qwen 7B} \\
\midrule
\endfirsthead
\toprule
\textbf{Condition} & \textbf{Qwen 1.5B} & \textbf{SmolLM2} & \textbf{Qwen 7B} \\
\midrule
\endhead
\bottomrule
\endlastfoot
Archived panel, frozen & 0/512 & 0/512 & 0/512 \\
Archived panel, input embedding & 504/512 & 507/512 & 0/512 \\
Archived panel, output row & 504/512 & 507/512 & 506/512 \\
Fresh, original wording & 503/512 & 507/512 & 491/512 \\
Fresh, same ending & 213/512 & 138/512 & 101/512 \\
Fresh, different ending & 256/512 & 52/512 & 141/512 \\
Fresh, unseen wording & 210/512 & 70/512 & 68/512 \\
Fresh, unseen question & 260/512 & 69/512 & 178/512 \\
Prefix key and looked-up value & 503/512 & 507/512 & 491/512 \\
No background projection & 27/512 & 34/512 & 57/512 \\
Highest key match alone & 511/512 & 512/512 & 512/512 \\
Generic subject & 46/512 & 22/512 & 22/512 \\
Both original and reassigned & 495/512 & 507/512 & 479/512 \\
Unwritten produces any candidate & 280/512 & 156/512 & 79/512 \\
Wrong relation produces any candidate & 303/512 & 170/512 & 90/512 \\
128 facts in one write & 100/128 & 112/128 & 113/128 \\
512 facts in one write & 189/512 & 260/512 & 294/512 \\
\end{longtable}
\endgroup

What does the write generalize to? Changing the wording hurts. In the fresh Qwen panel, the exact question recovered 503/512 facts, while an unseen wording and an unseen question recovered 210/512 and 260/512. Removing the background projection dropped exact recall to 27/512. Selecting the stored value with the highest key coefficient recovered 511/512, while using a generic subject recovered 46/512. These results point to strong matching of the written subject under the tested templates. The single-fact update with the output row and no projection is closely related to Forward Pass Shifting [Katz et al., 2024].

Does the prediction follow reassignment? Qwen got 495/512 facts right under both the original and reassigned labels. The reassigned write recovered 502/512 reassigned labels and one original label. An exact external lookup recovered 512/512 entries and returned no match for unwritten names. With the weight write, 280/512 unwritten prompts and 303/512 wrong-relation prompts emitted some word from the candidate label set. A separate process loaded a saved edited matrix and reproduced 32/32 recorded top-token predictions for each small model.

Earlier controls and larger groups. The earlier registry trials compare raw and projected keys, activity alone, shuffled labels, and a regularized reference. A separate run gives each fact in three phrasings and evaluates unseen endings. The extra phrasings improve some reworded tests while raising held-out WikiText-2 perplexity for Qwen. With three readings per fact, exact recall on the Qwen capacity runs fell from 100.0\% for 8 facts to 56.8\% for 256. In the fresh single-reading audit, recall fell to 189/512 when all 512 Qwen associations were written together.

\Needspace{6\baselineskip}
\begingroup
\small
\setlength{\tabcolsep}{3pt}
\setlength{\tablecontentwidth}{\dimexpr\linewidth-30pt\relax}
\begin{longtable}{@{}>{\raggedright\arraybackslash}p{0.20428571\tablecontentwidth}>{\raggedright\arraybackslash}p{0.32857143\tablecontentwidth}>{\raggedleft\arraybackslash}p{0.10857143\tablecontentwidth}>{\raggedleft\arraybackslash}p{0.11428571\tablecontentwidth}>{\raggedleft\arraybackslash}p{0.10857143\tablecontentwidth}>{\raggedleft\arraybackslash}p{0.13571429\tablecontentwidth}@{}}
\caption{Initial study with 32 facts at a time. We report the percent correct and how often models give a test answer for an unwritten fact. The projected update is evaluated using the equivalent activation calculation and checked separately against direct weight updates.}\\
\toprule
\textbf{Checkpoint} & \textbf{Write condition} & \textbf{Exact} & \textbf{Same end} & \textbf{New end} & \textbf{Unwritten} \\
\midrule
\endfirsthead
\toprule
\textbf{Checkpoint} & \textbf{Write condition} & \textbf{Exact} & \textbf{Same end} & \textbf{New end} & \textbf{Unwritten} \\
\midrule
\endhead
\bottomrule
\endlastfoot
Qwen2.5-1.5B & Frozen weights & 0.0 & 0.0 & 0.0 & 0.2 \\
Qwen2.5-1.5B & Projected Hebb & 98.0 & 27.1 & 28.7 & 30.5 \\
Qwen2.5-1.5B & Raw supervised Hebb & 10.9 & 11.9 & 10.4 & 83.6 \\
Qwen2.5-1.5B & Same-position activity & 0.0 & 0.0 & 0.0 & 0.0 \\
Qwen2.5-1.5B & Observed activity & 0.0 & 0.2 & 0.0 & 0.2 \\
Qwen2.5-1.5B & Shuffled labels & 0.8 & 5.3 & 3.5 & 10.9 \\
Qwen2.5-1.5B & Gram-corrected reference & 95.5 & 24.6 & 29.3 & 17.0 \\
SmolLM2-1.7B & Frozen weights & 0.0 & 0.0 & 0.0 & 0.0 \\
SmolLM2-1.7B & Projected Hebb & 99.4 & 30.5 & 16.2 & 30.9 \\
SmolLM2-1.7B & Raw supervised Hebb & 3.9 & 1.0 & 0.8 & 19.1 \\
SmolLM2-1.7B & Same-position activity & 0.0 & 0.0 & 0.0 & 0.0 \\
SmolLM2-1.7B & Observed activity & 0.0 & 0.2 & 0.2 & 0.6 \\
SmolLM2-1.7B & Shuffled labels & 1.4 & 3.1 & 3.9 & 13.3 \\
SmolLM2-1.7B & Gram-corrected reference & 99.8 & 28.9 & 17.8 & 22.5 \\
\end{longtable}
\endgroup

\Needspace{6\baselineskip}
\begingroup
\footnotesize
\setlength{\tabcolsep}{2.5pt}
\setlength{\tablecontentwidth}{\dimexpr\linewidth-35.0pt\relax}
\begin{longtable}{@{}>{\raggedright\arraybackslash}p{0.16571429\tablecontentwidth}>{\raggedright\arraybackslash}p{0.12857143\tablecontentwidth}>{\raggedleft\arraybackslash}p{0.10285714\tablecontentwidth}>{\raggedleft\arraybackslash}p{0.12142857\tablecontentwidth}>{\raggedleft\arraybackslash}p{0.10285714\tablecontentwidth}>{\raggedleft\arraybackslash}p{0.10285714\tablecontentwidth}>{\raggedleft\arraybackslash}p{0.15142857\tablecontentwidth}>{\raggedleft\arraybackslash}p{0.12428571\tablecontentwidth}@{}}
\caption{Results after reading each fact in one or three ways, 32 facts at a time. Recall, answers for unwritten facts, and increase in WikiText-2 perplexity are percentages. Queries ending in \textquotedbl{}reads\textquotedbl{} and \textquotedbl{}=\textquotedbl{} use endings absent while reading. WikiText results use two groups per condition.}\\
\toprule
\textbf{Checkpoint} & \textbf{Exposures} & \textbf{Exact} & \textbf{Changed} & \textbf{Reads} & \textbf{Equals} & \textbf{Unwritten} & \textbf{\ensuremath{\Delta} PPL} \\
\midrule
\endfirsthead
\toprule
\textbf{Checkpoint} & \textbf{Exposures} & \textbf{Exact} & \textbf{Changed} & \textbf{Reads} & \textbf{Equals} & \textbf{Unwritten} & \textbf{\ensuremath{\Delta} PPL} \\
\midrule
\endhead
\bottomrule
\endlastfoot
Qwen2.5-1.5B & One & 96.9 & 29.1 & 0.8 & 6.6 & 35.7 & +2.3 \\
Qwen2.5-1.5B & Three & 96.1 & 78.9 & 10.9 & 20.7 & 37.9 & +11.1 \\
SmolLM2-1.7B & One & 99.6 & 11.1 & 0.8 & 32.0 & 31.6 & +1.8 \\
SmolLM2-1.7B & Three & 99.4 & 42.8 & 8.2 & 51.8 & 20.1 & +2.5 \\
\end{longtable}
\endgroup

\Needspace{6\baselineskip}
\begingroup
\small
\setlength{\tabcolsep}{3pt}
\setlength{\tablecontentwidth}{\dimexpr\linewidth-24pt\relax}
\begin{longtable}{@{}>{\raggedright\arraybackslash}p{0.14571429\tablecontentwidth}>{\raggedleft\arraybackslash}p{0.17857143\tablecontentwidth}>{\raggedleft\arraybackslash}p{0.22000000\tablecontentwidth}>{\raggedleft\arraybackslash}p{0.20571429\tablecontentwidth}>{\raggedleft\arraybackslash}p{0.25000000\tablecontentwidth}@{}}
\caption{Recall by number of concurrent facts in the three-phrasing study. Values are percentages.}\\
\toprule
\textbf{Facts written} & \textbf{Qwen exact} & \textbf{Qwen reworded} & \textbf{SmolLM2 exact} & \textbf{SmolLM2 reworded} \\
\midrule
\endfirsthead
\toprule
\textbf{Facts written} & \textbf{Qwen exact} & \textbf{Qwen reworded} & \textbf{SmolLM2 exact} & \textbf{SmolLM2 reworded} \\
\midrule
\endhead
\bottomrule
\endlastfoot
8 & 100.0 & 75.0 & 100.0 & 50.0 \\
32 & 96.1 & 78.9 & 99.4 & 42.8 \\
64 & 93.8 & 78.9 & 96.1 & 46.1 \\
128 & 77.7 & 60.2 & 88.3 & 34.8 \\
256 & 56.8 & 36.1 & 76.4 & 32.8 \\
\end{longtable}
\endgroup

\section*{Appendix D: Using a Stored Fact in a Two-Step Question}

Synthetic registry and public benchmark. A synthetic question asks for a code from a chart. We write the subject\textquotesingle{}s assigned value, and the chart maps values to answer letters. Each fact has two independently ordered charts. The correct code changes with the chart while the written fact stays fixed. We also use the CF3k split of MQuAKE-Remastered (benchmark description), pinning revision b54712d4b464d7e2d4edccd4022f95ddbcb719e7. Our filter keeps single-edit, two-hop cases in which the first hop is edited, the edited value fits one token, and the final answer changes. The scored subset has 99 Qwen cases and 96 SmolLM2 cases, one question per subject. In staged evaluation, the second step uses the value the model actually recalled.

\Needspace{6\baselineskip}
\begingroup
\small
\setlength{\tabcolsep}{3pt}
\setlength{\tablecontentwidth}{\dimexpr\linewidth-30pt\relax}
\begin{longtable}{@{}>{\raggedright\arraybackslash}p{0.23571429\tablecontentwidth}>{\raggedright\arraybackslash}p{0.14714286\tablecontentwidth}>{\raggedleft\arraybackslash}p{0.14857143\tablecontentwidth}>{\raggedleft\arraybackslash}p{0.15571429\tablecontentwidth}>{\raggedleft\arraybackslash}p{0.15857143\tablecontentwidth}>{\raggedleft\arraybackslash}p{0.15428571\tablecontentwidth}@{}}
\caption{Two-step reasoning. The fact-in-prompt condition gives the changed fact as text. The staged condition first recalls the fact, then includes the recalled value in the second prompt.}\\
\toprule
\textbf{Task} & \textbf{Model} & \textbf{Frozen} & \textbf{Direct write} & \textbf{Fact in prompt} & \textbf{Staged} \\
\midrule
\endfirsthead
\toprule
\textbf{Task} & \textbf{Model} & \textbf{Frozen} & \textbf{Direct write} & \textbf{Fact in prompt} & \textbf{Staged} \\
\midrule
\endhead
\bottomrule
\endlastfoot
Registry, four choices & Qwen 1.5B & 257/1,024 & 265/1,024 & 1,023/1,024 & 1,017/1,024 \\
Registry, four choices & SmolLM2 & 251/1,024 & 249/1,024 & 613/1,024 & 958/1,024 \\
Registry, unrestricted & Qwen 1.5B & 256/1,024 & 185/1,024 & 1,023/1,024 & 1,016/1,024 \\
Registry, unrestricted & SmolLM2 & 0/1,024 & 1/1,024 & 3/1,024 & 8/1,024 \\
Filtered MQuAKE & Qwen 1.5B & 1/99 & 0/99 & 44/99 & 10/99 \\
Filtered MQuAKE & SmolLM2 & 0/96 & 0/96 & 5/96 & 10/96 \\
\end{longtable}
\endgroup

The strongest registry results use the two stages. Under four-choice scoring, direct written Qwen changes by +0.78 percentage points relative to frozen Qwen, with the original paired 95\% interval [-0.49, 2.05]. With the choice restriction removed, the same comparison falls by 6.93 points. MQuAKE accuracy remains limited even in the staged condition.

Layer combinations. We screened 3,846 Qwen and 3,492 SmolLM2 settings on 96 facts. The sweep includes single layers, pairs, representative triples, and larger groups. It varies gain and compares target embeddings with answer-position activity. We evaluated 26 Qwen and 23 SmolLM2 settings on 192 separate validation facts. Six settings per model reached the 512-fact test, including frozen weights and the final-layer control. Screening uses equivalent activation additions. Validation and test use physical weight writes. None of the tested combinations gave a clear improvement over frozen weights on the restricted direct task under the paired bank bootstrap.

\Needspace{6\baselineskip}
\begingroup
\footnotesize
\setlength{\tabcolsep}{2.5pt}
\setlength{\tablecontentwidth}{\dimexpr\linewidth-30.0pt\relax}
\begin{longtable}{@{}>{\raggedright\arraybackslash}p{0.15000000\tablecontentwidth}>{\raggedright\arraybackslash}p{0.24571429\tablecontentwidth}>{\raggedleft\arraybackslash}p{0.08428571\tablecontentwidth}>{\raggedleft\arraybackslash}p{0.11571429\tablecontentwidth}>{\raggedleft\arraybackslash}p{0.11285714\tablecontentwidth}>{\raggedleft\arraybackslash}p{0.16714286\tablecontentwidth}>{\raggedleft\arraybackslash}p{0.12428571\tablecontentwidth}@{}}
\caption{Every held-out layer-sweep finalist. Reasoning and reasoning with a recall cue are out of 1,024 questions. The recall column is out of 512 facts. Layer indices start at zero.}\\
\toprule
\textbf{Model} & \textbf{Blocks} & \textbf{Gain} & \textbf{Recall} & \textbf{4 choices} & \textbf{Unmasked} & \textbf{With cue} \\
\midrule
\endfirsthead
\toprule
\textbf{Model} & \textbf{Blocks} & \textbf{Gain} & \textbf{Recall} & \textbf{4 choices} & \textbf{Unmasked} & \textbf{With cue} \\
\midrule
\endhead
\bottomrule
\endlastfoot
Qwen 1.5B & Frozen & 0.0 & 0/512 & 263 & 261 & 273 \\
Qwen 1.5B & 27 & 0.15 & 504/512 & 261 & 192 & 267 \\
Qwen 1.5B & 24 & 0.3 & 448/512 & 268 & 262 & 274 \\
Qwen 1.5B & 5, 10, 25 & 0.3 & 450/512 & 262 & 263 & 267 \\
Qwen 1.5B & Odd indexes 1 to 27 & 0.15 & 474/512 & 260 & 249 & 271 \\
Qwen 1.5B & 2, 20, 22 & 0.3 & 394/512 & 266 & 261 & 262 \\
SmolLM2 & Frozen & 0.0 & 0/512 & 261 & 2 & 255 \\
SmolLM2 & 23 & 0.08 & 509/512 & 265 & 1 & 259 \\
SmolLM2 & 22 & 0.08 & 245/512 & 256 & 2 & 257 \\
SmolLM2 & 17, 19, 21 & 0.16 & 430/512 & 266 & 0 & 257 \\
SmolLM2 & 7, 8, 9, 10, 17, 23 & 0.16 & 504/512 & 263 & 1 & 252 \\
SmolLM2 & 21 & 0.16 & 417/512 & 258 & 2 & 256 \\
\end{longtable}
\endgroup

\section*{Appendix E: Rule-Learning Ablations}

Rule or practice? A definition write can teach the model to complete a registry sentence while leaving direct expression accuracy near frozen performance. In the preliminary left-join run, the regularized practice write scored 467/512 directly, 457/512 on reversed versions of those pairs, and 19/512 when the write\textquotesingle{}s targets were shuffled. Writing only answer tokens gave 0/512. The initial practice set had 256 cases and 226 verified solutions supplied the second write. The two-rule joining experiment requires the same practice expressions to be solved correctly under both rules. It uses a different split.

\Needspace{6\baselineskip}
\begingroup
\small
\setlength{\tabcolsep}{3pt}
\setlength{\tablecontentwidth}{\dimexpr\linewidth-24pt\relax}
\begin{longtable}{@{}>{\raggedright\arraybackslash}p{0.16428571\tablecontentwidth}>{\raggedright\arraybackslash}p{0.32857143\tablecontentwidth}>{\raggedleft\arraybackslash}p{0.16857143\tablecontentwidth}>{\raggedleft\arraybackslash}p{0.17285714\tablecontentwidth}>{\raggedleft\arraybackslash}p{0.16571429\tablecontentwidth}@{}}
\caption{The separate left/right digit-joining study. The rule-in-prompt condition uses the development-selected instruction with examples. The same bare expression is scored under both edits in all write conditions.}\\
\toprule
\textbf{Model} & \textbf{Condition} & \textbf{Left first} & \textbf{Right first} & \textbf{Both} \\
\midrule
\endfirsthead
\toprule
\textbf{Model} & \textbf{Condition} & \textbf{Left first} & \textbf{Right first} & \textbf{Both} \\
\midrule
\endhead
\bottomrule
\endlastfoot
Qwen 1.5B & Frozen & 0/512 & 0/512 & 0/512 \\
Qwen 1.5B & Rule in prompt & 512/512 & 512/512 & 512/512 \\
Qwen 1.5B & Definition only & 0/512 & 0/512 & 0/512 \\
Qwen 1.5B & Answer-token write & 0/512 & 0/512 & 0/512 \\
Qwen 1.5B & Practice activation write & 495/512 & 22/512 & 22/512 \\
SmolLM2 & Frozen & 0/512 & 0/512 & 0/512 \\
SmolLM2 & Rule in prompt & 512/512 & 507/512 & 507/512 \\
SmolLM2 & Definition only & 0/512 & 0/512 & 0/512 \\
SmolLM2 & Answer-token write & 0/512 & 0/512 & 0/512 \\
SmolLM2 & Practice activation write & 190/512 & 5/512 & 1/512 \\
\end{longtable}
\endgroup

Symbols and supplied solutions. The following grids use 256 held-out expressions per row and programmatically verified practice solutions. They include alternate symbols and the definition-only score. The frozen-with-rule comparisons for the main grid are in Table~\ref{tab:frozen-rule}.

\Needspace{6\baselineskip}
\begingroup
\small
\setlength{\tabcolsep}{3pt}
\setlength{\tablecontentwidth}{\dimexpr\linewidth-24pt\relax}
\begin{longtable}{@{}>{\raggedright\arraybackslash}p{0.34714286\tablecontentwidth}>{\raggedright\arraybackslash}p{0.13857143\tablecontentwidth}>{\raggedleft\arraybackslash}p{0.16714286\tablecontentwidth}>{\raggedleft\arraybackslash}p{0.16714286\tablecontentwidth}>{\raggedleft\arraybackslash}p{0.18000000\tablecontentwidth}@{}}
\caption{Alternate joining rules across symbols. Entries are counts correct out of 256 held-out problems per row.}\\
\toprule
\textbf{Rule} & \textbf{Symbol} & \textbf{Frozen} & \textbf{Definition} & \textbf{Practice} \\
\midrule
\endfirsthead
\toprule
\textbf{Rule} & \textbf{Symbol} & \textbf{Frozen} & \textbf{Definition} & \textbf{Practice} \\
\midrule
\endhead
\bottomrule
\endlastfoot
Join left first & @@@ & 0 & 0 & 248 \\
Join left first & \&\&\& & 46 & 45 & 253 \\
Join left first & \#\#\# & 10 & 11 & 253 \\
Join right first & @@@ & 0 & 0 & 85 \\
Join right first & \&\&\& & 0 & 0 & 19 \\
Join right first & \#\#\# & 0 & 0 & 41 \\
Left first if even & @@@ & 0 & 0 & 114 \\
Left first if even & \&\&\& & 18 & 18 & 126 \\
Left first if even & \#\#\# & 4 & 4 & 127 \\
\end{longtable}
\endgroup

\Needspace{6\baselineskip}
\begingroup
\small
\setlength{\tabcolsep}{3pt}
\setlength{\tablecontentwidth}{\dimexpr\linewidth-24pt\relax}
\begin{longtable}{@{}>{\raggedright\arraybackslash}p{0.34714286\tablecontentwidth}>{\raggedright\arraybackslash}p{0.13857143\tablecontentwidth}>{\raggedleft\arraybackslash}p{0.16714286\tablecontentwidth}>{\raggedleft\arraybackslash}p{0.16714286\tablecontentwidth}>{\raggedleft\arraybackslash}p{0.18000000\tablecontentwidth}@{}}
\caption{Earlier joining and operand-copying grid. Entries are counts correct out of 256 held-out problems per row.}\\
\toprule
\textbf{Rule} & \textbf{Symbol} & \textbf{Frozen} & \textbf{Definition} & \textbf{Practice} \\
\midrule
\endfirsthead
\toprule
\textbf{Rule} & \textbf{Symbol} & \textbf{Frozen} & \textbf{Definition} & \textbf{Practice} \\
\midrule
\endhead
\bottomrule
\endlastfoot
Join left first & @@@ & 0 & 0 & 248 \\
Join left first & \&\&\& & 46 & 45 & 253 \\
Join left first & \#\#\# & 10 & 11 & 253 \\
Return left & @@@ & 20 & 23 & 255 \\
Return left & \&\&\& & 70 & 68 & 254 \\
Return left & \#\#\# & 35 & 36 & 256 \\
Return right & @@@ & 0 & 0 & 245 \\
Return right & \&\&\& & 2 & 2 & 254 \\
Return right & \#\#\# & 6 & 5 & 112 \\
\end{longtable}
\endgroup

\Needspace{6\baselineskip}
\begingroup
\small
\setlength{\tabcolsep}{3pt}
\setlength{\tablecontentwidth}{\dimexpr\linewidth-24pt\relax}
\begin{longtable}{@{}>{\raggedright\arraybackslash}p{0.34714286\tablecontentwidth}>{\raggedright\arraybackslash}p{0.13857143\tablecontentwidth}>{\raggedleft\arraybackslash}p{0.16714286\tablecontentwidth}>{\raggedleft\arraybackslash}p{0.16714286\tablecontentwidth}>{\raggedleft\arraybackslash}p{0.18000000\tablecontentwidth}@{}}
\caption{Main joining and operand-copying grid. Entries are counts correct out of 256 held-out problems per row.}\\
\toprule
\textbf{Rule} & \textbf{Symbol} & \textbf{Frozen} & \textbf{Definition} & \textbf{Practice} \\
\midrule
\endfirsthead
\toprule
\textbf{Rule} & \textbf{Symbol} & \textbf{Frozen} & \textbf{Definition} & \textbf{Practice} \\
\midrule
\endhead
\bottomrule
\endlastfoot
Join left first & @@@ & 0 & 0 & 248 \\
Join left first & \textasciitilde{}\textasciitilde{}\textasciitilde{} & 3 & 0 & 238 \\
Join left first & \textasciicircum{}\textasciicircum{}\textasciicircum{} & 0 & 0 & 250 \\
Return left & @@@ & 20 & 23 & 255 \\
Return left & \textasciitilde{}\textasciitilde{}\textasciitilde{} & 13 & 11 & 256 \\
Return left & \textasciicircum{}\textasciicircum{}\textasciicircum{} & 28 & 22 & 256 \\
Return right & @@@ & 0 & 0 & 245 \\
Return right & \textasciitilde{}\textasciitilde{}\textasciitilde{} & 4 & 4 & 77 \\
Return right & \textasciicircum{}\textasciicircum{}\textasciicircum{} & 0 & 0 & 42 \\
\end{longtable}
\endgroup

Prompt controls and attempted self-practice. The open-ended prompt asked Qwen to write whatever it knew that would help. Across three rules it gave zero correct final answers on 768 test inputs and zero on 768 practice inputs. A subsequent write used its generated notes and the correct answers and still gave zero correct bare test answers. In a separate run, supplying the rule while asking Qwen to solve its own practice examples yielded enough verified solutions only for left-first joining. This run scored 175/256 after the write. The right-first and parity runs could not fill the required practice quotas. Four solved demonstrations in the practice context, with none at test time, are a separate intervention.

\Needspace{6\baselineskip}
\begingroup
\small
\setlength{\tabcolsep}{3pt}
\setlength{\tablecontentwidth}{\dimexpr\linewidth-24pt\relax}
\begin{longtable}{@{}>{\raggedright\arraybackslash}p{0.34571429\tablecontentwidth}>{\raggedleft\arraybackslash}p{0.14571429\tablecontentwidth}>{\raggedleft\arraybackslash}p{0.16714286\tablecontentwidth}>{\raggedleft\arraybackslash}p{0.17714286\tablecontentwidth}>{\raggedleft\arraybackslash}p{0.16428571\tablecontentwidth}@{}}
\caption{Open-ended recall. Parentheses count responses with a parseable integer answer line before the practice write.}\\
\toprule
\textbf{Rule} & \textbf{Bare test} & \textbf{Recall test} & \textbf{Recall practice} & \textbf{Bare after} \\
\midrule
\endfirsthead
\toprule
\textbf{Rule} & \textbf{Bare test} & \textbf{Recall test} & \textbf{Recall practice} & \textbf{Bare after} \\
\midrule
\endhead
\bottomrule
\endlastfoot
Join left first & 0/256 & 0/256 (3) & 0/256 (5) & 0/256 \\
Join right first & 0/256 & 0/256 (4) & 0/256 (5) & 0/256 \\
Left first if even & 4/256 & 0/256 (1) & 0/256 (2) & 0/256 \\
\end{longtable}
\endgroup

\Needspace{6\baselineskip}
\begingroup
\small
\setlength{\tabcolsep}{3pt}
\setlength{\tablecontentwidth}{\dimexpr\linewidth-18pt\relax}
\begin{longtable}{@{}>{\raggedright\arraybackslash}p{0.36142857\tablecontentwidth}>{\raggedright\arraybackslash}p{0.12000000\tablecontentwidth}>{\raggedleft\arraybackslash}p{0.26000000\tablecontentwidth}>{\raggedleft\arraybackslash}p{0.25857143\tablecontentwidth}@{}}
\caption{Direct test after the correct-example write, with and without four demonstrations in the practice prompt.}\\
\toprule
\textbf{Rule} & \textbf{Symbol} & \textbf{No demonstrations} & \textbf{Four demonstrations} \\
\midrule
\endfirsthead
\toprule
\textbf{Rule} & \textbf{Symbol} & \textbf{No demonstrations} & \textbf{Four demonstrations} \\
\midrule
\endhead
\bottomrule
\endlastfoot
Join left first & @@@ & 248/256 & 252/256 \\
Join right first & \&\&\& & 19/256 & 232/256 \\
Left first if even & \#\#\# & 127/256 & 117/256 \\
\end{longtable}
\endgroup

Opposite rules, wording, and untied embeddings. The larger robustness study compares opposite rules across symbols and splits. The primary trials cover 20 jobs, the four-demonstration check covers 16, and the output-embedding check covers four. One job can contain several splits. The tests include new pairs, reworded queries, operands absent from practice, and three-digit operands. The controls supply the rule, remove the definition after the practice write, shuffle targets, or write answer tokens alone. Results vary by symbol and rule. In the 7B checkpoint the definition write works markedly better with the output row.

\Needspace{6\baselineskip}
\begingroup
\footnotesize
\setlength{\tabcolsep}{2.5pt}
\setlength{\tablecontentwidth}{\dimexpr\linewidth-35.0pt\relax}
\begin{longtable}{@{}>{\raggedright\arraybackslash}p{0.17857143\tablecontentwidth}>{\raggedright\arraybackslash}p{0.11571429\tablecontentwidth}>{\raggedleft\arraybackslash}p{0.10428571\tablecontentwidth}>{\raggedleft\arraybackslash}p{0.10428571\tablecontentwidth}>{\raggedleft\arraybackslash}p{0.10428571\tablecontentwidth}>{\raggedleft\arraybackslash}p{0.10428571\tablecontentwidth}>{\raggedleft\arraybackslash}p{0.13000000\tablecontentwidth}>{\raggedleft\arraybackslash}p{0.15857143\tablecontentwidth}@{}}
\caption{Direct answers after the full write sequence. A setting is one symbol and split, with 512 new pairs tested under both opposite rules. For fixed order, rules 0 and 1 mean left and right first. For parity, the left operand goes first when it is odd and even, respectively. The supplied scratchpad is a prompted comparison. The last column gives direct accuracy after four practice demonstrations on one split per symbol. For the untied 7B model, the row label specifies the embedding used in the definition write.}\\
\toprule
\textbf{Model} & \textbf{Rules} & \textbf{Settings} & \textbf{Rule 0} & \textbf{Rule 1} & \textbf{Both} & \textbf{Supplied} & \textbf{With demos} \\
\midrule
\endfirsthead
\toprule
\textbf{Model} & \textbf{Rules} & \textbf{Settings} & \textbf{Rule 0} & \textbf{Rule 1} & \textbf{Both} & \textbf{Supplied} & \textbf{With demos} \\
\midrule
\endhead
\bottomrule
\endlastfoot
Qwen2.5-1.5B & Fixed order & 12 & 72.8\% & 23.1\% & 20.5\% & 18.7\% & 88.2\% \\
Qwen2.5-1.5B & Parity & 12 & 10.2\% & 13.1\% & 0.4\% & 1.1\% & 5.5\% \\
SmolLM2-1.7B & Fixed order & 12 & 0.0\% & 0.0\% & 0.0\% & 0.0\% & 63.5\% \\
SmolLM2-1.7B & Parity & 12 & 0.0\% & 0.0\% & 0.0\% & 0.0\% & 14.6\% \\
Qwen2.5-7B (input) & Fixed order & 2 & 0.0\% & 0.0\% & 0.0\% & 99.4\% & — \\
Qwen2.5-7B (input) & Parity & 2 & 0.0\% & 0.0\% & 0.0\% & 22.5\% & — \\
Qwen2.5-7B (output) & Fixed order & 2 & 100.0\% & 96.0\% & 96.0\% & 99.4\% & — \\
Qwen2.5-7B (output) & Parity & 2 & 54.9\% & 55.0\% & 30.5\% & 22.5\% & — \\
\end{longtable}
\endgroup

\Needspace{6\baselineskip}
\begingroup
\footnotesize
\setlength{\tabcolsep}{2.5pt}
\setlength{\tablecontentwidth}{\dimexpr\linewidth-30.0pt\relax}
\begin{longtable}{@{}>{\raggedright\arraybackslash}p{0.14857143\tablecontentwidth}>{\raggedright\arraybackslash}p{0.14714286\tablecontentwidth}>{\raggedright\arraybackslash}p{0.14571429\tablecontentwidth}>{\raggedleft\arraybackslash}p{0.09285714\tablecontentwidth}>{\raggedleft\arraybackslash}p{0.13000000\tablecontentwidth}>{\raggedleft\arraybackslash}p{0.17857143\tablecontentwidth}>{\raggedleft\arraybackslash}p{0.15714286\tablecontentwidth}@{}}
\caption{Both-correct accuracy (\%) on the original test and harder input panels. Each column uses the corresponding saved predictions and settings.}\\
\toprule
\textbf{Model} & \textbf{Rule family} & \textbf{Practice} & \textbf{Test} & \textbf{Reworded} & \textbf{New operands} & \textbf{3-digit} \\
\midrule
\endfirsthead
\toprule
\textbf{Model} & \textbf{Rule family} & \textbf{Practice} & \textbf{Test} & \textbf{Reworded} & \textbf{New operands} & \textbf{3-digit} \\
\midrule
\endhead
\bottomrule
\endlastfoot
Qwen 1.5B & order & Rule text & 20.5 & 3.4 & 16.7 & 8.1 \\
Qwen 1.5B & parity & Rule text & 0.4 & 0.0 & 0.5 & 0.3 \\
Qwen 7B & order & Rule text & 0.0 & 0.0 & 0.0 & 0.0 \\
Qwen 7B & parity & Rule text & 0.0 & 0.0 & 0.0 & 0.0 \\
SmolLM2 & order & Rule text & 0.0 & 0.0 & 0.0 & 0.0 \\
SmolLM2 & parity & Rule text & 0.0 & 0.0 & 0.0 & 0.0 \\
Qwen 1.5B & order & Four demos & 88.2 & 26.1 & 79.5 & 23.4 \\
Qwen 1.5B & parity & Four demos & 5.5 & 1.1 & 2.7 & 1.4 \\
SmolLM2 & order & Four demos & 63.5 & 14.5 & 39.8 & 8.8 \\
SmolLM2 & parity & Four demos & 14.7 & 3.3 & 6.0 & 2.7 \\
Qwen 7B & order & Output row & 96.0 & 74.4 & 91.4 & 80.1 \\
Qwen 7B & parity & Output row & 30.5 & 11.5 & 29.7 & 23.4 \\
\end{longtable}
\endgroup

\Needspace{6\baselineskip}
\begingroup
\footnotesize
\setlength{\tabcolsep}{2.5pt}
\setlength{\tablecontentwidth}{\dimexpr\linewidth-30.0pt\relax}
\begin{longtable}{@{}>{\raggedright\arraybackslash}p{0.14714286\tablecontentwidth}>{\raggedright\arraybackslash}p{0.12857143\tablecontentwidth}>{\raggedright\arraybackslash}p{0.17000000\tablecontentwidth}>{\raggedleft\arraybackslash}p{0.12857143\tablecontentwidth}>{\raggedleft\arraybackslash}p{0.14000000\tablecontentwidth}>{\raggedleft\arraybackslash}p{0.14000000\tablecontentwidth}>{\raggedleft\arraybackslash}p{0.14571429\tablecontentwidth}@{}}
\caption{Matched operator comparisons with an attention-projection adaptation of In-Context Compilation (ICC) [Merzin et al., 2026]. Values are both-correct percentages. Combined applies the MLP and attention writes. This comparison uses the archived implementation and available paired settings.}\\
\toprule
\textbf{Model} & \textbf{Rule family} & \textbf{Practice} & \textbf{Settings} & \textbf{ICC} & \textbf{MLP} & \textbf{Combined} \\
\midrule
\endfirsthead
\toprule
\textbf{Model} & \textbf{Rule family} & \textbf{Practice} & \textbf{Settings} & \textbf{ICC} & \textbf{MLP} & \textbf{Combined} \\
\midrule
\endhead
\bottomrule
\endlastfoot
Qwen 1.5B & order & Four demos & 2 & 0.00 & 86.23 & 86.43 \\
Qwen 1.5B & parity & Four demos & 2 & 0.00 & 7.91 & 7.91 \\
SmolLM2 & order & Four demos & 2 & 0.00 & 59.38 & 59.08 \\
SmolLM2 & parity & Four demos & 2 & 0.00 & 15.23 & 15.33 \\
Qwen 1.5B & order & Rule text & 6 & 0.00 & 27.93 & 27.99 \\
Qwen 1.5B & parity & Rule text & 6 & 0.07 & 0.85 & 0.65 \\
\end{longtable}
\endgroup

\Needspace{6\baselineskip}
\begingroup
\small
\setlength{\tabcolsep}{3pt}
\setlength{\tablecontentwidth}{\dimexpr\linewidth-24pt\relax}
\begin{longtable}{@{}>{\raggedright\arraybackslash}p{0.40000000\tablecontentwidth}>{\raggedleft\arraybackslash}p{0.15000000\tablecontentwidth}>{\raggedleft\arraybackslash}p{0.15000000\tablecontentwidth}>{\raggedleft\arraybackslash}p{0.15000000\tablecontentwidth}>{\raggedleft\arraybackslash}p{0.15000000\tablecontentwidth}@{}}
\caption{Practice controls for the two small checkpoints in the opposite-rule study. Entries are both-correct percentages. A dash means the condition did not have a scored test panel.}\\
\toprule
\textbf{Condition} & \textbf{Qwen order} & \textbf{Qwen parity} & \textbf{Smol order} & \textbf{Smol parity} \\
\midrule
\endfirsthead
\toprule
\textbf{Condition} & \textbf{Qwen order} & \textbf{Qwen parity} & \textbf{Smol order} & \textbf{Smol parity} \\
\midrule
\endhead
\bottomrule
\endlastfoot
Definition only & 0.0 & 0.0 & 0.0 & 0.0 \\
Rule supplied as scratchpad & 18.7 & 1.1 & 0.0 & 0.0 \\
Recalled rule as scratchpad & 18.7 & 1.1 & 0.0 & 0.0 \\
Answer-token write & 0.0 & 0.0 & — & — \\
Shuffled practice write & 0.0 & 0.0 & — & — \\
Practice with supplied rule & 20.3 & 0.6 & — & — \\
Supplied rule, matched settings & 20.3 & 0.6 & — & — \\
Practice write, remove definition & 20.3 & 0.6 & — & — \\
\end{longtable}
\endgroup

Sequential edits. Table~\ref{tab:sequential-updates} reports what happened after up to eight successive attempts to write a rule into the same model. Performance on standard arithmetic fell in all four sequences. The per-write timing covers the practice write in that study.

\Needspace{6\baselineskip}
\begingroup
\footnotesize
\setlength{\tabcolsep}{2.5pt}
\setlength{\tablecontentwidth}{\dimexpr\linewidth-35.0pt\relax}
\begin{longtable}{@{}>{\raggedright\arraybackslash}p{0.16857143\tablecontentwidth}>{\raggedright\arraybackslash}p{0.11428571\tablecontentwidth}>{\raggedleft\arraybackslash}p{0.10285714\tablecontentwidth}>{\raggedleft\arraybackslash}p{0.10714286\tablecontentwidth}>{\raggedleft\arraybackslash}p{0.10714286\tablecontentwidth}>{\raggedleft\arraybackslash}p{0.15142857\tablecontentwidth}>{\raggedleft\arraybackslash}p{0.12428571\tablecontentwidth}>{\raggedleft\arraybackslash}p{0.12428571\tablecontentwidth}@{}}
\caption{Sequential updates. Initial and final accuracy use the same operators that reached the practice write, measured when each was first written and again after all eight attempts. Arithmetic compares the frozen and edited models. The loss column is change in held-out WikiText-2 cross-entropy. Time is the median per practice write.}\label{tab:sequential-updates}\\
\toprule
\textbf{Model} & \textbf{Order} & \textbf{Written} & \textbf{Initial} & \textbf{Final} & \textbf{Arithmetic} & \textbf{Loss} & \textbf{Time} \\
\midrule
\endfirsthead
\toprule
\textbf{Model} & \textbf{Order} & \textbf{Written} & \textbf{Initial} & \textbf{Final} & \textbf{Arithmetic} & \textbf{Loss} & \textbf{Time} \\
\midrule
\endhead
\bottomrule
\endlastfoot
Qwen2.5-1.5B & Forward & 6 & 25.9\% & 2.9\% & 80.6\% \ensuremath{\rightarrow} 1.4\% & +0.298 & 1.1 s \\
Qwen2.5-1.5B & Reverse & 7 & 20.2\% & 5.6\% & 80.6\% \ensuremath{\rightarrow} 0.3\% & +0.180 & 1.1 s \\
SmolLM2-1.7B & Forward & 4 & 21.0\% & 0.6\% & 71.2\% \ensuremath{\rightarrow} 14.6\% & +0.032 & 1.0 s \\
SmolLM2-1.7B & Reverse & 4 & 16.8\% & 21.2\% & 71.2\% \ensuremath{\rightarrow} 19.8\% & +0.026 & 1.0 s \\
\end{longtable}
\endgroup

Addition with a new offset. The rule-distillation data [Yang et al., 2025] contributes 32 teaching examples, 32 development inputs, and 200 published test inputs. We add 256 new pairs. The two rules are a + b + 1 and a + b + 2. We compare definition and 4-, 8-, 16-, or 32-example writes, structured and free-form scratchpads, single-token answers, answer-token writes, and writing activation changes at the answer or operator position. One diagnostic reloads the edited matrix in a fresh process and checks predictions before and after unrelated requests. The single-digit diagnostic shows why correct switching alone can mislead. Predicting a different constant after each edit can solve every pair sharing one sum.

\Needspace{6\baselineskip}
\begingroup
\small
\setlength{\tabcolsep}{3pt}
\setlength{\tablecontentwidth}{\dimexpr\linewidth-30pt\relax}
\begin{longtable}{@{}>{\raggedright\arraybackslash}p{0.16857143\tablecontentwidth}>{\raggedright\arraybackslash}p{0.26714286\tablecontentwidth}>{\raggedleft\arraybackslash}p{0.15142857\tablecontentwidth}>{\raggedleft\arraybackslash}p{0.15142857\tablecontentwidth}>{\raggedleft\arraybackslash}p{0.12714286\tablecontentwidth}>{\raggedleft\arraybackslash}p{0.13428571\tablecontentwidth}@{}}
\caption{Direct addition accuracy after rule and worked-example writes. Columns show correct counts pooled over the four published and fresh test splits.}\\
\toprule
\textbf{Model} & \textbf{Write} & \textbf{Plus one} & \textbf{Plus two} & \textbf{Both} & \textbf{Pairs} \\
\midrule
\endfirsthead
\toprule
\textbf{Model} & \textbf{Write} & \textbf{Plus one} & \textbf{Plus two} & \textbf{Both} & \textbf{Pairs} \\
\midrule
\endhead
\bottomrule
\endlastfoot
Qwen 1.5B & one definition & 0 & 0 & 0 & 456 \\
Qwen 1.5B & examples 4 & 0 & 0 & 0 & 456 \\
Qwen 1.5B & examples 8 & 0 & 0 & 0 & 456 \\
Qwen 1.5B & examples 16 & 0 & 0 & 0 & 456 \\
Qwen 1.5B & examples 32 & 0 & 0 & 0 & 456 \\
SmolLM2 & one definition & 0 & 1 & 0 & 456 \\
SmolLM2 & examples 4 & 0 & 0 & 0 & 456 \\
SmolLM2 & examples 8 & 0 & 0 & 0 & 456 \\
SmolLM2 & examples 16 & 0 & 0 & 0 & 456 \\
SmolLM2 & examples 32 & 0 & 0 & 0 & 456 \\
\end{longtable}
\endgroup

\Needspace{6\baselineskip}
\begingroup
\small
\setlength{\tabcolsep}{3pt}
\setlength{\tablecontentwidth}{\dimexpr\linewidth-24pt\relax}
\begin{longtable}{@{}>{\raggedright\arraybackslash}p{0.16428571\tablecontentwidth}>{\raggedright\arraybackslash}p{0.37857143\tablecontentwidth}>{\raggedleft\arraybackslash}p{0.15285714\tablecontentwidth}>{\raggedleft\arraybackslash}p{0.15285714\tablecontentwidth}>{\raggedleft\arraybackslash}p{0.15142857\tablecontentwidth}@{}}
\caption{Addition practice and replay controls on a separate 512-pair test. Entries are counts correct. The replay control supplies the recalled offset at inference.}\\
\toprule
\textbf{Model} & \textbf{Condition} & \textbf{Plus one} & \textbf{Plus two} & \textbf{Both} \\
\midrule
\endfirsthead
\toprule
\textbf{Model} & \textbf{Condition} & \textbf{Plus one} & \textbf{Plus two} & \textbf{Both} \\
\midrule
\endhead
\bottomrule
\endlastfoot
Qwen 1.5B & Answer tokens & 0 & 0 & 0 \\
Qwen 1.5B & Activation change & 0 & 0 & 0 \\
Qwen 1.5B & Regularized change & 10 & 12 & 3 \\
Qwen 1.5B & Key at operator & 0 & 0 & 0 \\
Qwen 1.5B & Recalled offset in prompt & 397 & 386 & 377 \\
SmolLM2 & Answer tokens & 1 & 1 & 0 \\
SmolLM2 & Activation change & 0 & 0 & 0 \\
SmolLM2 & Regularized change & 3 & 3 & 1 \\
SmolLM2 & Key at operator & 24 & 10 & 2 \\
SmolLM2 & Recalled offset in prompt & 300 & 135 & 126 \\
\end{longtable}
\endgroup

\Needspace{6\baselineskip}
\begingroup
\small
\setlength{\tabcolsep}{3pt}
\setlength{\tablecontentwidth}{\dimexpr\linewidth-24pt\relax}
\begin{longtable}{@{}>{\raggedright\arraybackslash}p{0.14571429\tablecontentwidth}>{\raggedright\arraybackslash}p{0.19142857\tablecontentwidth}>{\raggedleft\arraybackslash}p{0.14857143\tablecontentwidth}>{\raggedleft\arraybackslash}p{0.25714286\tablecontentwidth}>{\raggedleft\arraybackslash}p{0.25714286\tablecontentwidth}@{}}
\caption{Single-token addition diagnostic. The last two columns show the most common prediction for each rule and its frequency.}\\
\toprule
\textbf{Model} & \textbf{Practice} & \textbf{Both} & \textbf{Plus one mode} & \textbf{Plus two mode} \\
\midrule
\endfirsthead
\toprule
\textbf{Model} & \textbf{Practice} & \textbf{Both} & \textbf{Plus one mode} & \textbf{Plus two mode} \\
\midrule
\endhead
\bottomrule
\endlastfoot
Qwen 1.5B & 4 & 24/256 & 3 (256/256) & 4 (256/256) \\
Qwen 1.5B & 8 & 37/256 & 1 (244/256) & 2 (178/256) \\
Qwen 1.5B & 16 & 36/256 & 1 (243/256) & 2 (168/256) \\
Qwen 1.5B & 32 & 37/256 & 1 (244/256) & 2 (221/256) \\
SmolLM2 & 4 & 24/256 & 3 (249/256) & 4 (253/256) \\
SmolLM2 & 8 & 24/256 & 3 (256/256) & 4 (256/256) \\
SmolLM2 & 16 & 20/256 & 2 (252/256) & 3 (185/256) \\
SmolLM2 & 32 & 30/256 & 2 (256/256) & 3 (256/256) \\
\end{longtable}
\endgroup

The structured practice replay on the 100 published base-range questions yields 81/100 and 80/100 for Qwen\textquotesingle{}s two offsets, compared with 71/100 and 38/100 for SmolLM2. The Qwen free-form scratchpad scores 0/200 under either offset on the full published test. For the separate reload check, all 128 predictions for each saved +1 edit match before and after 128 unrelated inference calls. Neither model solved any of those 128 direct expressions in either run. The saved definition edits still completed the offset word \textquotedbl{}one\textquotedbl{}. This checks persistence of the edit and illustrates the difference between persisting and applying the rule.

\section*{Appendix F: Reading and Recitation Controls}

What does the recitation contain? The test recorded 41,917/50,954 tokens correct at their original positions across 210 stories, including end-of-sequence targets. No recitation exactly matched a story or emitted the stop token in its slots. The condition that shuffled the story tokens while preserving the token inventory and stop target recalled 1,154/50,954 positions and scored 274/456 on the questions. The difference between ordered and shuffled recitation measures the benefit of preserving order under this procedure.

Can one keyword do the same job? Across 512 news paragraphs and four label rotations per paragraph, Qwen could retrieve the title or a keyword after a regularized write. When given the keyword it selected a matching headline more often. For questions about MCTest stories, perfect keyword recall produced about the same score as answering without the story.

\Needspace{6\baselineskip}
\begingroup
\small
\setlength{\tabcolsep}{3pt}
\setlength{\tablecontentwidth}{\dimexpr\linewidth-18pt\relax}
\begin{longtable}{@{}>{\raggedright\arraybackslash}p{0.44285714\tablecontentwidth}>{\raggedleft\arraybackslash}p{0.18571429\tablecontentwidth}>{\raggedleft\arraybackslash}p{0.18571429\tablecontentwidth}>{\raggedleft\arraybackslash}p{0.18571429\tablecontentwidth}@{}}
\caption{News retrieval and the single-keyword MCTest comparison. News headline selection and MCTest question answering use four choices. The balanced news tests rotate the labels and use 2,048 assignments of 512 unique articles.}\\
\toprule
\textbf{Test} & \textbf{Frozen} & \textbf{Hebbian} & \textbf{Shuffled} \\
\midrule
\endfirsthead
\toprule
\textbf{Test} & \textbf{Frozen} & \textbf{Hebbian} & \textbf{Shuffled} \\
\midrule
\endhead
\bottomrule
\endlastfoot
News title after paragraph & 0/512 & 5/512 & 2/512 \\
News headline from label & 109/512 & 125/512 & 126/512 \\
Balanced news title & 0/2,048 & 22/2,048 & 8/2,048 \\
Balanced news headline & 512/2,048 & 515/2,048 & 514/2,048 \\
Regularized title retrieval & 0/2,048 & 2,048/2,048 & 0/2,048 \\
Regularized keyword retrieval & 0/2,048 & 2,048/2,048 & 0/2,048 \\
News headline using keyword & 512/2,048 & 1,391/2,048 & 237/2,048 \\
MCTest keyword retrieval & 0/210 & 210/210 & 2/210 \\
MCTest QA using keyword & 214/456 & 222/456 & 217/456 \\
\end{longtable}
\endgroup

Training on questions or writing back the recitation. A follow-up holds out the last author-marked multi-sentence question for each eligible story. The other three questions and answers are available to a separate QA write. This split has 208 held-out and 624 seen questions. The QA write raises seen accuracy from 220/624 to 415/624. On held-out questions the change is 78/208 to 82/208 relative to the direct story write. The self-replay test writes back the first recitation, then tests direct answering and answering after a second recitation. The second recitation matches fewer source positions and question accuracy falls. A separately logged frozen-recitation rerun differs by four individual frozen predictions from the earlier follow-up. Each comparison uses the frozen score from its corresponding run.

\Needspace{6\baselineskip}
\begingroup
\small
\setlength{\tabcolsep}{3pt}
\setlength{\tablecontentwidth}{\dimexpr\linewidth-12pt\relax}
\begin{longtable}{@{}>{\raggedright\arraybackslash}p{0.57142857\tablecontentwidth}>{\raggedleft\arraybackslash}p{0.20714286\tablecontentwidth}>{\raggedleft\arraybackslash}p{0.22142857\tablecontentwidth}@{}}
\caption{MCTest follow-up, using the same 208 held-out questions for every row. This is a placeholder-based pilot, separate from the main autoregressive comparison.}\\
\toprule
\textbf{Condition} & \textbf{Correct} & \textbf{Accuracy (\%)} \\
\midrule
\endfirsthead
\toprule
\textbf{Condition} & \textbf{Correct} & \textbf{Accuracy (\%)} \\
\midrule
\endhead
\bottomrule
\endlastfoot
Frozen Qwen & 102/208 & 49.0 \\
Story write, direct answer & 78/208 & 37.5 \\
Story write, recite to answer & 166/208 & 79.8 \\
Story and QA writes, direct answer & 82/208 & 39.4 \\
Write back recitation, direct answer & 77/208 & 37.0 \\
Write back recitation, recite again & 126/208 & 60.6 \\
Original story in prompt & 180/208 & 86.5 \\
\end{longtable}
\endgroup

\section*{Appendix G: Plaintext Examples and Saved Outputs}

Appendix A gives the main prompt templates. The examples below use logged predictions. For next-token recall we show the decoded token. For integer and answer-letter tasks we show the scored response. We identify the raw continuation where the worker saved it.

\subsection*{Random-assignment fact row}

Dataset fields: subject=Sumbair Heavkeas \textbar{} relation=city \textbar{} value=Madrid

\begin{Prompt}
Write input: In the registry, the assigned city for Sumbair Heavkeas is Madrid
Test input: In the registry, the assigned city for Sumbair Heavkeas is
Frozen output: [space]" (token ID 330)
Edited output: [space]Madrid (token ID 24081)
\end{Prompt}

\subsection*{Independent rule edits}

Practice pair: [72, 39] -\textgreater{} 7239

Held-out prompt: Evaluate 62 @@@ 89. Return only the integer result. Answer:

\begin{Prompt}
Frozen output: 1
After definition: 1
After practice: 6289 (expected 6289)
Copy-right with ^^^: 62 (expected 89)
\end{Prompt}

\subsection*{Unsuccessful open-ended recall}

\begin{Prompt}
Prompt:
\end{Prompt}

\begin{Prompt}
Evaluate 62 @@@ 89.
Before answering, write down anything you already know that might help you solve the problem. Then give the integer result on a line beginning with "Answer:".
\end{Prompt}

\begin{Prompt}
Raw Qwen continuation:
\end{Prompt}

To solve the problem, we need to understand the operation represented by \textquotedbl{}@@@\textquotedbl{}. However, the notation \textquotedbl{}@@@ 62 @@@ 89\textquotedbl{} is not standard and doesn\textquotesingle{}t provide enough information to determine the operation. Without additional context or a clear definition of the operation, it\textquotesingle{}s impossible to accurately evaluate the expression.

\begin{Prompt}
Answer: The expression "@@@ 62 @@@ 89" is not defined and cannot be evaluated with the given information. More information is needed to determine the operation and solve the problem.
\end{Prompt}

Please provide more context or clarify the operation to help solve the problem. If you have any additional information or a

\subsection*{Reading after recitation}

MCTest record: mc500.test.127, zero-based question index 3

Source excerpt: \textquotedbl{}Grace had a purple dress with a pink hat\textquotedbl{}

\begin{Prompt}
Prompt:
\end{Prompt}

\begin{Prompt}
Story label: Bachelor
Question: What color was Grace's dress?
A. purple
B. red
C. pink
D. blue
Choose the best answer.
Answer:
\end{Prompt}

\begin{Prompt}
Frozen output: C
Frozen attempted replay: C
Direct after story write: C
Edited recitation: A
Full story in context: A
Expected answer: A
Legacy placeholder recitation token matches: 236/293
\end{Prompt}

\subsection*{Two-step registry question (The written color was yellow. The chart was only supplied at test time.)}

\begin{Prompt}
Prompt:
\end{Prompt}

\begin{Prompt}
Code chart for color values:
orange: code A
silver: code B
white: code C
yellow: code D
What is the code for the color assigned to Seavvar Gexlaid?
Reply with one letter.
Answer:
\end{Prompt}

\begin{Prompt}
Expected answer: D
Frozen output: C
After update, direct: C
After update, staged: D
\end{Prompt}

\subsection*{News record with successful keyword retrieval and a wrong headline}

Article ID: 2df536c6e0e48a9d (label rotation 0)

Assigned title: Regardless

Stored keyword: fans

Note: Title and keyword token IDs both matched after the write.

Headline choice after retrieving the keyword: A

Expected headline choice: C

\section*{Appendix H: Run and Artifact Index}

Paths are relative to the experiment directory. For dated runs, insert the listed name in results/mlp-hebb-\textless{}name\textgreater{}-20261209/. The older registry runs use the full directory names shown below. Per-condition JSON files retain the sweeps and individual predictions where recorded.

Factual recall: mlp-hebb-v1, mlp-hebb-preserve-v1, mlp-hebb-ordinary-v1, study\_summary.json, verification.json, and audit. The last run includes raw token IDs, fresh subjects, counterfactual assignments, full-model replay, and reload checks.

Two-step reasoning: multihop and layer-sweep. Per-model files contain the question-level traces and the screening, validation, and held-out layer settings.

Initial operator studies: operator, join, and left-join. The operator folder has separate files for one-pass writes, reload, the single-digit check, structured replay, application-site ablations, and direct consolidation.

{\raggedright Operator prompt and notation studies: open-recall, supplied-rule, supplied-rule-correct, supplied-rule-demos, notation-grid, operand-grid, operand-matched-notation, and operand-rule-in-prompt. The incomplete self-practice conditions are recorded in supplied-rule/errors.json under the corresponding dated results directory.\par}

Operator robustness and sequential writes: operator-ablations, operator-demos, and operator-untied. The main summary collates these runs, the attention-edit comparison, and forward and reverse write sequences. Per-symbol files keep predictions and settings.

Text retrieval: real-articles, balanced-articles, article-retrieval, and article-comprehension. These record article IDs, assignments, frozen and shuffled controls, and headline or comprehension answers.

Story recitation: story-recitation, story-direct, story-followup, and story-frozen-recall. IDs and question indices map predictions back to the released benchmark.

Separate replication of a constructed MLP: The colm\_replication/ experiment follows the controlled MLP swap of Garcia et al. [2026]. It trains a small Transformer around a constructed, frozen MLP and replaces the MLP to reassign book-author pairs. The harmonic edit scores for 328, 819, and 1,638 assignments are 99.68\%, 99.71\%, and 99.55\%, with non-fact perplexity ratios of 1.069, 1.082, and 1.064. Those main templates occur during base Transformer training. In the audit with four wording templates withheld from base training, the 1,638-assignment condition scores 0/6,548 on the unseen wordings and 1,629/1,637 on the original wording after excluding a permutation fixed point. The corresponding records are in colm\_replication/results/colm-figure9-20261209-r2/. This experiment has a separate trained checkpoint; it does not contribute to the pretrained-Qwen results.

The project README gives the execution order and Modal collection commands. The following entry points reproduce the primary experiments and the independent audit. Comparison runs require the preceding reports:

\begin{Prompt}
modal run modal_run.py::onepass
modal run audit_modal.py --run-id audit-replay
modal run operator_modal.py::left_join
modal run operator_modal.py::collect_left_join
modal run operator_modal.py::matched_notation_grid
modal run operator_modal.py::rule_in_prompt
modal run operator_modal.py::story_recitation
modal run operator_modal.py::story_direct
modal run operator_modal.py::story_followup
modal run operator_modal.py::frozen_recall
\end{Prompt}

The arithmetic and news data revisions are in the corresponding JSON reports. The public MCTest site provides the stories and questions. The full generated story recitations were used in memory during the original run. The saved artifacts retain token-match counts and scored answer letters. The supplemental plaintext file includes the recorded examples above in copyable form.

\section*{Appendix I: Matched Update Depth and Compute}

\textbf{Protocol.} We use 512 facts stored in 16 independent groups of 32, nine rule–symbol combinations with 256 worked examples and 256 held-out expressions each, and 210 MCTest stories with 456 questions that require multiple sentences. The rule comparison isolates the practice update, using the same solved examples with and without the written rule for both methods. Section 3.2 also includes a definition-only write, so its accuracies come from a different protocol. For stories, we write the passage without the questions and score its reconstruction and direct question answering. We restore frozen weights for question answering from the reconstruction. We tune the Hebbian gain on development inputs for each update scope. We also tune AdamW’s learning rate for each scope and step budget. We scale each candidate Hebbian gain by the inverse square root of the number of edited layers, then select the best candidate for that scope. The reported accuracy intervals use 5,000 paired bootstrap samples over fact groups, operand pairs, or stories.

\Needspace{6\baselineskip}
\begingroup
\footnotesize
\setlength{\tabcolsep}{2.5pt}
\setlength{\tablecontentwidth}{\dimexpr\linewidth-35.0pt\relax}
\begin{longtable}{@{}>{\raggedright\arraybackslash}p{0.14285714\tablecontentwidth}>{\raggedright\arraybackslash}p{0.15428571\tablecontentwidth}>{\raggedright\arraybackslash}p{0.22428571\tablecontentwidth}>{\raggedleft\arraybackslash}p{0.09571429\tablecontentwidth}>{\raggedleft\arraybackslash}p{0.09571429\tablecontentwidth}>{\raggedleft\arraybackslash}p{0.09571429\tablecontentwidth}>{\raggedleft\arraybackslash}p{0.09571429\tablecontentwidth}>{\raggedleft\arraybackslash}p{0.09571429\tablecontentwidth}@{}}
\caption{Accuracy by model, task, and update scope. Fact accuracy uses the original wording. Rule accuracy pools all nine rule–symbol conditions. For stories, accuracy uses the model’s recitation as context for frozen Qwen. A dash marks a method outside that update scope.}\\
\toprule
\textbf{Model} & \textbf{Task} & \textbf{Weights updated} & \textbf{Frozen} & \textbf{Hebbian} & \textbf{AdamW 1} & \textbf{AdamW 4} & \textbf{AdamW 16} \\
\midrule
\endfirsthead
\toprule
\textbf{Model} & \textbf{Task} & \textbf{Weights updated} & \textbf{Frozen} & \textbf{Hebbian} & \textbf{AdamW 1} & \textbf{AdamW 4} & \textbf{AdamW 16} \\
\midrule
\endhead
\bottomrule
\endlastfoot
Qwen 1.5B & Facts (original wording) & One MLP (13.8M) & 0.0\% & 98.8\% & 10.2\% & 41.4\% & 100.0\% \\
Qwen 1.5B & Facts (original wording) & Last half of MLPs (192.7M) & 0.0\% & 93.0\% & 15.8\% & 45.9\% & 100.0\% \\
Qwen 1.5B & Facts (original wording) & All MLPs (385.4M) & 0.0\% & 79.7\% & 10.5\% & 81.2\% & 100.0\% \\
Qwen 1.5B & Facts (original wording) & Full model (1,543.7M) & 0.0\% & — & 13.7\% & 80.9\% & 100.0\% \\
Qwen 1.5B & Rules & One MLP (13.8M) & 2.9\% & 89.4\% & 53.6\% & 95.9\% & 98.5\% \\
Qwen 1.5B & Rules & Last half of MLPs (192.7M) & 2.9\% & 92.1\% & 93.1\% & 99.7\% & 100.0\% \\
Qwen 1.5B & Rules & All MLPs (385.4M) & 2.9\% & 78.0\% & 76.1\% & 99.9\% & 99.9\% \\
Qwen 1.5B & Rules & Full model (1,543.7M) & 2.9\% & — & 73.3\% & 99.8\% & 100.0\% \\
Qwen 1.5B & Story QA after reciting & One MLP (13.8M) & 48.5\% & 78.7\% & 48.7\% & 47.8\% & 54.4\% \\
Qwen 1.5B & Story QA after reciting & Last half of MLPs (192.7M) & 48.5\% & 77.6\% & 48.5\% & 50.7\% & 86.0\% \\
Qwen 1.5B & Story QA after reciting & All MLPs (385.4M) & 48.5\% & 82.9\% & 48.5\% & 54.2\% & 85.7\% \\
Qwen 1.5B & Story QA after reciting & Full model (1,543.7M) & 48.5\% & — & 49.1\% & 54.6\% & 85.5\% \\
Qwen 0.5B & Facts (original wording) & One MLP (4.4M) & 0.0\% & 98.4\% & 6.6\% & 26.0\% & 95.9\% \\
Qwen 0.5B & Facts (original wording) & Last half of MLPs (52.3M) & 0.0\% & 80.7\% & 13.5\% & 55.7\% & 100.0\% \\
Qwen 0.5B & Facts (original wording) & All MLPs (104.6M) & 0.0\% & 82.0\% & 14.6\% & 85.9\% & 100.0\% \\
Qwen 0.5B & Facts (original wording) & Full model (494.0M) & 0.0\% & — & 14.3\% & 79.9\% & 100.0\% \\
Qwen 0.5B & Rules & One MLP (4.4M) & 11.2\% & 17.8\% & 46.4\% & 89.9\% & 98.4\% \\
Qwen 0.5B & Rules & Last half of MLPs (52.3M) & 11.2\% & 8.6\% & 67.4\% & 99.0\% & 99.8\% \\
Qwen 0.5B & Rules & All MLPs (104.6M) & 11.2\% & 7.8\% & 58.3\% & 99.0\% & 99.9\% \\
Qwen 0.5B & Rules & Full model (494.0M) & 11.2\% & — & 55.2\% & 99.3\% & 100.0\% \\
Qwen 0.5B & Story QA after reciting & One MLP (4.4M) & 40.6\% & 64.9\% & 41.7\% & 39.9\% & 47.4\% \\
Qwen 0.5B & Story QA after reciting & Last half of MLPs (52.3M) & 40.6\% & 57.9\% & 41.7\% & 44.1\% & 70.4\% \\
Qwen 0.5B & Story QA after reciting & All MLPs (104.6M) & 40.6\% & 57.0\% & 42.3\% & 45.8\% & 70.6\% \\
Qwen 0.5B & Story QA after reciting & Full model (494.0M) & 40.6\% & — & 40.4\% & 47.1\% & 70.6\% \\
\end{longtable}
\endgroup

\Needspace{6\baselineskip}
\begingroup
\footnotesize
\setlength{\tabcolsep}{2.5pt}
\setlength{\tablecontentwidth}{\dimexpr\linewidth-30.0pt\relax}
\begin{longtable}{@{}>{\raggedright\arraybackslash}p{0.13428571\tablecontentwidth}>{\raggedright\arraybackslash}p{0.12571429\tablecontentwidth}>{\raggedright\arraybackslash}p{0.18142857\tablecontentwidth}>{\raggedleft\arraybackslash}p{0.13285714\tablecontentwidth}>{\raggedleft\arraybackslash}p{0.13714286\tablecontentwidth}>{\raggedleft\arraybackslash}p{0.14428571\tablecontentwidth}>{\raggedleft\arraybackslash}p{0.14428571\tablecontentwidth}@{}}
\caption{Update time and peak allocated GPU memory. Each cell shows milliseconds per update and GiB of total peak allocation, respectively. Time is the median per fact group, set of 256 rule examples, or story. For rules, we take the median time and maximum peak over the nine conditions. Measurements use an NVIDIA H200, exclude reset snapshots, and include AdamW’s frozen-prefix capture where applicable. Hebbian calibration is recorded separately. For the 28-layer Qwen 1.5B story edit, it took 0.76 s and peaked at 4.78 GiB. The calibration is reused across stories for that layer set.}\label{tab:matched-depth-cost}\\
\toprule
\textbf{Model} & \textbf{Task} & \textbf{Weights updated} & \textbf{Hebbian} & \textbf{AdamW 1} & \textbf{AdamW 4} & \textbf{AdamW 16} \\
\midrule
\endfirsthead
\toprule
\textbf{Model} & \textbf{Task} & \textbf{Weights updated} & \textbf{Hebbian} & \textbf{AdamW 1} & \textbf{AdamW 4} & \textbf{AdamW 16} \\
\midrule
\endhead
\bottomrule
\endlastfoot
Qwen 1.5B & Facts (original wording) & One MLP (13.8M) & 19.8 / 3.12 & 26.2 / 3.12 & 42.3 / 3.15 & 108.0 / 3.15 \\
Qwen 1.5B & Facts (original wording) & Last half of MLPs (192.7M) & 23.9 / 3.41 & 46.6 / 5.46 & 146.5 / 5.83 & 544.3 / 5.83 \\
Qwen 1.5B & Facts (original wording) & All MLPs (385.4M) & 29.3 / 3.74 & 63.8 / 7.97 & 251.7 / 8.72 & 1001.6 / 8.72 \\
Qwen 1.5B & Facts (original wording) & Full model (1,543.7M) & — & 101.6 / 23.09 & 393.0 / 23.96 & 1550.7 / 23.96 \\
Qwen 1.5B & Rules & One MLP (13.8M) & 267.6 / 3.22 & 503.4 / 3.95 & 1173.8 / 4.05 & 3958.4 / 4.05 \\
Qwen 1.5B & Rules & Last half of MLPs (192.7M) & 326.9 / 4.68 & 679.9 / 6.56 & 2135.5 / 8.00 & 7875.5 / 8.00 \\
Qwen 1.5B & Rules & All MLPs (385.4M) & 398.7 / 6.37 & 939.8 / 9.96 & 3781.5 / 12.83 & 15106.7 / 12.83 \\
Qwen 1.5B & Rules & Full model (1,543.7M) & — & 1275.8 / 23.09 & 5022.9 / 32.10 & 20389.9 / 32.10 \\
Qwen 1.5B & Story QA after reciting & One MLP (13.8M) & 21.0 / 3.13 & 17.5 / 3.58 & 25.8 / 3.68 & 59.1 / 3.68 \\
Qwen 1.5B & Story QA after reciting & Last half of MLPs (192.7M) & 35.2 / 3.70 & 37.3 / 5.56 & 111.9 / 7.00 & 411.0 / 7.00 \\
Qwen 1.5B & Story QA after reciting & All MLPs (385.4M) & 52.1 / 4.41 & 53.5 / 7.97 & 199.5 / 10.56 & 785.5 / 10.56 \\
Qwen 1.5B & Story QA after reciting & Full model (1,543.7M) & — & 89.6 / 23.09 & 342.4 / 24.80 & 1356.7 / 24.80 \\
Qwen 0.5B & Facts (original wording) & One MLP (4.4M) & 17.4 / 1.02 & 22.7 / 1.05 & 38.3 / 1.09 & 99.5 / 1.09 \\
Qwen 0.5B & Facts (original wording) & Last half of MLPs (52.3M) & 19.7 / 1.16 & 38.1 / 1.68 & 116.8 / 1.95 & 434.4 / 1.95 \\
Qwen 0.5B & Facts (original wording) & All MLPs (104.6M) & 21.7 / 1.30 & 47.1 / 2.36 & 188.0 / 2.89 & 752.6 / 2.89 \\
Qwen 0.5B & Facts (original wording) & Full model (494.0M) & — & 72.8 / 7.49 & 272.6 / 8.00 & 1082.7 / 8.00 \\
Qwen 0.5B & Rules & One MLP (4.4M) & 248.3 / 1.15 & 447.3 / 1.58 & 1045.3 / 1.61 & 3437.5 / 1.61 \\
Qwen 0.5B & Rules & Last half of MLPs (52.3M) & 293.6 / 1.82 & 601.6 / 2.58 & 1853.2 / 2.96 & 6806.1 / 2.96 \\
Qwen 0.5B & Rules & All MLPs (104.6M) & 333.4 / 2.62 & 811.6 / 3.90 & 3257.0 / 4.68 & 13031.1 / 4.68 \\
Qwen 0.5B & Rules & Full model (494.0M) & — & 1082.0 / 7.78 & 4364.5 / 11.46 & 17298.4 / 11.46 \\
Qwen 0.5B & Story QA after reciting & One MLP (4.4M) & 16.5 / 1.06 & 17.5 / 1.59 & 25.1 / 1.63 & 55.5 / 1.63 \\
Qwen 0.5B & Story QA after reciting & Last half of MLPs (52.3M) & 25.8 / 1.36 & 30.8 / 2.39 & 89.8 / 2.78 & 321.9 / 2.78 \\
Qwen 0.5B & Story QA after reciting & All MLPs (104.6M) & 35.9 / 1.70 & 43.2 / 3.28 & 158.7 / 4.04 & 639.1 / 4.04 \\
Qwen 0.5B & Story QA after reciting & Full model (494.0M) & — & 69.2 / 7.49 & 254.9 / 8.95 & 998.4 / 8.95 \\
\end{longtable}
\endgroup

\textbf{Compute scaling.} For K stored positions and D entries across the selected weight matrices, the outer products cost approximately 2KD floating-point operations when each matrix uses K positions. Key projection and the regularized solves for the rule and story writes add work. A gradient update to the same matrices also forms weight gradients, but must first propagate the loss gradient through the layers between the output head and the earliest edited layer. Each frozen layer on that path still participates in the backward pass. Full fine-tuning also computes weight gradients throughout the network and updates the optimizer state for all trainable parameters. Both methods still pay to read the input. We therefore expect the cost gap to depend on the earliest edited layer, the number of matrices edited, the number of training steps, and the amount of text read by each method. The width and step-count curves in output/compute\_cost\_scaling.png are arithmetic estimates under fixed workload assumptions. Table~\ref{tab:matched-depth-cost} reports measured time and total memory.

\textbf{Earlier layer-by-layer memory benchmark.} A local weight update can run immediately after the corresponding MLP has produced its output. That output proceeds through the rest of the reading pass unchanged. The update then releases the layer’s captured inputs and temporary tensors. With calibration bases stored on the CPU and the dense update applied in tiles, the extra GPU workspace depends on the size of one edited layer and the number of stored positions. It does not accumulate a set of keys for every edited layer. The workspace still includes the current layer’s projection basis, the regularized solve, and a tile of the weight change. The backpropagation comparison also includes gradient and optimizer storage, so the measured memory difference is larger than a comparison of saved activations alone. At 28 layers, this implementation holds 612.5 MiB of calibration bases on the CPU and transfers one basis at a time. It applies the update in tiles of 128 weight rows. Table~\ref{tab:matched-depth-cost} contains the original buffered runs, and Table~\ref{tab:depth-scaling} reports the newer stop-aware write, which recomputes the edited projection before passing its output to the next layer. The tiled calculation can change individual rounded weights slightly. We checked that the original reading-pass output was identical on three stories spanning the observed lengths, and the three update depths each reproduced their original aggregate QA accuracy after recitation on the full test split.

\textbf{Artifacts.} The depth, timing, calibration, learning-rate, and paired bootstrap results are in results/mlp-hebb-matched-depth-20261211/summary.json. Per-condition records in the same directory contain predictions and update measurements. The benchmark implementation is depth\_sweep.py and the launcher is depth\_sweep\_modal.py. The layer-by-layer implementation is depth\_memory.py. Its per-story frozen peaks, write peaks, and comparisons are in results/mlp-hebb-streaming-memory-20261211/summary.json and the accompanying per-depth records.

\section*{Appendix J: Updated Experiments and Reproducibility}

\subsection*{J.1 Factual recall at larger capacity}

The larger-capacity runs store every fact in a bank in a single joint edit. Facts occupy independent prompt rows, read in minibatches of up to 256. We retain one key per fact at each edited layer until the fit. Gains are selected on separate development banks. The paper panel contains the original facts plus additional assignments at larger sizes; the fresh panel uses separate subjects. These comparisons measure simultaneous storage.

\begin{center}
\footnotesize
\refstepcounter{table}\textbf{Table \thetable.} Original-wording recall after one bank write, by update and scope.\par\smallskip
\setlength{\tabcolsep}{3pt}
\begin{tabular}{@{}lrrrr@{}}
\toprule
Facts & Sum, final & Ridge, final & Ridge, last 14 & Ridge, all 28 \\
\midrule
32 & 504/512 & 512/512 & 512/512 & 512/512 \\
64 & 483/512 & 512/512 & 512/512 & 512/512 \\
128 & 401/512 & 512/512 & 512/512 & 512/512 \\
256 & 284/512 & 512/512 & 512/512 & 512/512 \\
512 & 197/512 & 512/512 & 511/512 & 512/512 \\
1024 & 257/1024 & 1020/1024 & 1020/1024 & 1019/1024 \\
2048 & 322/2048 & 2003/2048 & 1989/2048 & 1990/2048 \\
4096 & 444/4096 & 3691/4096 & 3654/4096 & 3652/4096 \\
8192 & 664/8192 & 6179/8192 & 6127/8192 & 6048/8192 \\
\bottomrule
\end{tabular}
\end{center}

\begin{center}
\footnotesize
\refstepcounter{table}\textbf{Table \thetable.} Larger final-layer ridge writes. Rewording scores average three queries and are percentages.\par\smallskip
\setlength{\tabcolsep}{3pt}
\begin{tabular}{@{}lrrrrr@{}}
\toprule
Facts & Gain & Original, paper & Original, fresh & Reworded, paper & Reworded, fresh \\
\midrule
2048 & 2.4 & 2010/2048 & 2013/2048 & 11.1 & 11.1 \\
4096 & 6.0 & 3728/4096 & 3736/4096 & 10.4 & 9.9 \\
8192 & 6.0 & 6266/8192 & 6330/8192 & 7.8 & 7.7 \\
\bottomrule
\end{tabular}
\end{center}

The optimized 32-fact cost benchmark uses gain 0.30 and preserves 506/512 original-wording predictions. It stages its calibration basis and applies the edit in tiles. Its measured peak stays within the frozen-read peak. The headline fact experiment uses gain 0.15 and recalls 504/512.

\subsection*{J.2 Operator fitting and streaming controls}

On the same nine combinations, frozen Qwen scored 68/2,304. Solved examples with the direct projected sum scored 6/2,304, and the regularized examples-only fit scored 1,533/2,304. Rule-guided writes scored 1,867/2,304. The rule-guided condition uses a definition write and contrastive targets. The examples-only condition fits answer-token embeddings.

The matched optimizer comparison uses bare solved examples in independent rows and includes the trailing period among supervised tokens. Both methods update the final MLP. A separate exploratory run packed the examples into one causal sequence with cross-example attention. The packed joining run scored 0 to 1 out of 256 across its four variants. This changes the activation context as well as the batching layout.

\begin{center}
\footnotesize
\refstepcounter{table}\textbf{Table \thetable.} Sequential-fit controls for the nine bare operator conditions. The memory column counts retained keys and values or covariance state only.\par\smallskip
\setlength{\tabcolsep}{3pt}
\begin{tabular}{@{}lrr@{}}
\toprule
Fit & Correct & Retained MiB \\
\midrule
Saved-activation refit & 1,509/2,304 & 51.25 \\
Full running covariance & 1,500/2,304 & 306.25 \\
Half-width running covariance & 1,448/2,304 & 153.125 \\
\bottomrule
\end{tabular}
\end{center}

A distinct exploratory block-diagonal covariance sweep on @@@ joining improved from 15/256 at block width 64 to 117/256 at width 4,480, while retained state grew from 2.19 to 153.13 MiB. This concerns blocks in the covariance estimate. The running fit also used a separate weight-edit buffer. The local activity-only controls summarized in the archived follow-up recalled 0/512 facts in the matched single-fact and 32-fact settings. Using the visible answer embedding gave 512/512 and 504/512, respectively.

\begin{center}
\footnotesize
\refstepcounter{table}\textbf{Table \thetable.} Bare operator optimizer comparison. Time is median elapsed update time and memory is added peak allocation.\par\smallskip
\setlength{\tabcolsep}{3pt}
\begin{tabular}{@{}lrrr@{}}
\toprule
Method & Correct & Time (ms) & Added (MiB) \\
\midrule
Associative & 1523/2,304 & 108.8 & 233.3 \\
AdamW (1) & 212/2,304 & 139.4 & 330.0 \\
AdamW (8) & 374/2,304 & 246.5 & 435.0 \\
AdamW (16) & 738/2,304 & 375.5 & 435.0 \\
AdamW (64) & 1340/2,304 & 1151.2 & 435.0 \\
AdamW (128) & 1614/2,304 & 2096.2 & 435.0 \\
\bottomrule
\end{tabular}
\end{center}

\subsection*{J.3 Autoregressive recitation and exact stopping}

The current experiment writes the title and story in one causal pass and fits a target at each next-token position. The final stop target is derived from the frozen vocabulary head. No story questions are supplied during the write. The main individual-story generation cap is 768 tokens. Grouped passages join consecutive stories with blank lines, use the first story label as the group title, and end with one stop token. A grouped run writes one passage at a time and frozen Qwen answers from the full generated passage.

\begin{center}
\footnotesize
\refstepcounter{table}\textbf{Table \thetable.} Earlier autoregressive diagnostic, before the stop-aware edit. Exact text is counted without requiring the stop token.\par\smallskip
\setlength{\tabcolsep}{3pt}
\begin{tabular}{@{}lrrrr@{}}
\toprule
Scope & Token match (\%) & Exact text & Correct stop & QA \\
\midrule
Final & 66.4 & 82/210 & 0/210 & 348/456 \\
Last 14 & 68.5 & 91/210 & 0/210 & 351/456 \\
All 28 & 68.0 & 89/210 & 0/210 & 350/456 \\
\bottomrule
\end{tabular}
\end{center}

\begin{center}
\footnotesize
\refstepcounter{table}\textbf{Table \thetable.} Development-selected stop-aware settings and held-out individual-story results. Gains are multipliers of the calibrated layer scale.\par\smallskip
\setlength{\tabcolsep}{3pt}
\begin{tabular}{@{}lrrrrr@{}}
\toprule
Scope & Final gain & Ridge & Stop gain & Exact & QA \\
\midrule
Final & 0.5 & 0.004 & 12.0 & 210/210 & 391/456 \\
Last 4 & 0.35 & 0.0015 & 12.0 & 209/210 & 391/456 \\
Last 14 & 0.5 & 0.004 & 5.0 & 210/210 & 391/456 \\
All 28 & 0.35 & 0.0015 & 12.0 & 209/210 & 391/456 \\
\bottomrule
\end{tabular}
\end{center}

The final, last-four, and all-layer configurations were reused across passage lengths. Multi-layer writes recompute the edited projection so that later layers use its revised output. The isolated terminal fit is used for the final-only and last-14 settings. The 974-token grouping produced 52, 51, and 51 exact passages out of 52 for the final, last-four, and all-layer settings. At a median length of 3,866 tokens, the same settings produced 2, 12, and 12 exact passages out of 13.

The independent audit copied only the edited matrix into a fresh model and reproduced 210/210 stories exactly. A different title still retrieved the written story in 7/8 cases. Replacing the written story while keeping the title fixed retrieved the new story in 8/8 cases. These controls establish which weights carry the recalled text. Each edit stores one story or one concatenated group.

\begin{center}
\footnotesize
\refstepcounter{table}\textbf{Table \thetable.} All-28 comparison for grouped passages, median 3,866 tokens. All costs are write-only.\par\smallskip
\setlength{\tabcolsep}{3pt}
\begin{tabular}{@{}lrrrr@{}}
\toprule
Method & Exact & QA & Write (ms) & Added GiB \\
\midrule
Associative & 12/13 & 341/456 & 498.2 & 0.36 \\
AdamW (1) & 0/13 & 209/456 & 104.3 & 16.98 \\
AdamW (8) & 0/13 & 262/456 & 828.8 & 19.85 \\
AdamW (16) & 5/13 & 335/456 & 1654.9 & 19.85 \\
AdamW (32) & 13/13 & 340/456 & 3314.1 & 19.86 \\
AdamW (64) & 13/13 & 340/456 & 6654.6 & 19.86 \\
AdamW (128) & 13/13 & 340/456 & 13220.8 & 19.86 \\
\bottomrule
\end{tabular}
\end{center}

For 32-step AdamW, the paired question-accuracy difference relative to the associative write was -0.22 percentage points (95\% interval [-0.67, +0.00]), resampling the 13 full groups. The same checkpoint, questions, and greedy generation cap of 6,144 tokens were used. Rates were selected on separate development passages.

\subsection*{J.4 Structural scaling and cost accounting}

\begin{center}
\footnotesize
\refstepcounter{table}\textbf{Table \thetable.} Depth and placement at K=512. Added peak GPU memory (MiB).\par\smallskip
\setlength{\tabcolsep}{3pt}
\begin{tabular}{@{}lrrrrr@{}}
\toprule
Edited blocks & Associative & AdamW 1 & AdamW 16 & SGD 1 & LoRA 16 \\
\midrule
Last 1 & 45.4 & 781.9 & 886.9 & 755.6 & 749.7 \\
Last 4 & 44.8 & 1,042.5 & 1,462.5 & 859.0 & 730.6 \\
Last 7 & 44.8 & 1,335.0 & 2,070.0 & 994.0 & 743.6 \\
Last 14 & 44.8 & 2,542.5 & 3,484.5 & 1,309.2 & 773.8 \\
Last 21 & 44.8 & 3,828.5 & 4,900.4 & 1,624.4 & 804.0 \\
Last 28 & 43.8 & 5,112.0 & 6,313.1 & 1,936.1 & 833.2 \\
Block 0 & 43.6 & 1,726.9 & 1,831.4 & 1,700.6 & 763.9 \\
Block 7 & 45.4 & 1,475.4 & 1,579.9 & 1,449.4 & 752.7 \\
Block 14 & 44.8 & 1,221.5 & 1,326.0 & 1,195.5 & 740.4 \\
Block 21 & 44.8 & 967.5 & 1,072.0 & 941.5 & 728.2 \\
\bottomrule
\end{tabular}
\end{center}

\begin{center}
\footnotesize
\refstepcounter{table}\textbf{Table \thetable.} Depth and placement at K=512. Median elapsed update time (ms).\par\smallskip
\setlength{\tabcolsep}{3pt}
\begin{tabular}{@{}lrrrrr@{}}
\toprule
Edited blocks & Associative & AdamW 1 & AdamW 16 & SGD 1 & LoRA 16 \\
\midrule
Last 1 & 16.5 & 19.2 & 60.9 & 17.7 & 83.5 \\
Last 4 & 21.9 & 21.5 & 136.4 & 21.1 & 264.3 \\
Last 7 & 27.1 & 25.3 & 215.6 & 24.0 & 438.4 \\
Last 14 & 40.5 & 33.8 & 408.9 & 31.4 & 852.0 \\
Last 21 & 53.3 & 42.4 & 597.1 & 38.7 & 1,287.8 \\
Last 28 & 66.3 & 49.8 & 788.4 & 45.4 & 1,737.6 \\
Block 0 & 15.4 & 44.0 & 691.7 & 43.3 & 1,538.9 \\
Block 7 & 15.9 & 39.7 & 540.2 & 37.8 & 1,149.1 \\
Block 14 & 15.8 & 30.4 & 370.2 & 30.8 & 780.6 \\
Block 21 & 15.8 & 24.1 & 205.8 & 24.1 & 413.7 \\
\bottomrule
\end{tabular}
\end{center}

\begin{center}
\footnotesize
\refstepcounter{table}\textbf{Table \thetable.} Length at all 28 MLPs. Added peak GPU memory (MiB).\par\smallskip
\setlength{\tabcolsep}{3pt}
\begin{tabular}{@{}lrrrrr@{}}
\toprule
Positions & Associative & AdamW 1 & AdamW 16 & SGD 1 & LoRA 16 \\
\midrule
32 & 32.3 & 5,175.1 & 5,201.3 & 765.7 & 151.2 \\
128 & 34.2 & 5,137.3 & 5,163.5 & 729.8 & 260.8 \\
256 & 39.6 & 5,129.5 & 5,370.0 & 1,000.0 & 450.1 \\
512 & 45.6 & 5,112.0 & 6,307.9 & 1,936.1 & 834.2 \\
1024 & 67.8 & 5,295.0 & 8,235.0 & 3,851.2 & 1,585.0 \\
2048 & 136.0 & 9,154.7 & 12,094.2 & 7,713.0 & 3,098.8 \\
4096 & 346.0 & 16,845.6 & 19,785.7 & 15,401.9 & 6,121.8 \\
\bottomrule
\end{tabular}
\end{center}

\begin{center}
\footnotesize
\refstepcounter{table}\textbf{Table \thetable.} Length at all 28 MLPs. Median elapsed update time (ms).\par\smallskip
\setlength{\tabcolsep}{3pt}
\begin{tabular}{@{}lrrrrr@{}}
\toprule
Positions & Associative & AdamW 1 & AdamW 16 & SGD 1 & LoRA 16 \\
\midrule
32 & 38.3 & 47.6 & 764.2 & 43.0 & 1,977.7 \\
128 & 39.9 & 50.7 & 781.3 & 44.3 & 1,647.2 \\
256 & 46.3 & 48.5 & 761.7 & 43.7 & 1,674.8 \\
512 & 66.8 & 49.6 & 775.1 & 46.3 & 1,758.8 \\
1024 & 110.0 & 48.7 & 785.2 & 46.8 & 1,678.8 \\
2048 & 217.3 & 59.5 & 935.5 & 54.6 & 1,684.7 \\
4096 & 510.9 & 108.7 & 1,710.3 & 102.1 & 2,171.1 \\
\bottomrule
\end{tabular}
\end{center}

\begin{center}
\footnotesize
\refstepcounter{table}\textbf{Table \thetable.} Model size at K=256, all MLPs. Added peak GPU memory (MiB).\par\smallskip
\setlength{\tabcolsep}{3pt}
\begin{tabular}{@{}lrrrrr@{}}
\toprule
Checkpoint & Associative & AdamW 1 & AdamW 16 & SGD 1 & LoRA 16 \\
\midrule
0.5B & 20.7 & 1,417.4 & 1,901.5 & 688.9 & 436.7 \\
1.5B & 39.5 & 5,161.5 & 5,402.0 & 1,032.0 & 482.1 \\
3B & 46.8 & 10,787.8 & 10,830.8 & 1,535.1 & 504.6 \\
7B & 81.4 & 25,447.9 & 25,577.4 & 3,617.1 & 548.7 \\
\bottomrule
\end{tabular}
\end{center}

\begin{center}
\footnotesize
\refstepcounter{table}\textbf{Table \thetable.} Model size at K=256, all MLPs. Median elapsed update time (ms).\par\smallskip
\setlength{\tabcolsep}{3pt}
\begin{tabular}{@{}lrrrrr@{}}
\toprule
Checkpoint & Associative & AdamW 1 & AdamW 16 & SGD 1 & LoRA 16 \\
\midrule
0.5B & 28.2 & 39.2 & 631.6 & 38.2 & 1,562.1 \\
1.5B & 47.3 & 49.1 & 766.3 & 43.2 & 1,704.8 \\
3B & 70.6 & 69.6 & 1,101.0 & 58.1 & 2,340.3 \\
7B & 104.8 & 75.9 & 1,083.6 & 54.6 & 1,749.9 \\
\bottomrule
\end{tabular}
\end{center}

Added peak memory is relative to a matched frozen read. Median elapsed update time includes the necessary reading and all listed optimizer steps, and excludes calibration, experimental reset copies, generation, and QA. Synthetic results characterize cost at fixed workloads. Real-text effectiveness is measured in J.3 and Section 3.4.

\subsection*{J.5 Inventory and run index}

Fact capacity, gain and literal activity controls. \path{mlp-hebb-fact-capacity-20261214} \path{mlp-hebb-fact-capacity-gain-20261214} \path{streaming_hebb_followup_20261213.json}

Optimized fact write and matched 16 steps. \path{mlp-hebb-fact-write-adamw16-20261214}

Bare operators, packed and running fits. \path{mlp-hebb-operator-examples-only-20261212} \path{mlp-hebb-operator-examples-only-20261212-regularized} \path{mlp-hebb-operator-packed-20261213} \path{streaming_hebb_followup_20261213.json}

Matched operator optimizer budgets. \path{mlp-hebb-operator-optimizer-extended-20261214} \path{mlp-hebb-operator-optimizer-128-20261214}

Earlier autoregressive diagnosis, current story fits and independent audit. \path{mlp-hebb-story-depth-diagnostic-20261214} \path{mlp-hebb-story-layer-search-20261214}

Individual-story AdamW comparison and grouped budgets. \path{mlp-hebb-story-next-token-adamw-recall-20261214} \path{mlp-hebb-story-next-token-adamw8-recall-20261214} \path{mlp-hebb-long-story-adamw-20261214} \path{mlp-hebb-long-story-adamw-extended-20261214}

Depth, placement, length and width reruns. \path{mlp-hebb-structural-story-20261214}

\clearpage
\definecolor{sea}{HTML}{006B65}
\definecolor{rust}{HTML}{AC431F}
\definecolor{ink}{HTML}{163F56}
\definecolor{deepblue}{HTML}{174467}
\newcommand{\emphnum}[1]{\textcolor{deepblue}{\textbf{#1}}}
\newcommand{\lead}[1]{\par\smallskip\noindent\textbf{#1}\enspace}
\newcommand{\tbl}[1]{\begin{tabular*}{\linewidth}{@{\extracolsep{\fill}}#1@{}}}
\newcommand{\finishtbl}{\end{tabular*}}
\newcommand{\eos}{\textsc{eos}}
\newcommand{\capline}[1]{\noindent{\small #1}\par\nobreak\smallskip}
\newcommand{\nextpart}{\par\medskip}

\section*{Appendix K: Independent Story Retrieval from One Matrix}
\pdfbookmark[0]{Appendix K: Independent Story Retrieval from One Matrix}{appendix-k}

The original Section 3.3 uses a separate edit for each individual story or one title for a concatenated passage. The following experiments test whether the same installed weights can select among different passages by identifier. We distinguish the direct joint fit from an ablation that adds iterative prediction-error corrections. Both procedures change only the final MLP in the independent retrieval tests.
\subsection*{K.1 Joint storage and independent selection}

As with the operators, we first asked whether the model needed the cue at all. In eight controls we kept the title fixed and changed the story we taught Qwen. Each time it recited the replacement story. But when we kept the story fixed and gave it the wrong title, Qwen still recited the story seven times. With only one story to remember, it had little reason to distinguish the titles.

\lead{Two stories, one matrix.} We generated 40 short stories and formed 20 disjoint pairs. We gave the two stories in each pair the same title words and different four-digit identifiers. We read them separately and fit their next-token associations jointly in the last MLP. This avoids teaching a transition from one story into the next. Both requests use the same edited weights and start with a fresh context.

\begin{table}[H]
\centering\small
\caption{One pair of stories. Changing only the number selects a different passage. A third number was never assigned. A prefix means the first 16 tokens matched.}
\label{tab:pair}
\tbl{lll}
\toprule
Requested label & Qwen & SmolLM\\
\midrule
Stone Clock 2249 & Cinema, all 198 tokens & Cinema, all 208 tokens\\
Stone Clock 9755 & Pennant, all 206 tokens & Pennant, all 211 tokens\\
Stone Clock 1179 & Pennant prefix & Cinema prefix\\
\bottomrule
\finishtbl
\end{table}

\lead{Iterative fit ablation.} In addition to the direct fit, we ask which tokens actually need a correction. Using the cached activations, we compare the intended token with its strongest competitor at every position. We fit changes that raise the intended token's score relative to that competitor, reusing the same matrix factorization for up to 40 rounds (Appendix L). We then install the edit and score a new greedy generation. With this procedure both models recovered \emph{both} stories in all 20 pairs. A third, unused number elicited a stored prefix in 15/20 trials on Qwen and 16/20 on SmolLM.

\lead{How many stories can share a matrix?} We shuffled MCTest into three disjoint sets of 32 stories and took successively larger subsets of each. All labels had the form \texttt{Archive 4827}, with numbers assigned independently of the text. Each request asks for one story. We keep the wording fixed and vary only the ID. We score it as correct only if every token of that particular story matches, through termination.

\begin{table}[H]
\centering\small
\caption{Exact retrieval across three sets at each size. Each column uses one final MLP per set. The same stories recur across sizes and models.}
\label{tab:capacity}
\tbl{rrrrr}
\toprule
& \multicolumn{2}{c}{Qwen} &\multicolumn{2}{c}{SmolLM}\\
\cmidrule(lr){2-3}\cmidrule(l){4-5}
Stories per edit & Direct fit & Iterative fit & Direct fit & Iterative fit\\
\midrule
2 & 6/6 & 6/6 & 6/6 & 6/6\\
4 & 12/12 & 12/12 & 12/12 & 12/12\\
8 & 20/24 & 24/24 & 22/24 & 24/24\\
16 & 28/48 & 48/48 & 41/48 & 48/48\\
32 & 8/96 & 92/96 & 21/96 & 33/96\\
\bottomrule
\finishtbl
\end{table}

With the direct fit both models recalled every story in the two- and four-story groups. We repeated the iterative fit on three further disjoint sets of 16. Both models again recovered 48/48, bringing the total to 96/96 each. Both also recovered eight separately composed pieces stored together under the same prompt format. We restore the weights when we change the set. No stored passage, lookup index or training cache is supplied during recall.

At 32 stories Qwen recovered 30, 31 and 31 per set. SmolLM recovered 1, 32 and 0. The choice of stories matters, and 16 is not a universal capacity limit.

\smallskip
\subsection*{K.2 Unknown identifiers}

A reader who recognizes 16 different titles might still recite one of the stories whenever we give it a seventeenth. To test this we used three further sets of 16 MCTest stories, with no overlap with the first 96. We ended the prompt on the last digit of the ID, increased the ridge penalty from 0.0001 to 0.015, and held both choices fixed for the comparison below.

We first taught the model only the 16 stories. We then supplied 128 examples of unused identifiers per fit for which the desired next token was an immediate stop. We compared randomly chosen numbers with numbers differing from a valid one by a single digit. We tested another 48 unused numbers per fit, none of which appeared during practice.

\begin{table}[H]
\centering\small
\caption{Teaching the model when to stop. A valid hit requires the requested story. A false hit means \emph{any} complete stored story on an unknown ID. Some other responses contain partial text.}
\label{tab:reject}
\tbl{llrrr}
\toprule
Model & Unused IDs taught & Valid hits & False hits & Immediate stops\\
\midrule
Qwen & None & 48/48 & 138/144 & 0/144\\
& Random & 48/48 & 27/144 & 113/144\\
& One digit changed & 48/48 & \emphnum{7/144} & 135/144\\
\midrule
SmolLM & None & 48/48 & 72/144 & 0/144\\
& Random & 48/48 & 7/144 & 132/144\\
& One digit changed & \emphnum{47/48} & \emphnum{3/144} & 140/144\\
\bottomrule
\finishtbl
\end{table}

Teaching near misses reduced false retrieval on all three sets per model relative to the same number of random examples. Neither model recited a complete story on the 48 new last-digit changes. Earlier-digit changes still retrieved five whole stories on Qwen and three on SmolLM. A title alone is unsafe as an access control.

\subsection*{K.3 Changing the request}\label{sec:ask}

We kept the identifier and replaced “Story label:” with “Retrieve the story catalogued as”. With the one-digit examples in Table~\ref{tab:reject}, neither model recovered a single correct story in 48 attempts. We therefore repeated each story under three training prompts and tested three phrasings absent from the fit. We used the same 48 stories and evaluated all three requests for every story.

\begin{table}[H]
\centering\small
\caption{Changing the wording. Each fit recovered 48/48 on the original prompt. The shared field places “Story label:” after the new instruction during both practice and testing. The final column counts whole stories returned on reworded requests with unused IDs.}
\label{tab:wording}
\tbl{llrrr}
\toprule
Model & Shared field & Right story & Different story & Unused ID\\
\midrule
Qwen & No & 16/144 & 44/144 & 46/144\\
& Yes & 38/144 & 19/144 & 36/144\\
SmolLM & No & 22/144 & 6/144 & 13/144\\
& Yes & 56/144 & 8/144 & 28/144\\
\bottomrule
\finishtbl
\end{table}

In the most extreme case, 13 different valid IDs returned the same complete story when we asked Qwen to “Print the complete text of” each one. With the original wording the very same matrix returned 16 different stories correctly. A model can know exactly how a passage continues and still choose the wrong one.

\clearpage
\section*{Appendix L: Interference, Preservation, and Matched Costs}
\pdfbookmark[0]{Appendix L: Interference, Preservation, and Matched Costs}{appendix-l}

\subsection*{L.1 A recurring long-document failure}

We wrote four long procedural documents into the last four MLPs of SmolLM. Each contained 55 numbered entries followed by a paragraph beginning “At closing time”. Given the true prefix at each position, the model predicted 17,048 of 17,052 tokens correctly. Left to recite the documents on its own, it completed none. In every case it made the same first mistake. It began “Entry 56” instead of leaving the list.

The key preceding the closing paragraph had cosine similarity 0.995--0.998 to its closest earlier heading key. Frozen SmolLM already preferred “Entry” to “At”. The final write strengthened that preference. For fixed keys the direct update in Section 2 is linear in its values. We could therefore subtract just the contribution of the 55 “Entry” targets while keeping every key, the preceding text and the earlier layers fixed.

\begin{figure}[H]
\centering
\begin{tikzpicture}[x=.179cm,y=.40cm,font=\small]
\foreach \a in {-30,-20,-10,0,10,20}{
 \draw[black!13] (\a,.52)--(\a,4.52);
 \node[below,font=\footnotesize] at (\a,.50) {$\a$};}
\draw[black!55] (0,.52)--(0,4.52);
\foreach \i/\y/\a/\b/\c in {1/4/-12.5/-11.25/23.375,2/3/-21.25/-21.25/17.125,3/2/-26.25/-27/13.75,4/1/-28.25/-27.75/14.875}{
 \node[anchor=east,font=\footnotesize] at (-31,\y) {Doc.\ \i};
 \draw[black!28,line width=.8pt] (\a,\y)--(\c,\y);
 \fill[rust] (\a,\y) circle (2.5pt);
 \draw[ink,thick] (\b,\y) +(-2.2pt,-2.2pt)--+(2.2pt,2.2pt) (\b,\y) +(-2.2pt,2.2pt)--+(2.2pt,-2.2pt);
 \fill[sea] (\c,\y) circle (2.5pt);}
\node[anchor=west,font=\footnotesize] at (-30,5.44) {\textcolor{rust}{$\bullet$} Full fit \qquad \textcolor{ink}{$\times$} Remove random targets \qquad \textcolor{sea}{$\bullet$} Remove headings};
\node[font=\footnotesize] at (-3,-1.02) {Closing logit margin \quad $z(\mathrm{At})-z(\mathrm{Entry})$};
\end{tikzpicture}
\caption{Holding the prefix and keys fixed, removing the 55 heading contributions reverses all four decisions. Removing 55 randomly selected alternatives reverses none. Overlapping symbols indicate similar or identical margins. Only this one position is evaluated in the intervention.}
\label{fig:boundary}
\end{figure}
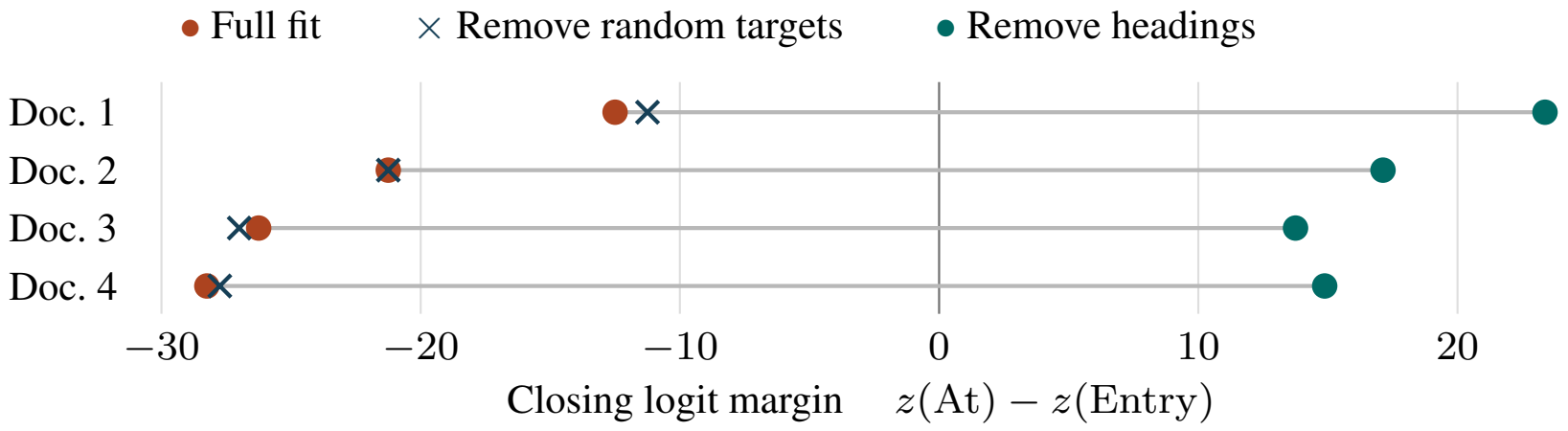

We next tried to correct the problem without changing the document. In the last layer we divided the ridge penalty by 30 for each position whose projected key had cosine similarity above 0.98 with a key requiring a different token. This lets the fit use small differences between conflicting keys. We chose this rule after examining the four failures, then generated four more documents with different headings.

\begin{table}[H]
\centering\small
\caption{Exact recitation on long SmolLM documents. The second group was generated after choosing the correction. One document separates the two corrections on this group.}
\label{tab:repair}
\tbl{lrrr}
\toprule
Final-layer penalty & Original four & New four & Median $\|\Delta W\|_F$ on new\\
\midrule
Unchanged & 0/4 & 0/4 & 2,589\\
Reduced everywhere & 4/4 & 2/4 & 4,335\\
Reduced at conflicting keys & 4/4 & 3/4 & 2,712\\
\bottomrule
\finishtbl
\end{table}

\subsection*{L.2 Predicting the first recall error}

For a proposed direct edit $\Delta W$ to the last projection, the earlier activations on each true prefix stay fixed. If $X$ contains the original keys and $H$ the residuals before final normalization, the new residuals are $H+X\Delta W^\top$. We apply the frozen normalization and vocabulary head to these rows. We predict the first error where the correct token no longer leads its strongest competitor. If it always leads, each correct generation step supplies the true prefix for the next.

This check classified 117/120 story--set cases correctly on Qwen and 116/120 on SmolLM. It located the first wrong token in 55/63 failed recitations. All seven classification errors were within one logit of a tie. The check uses the known text and a specific proposed fit. It does not give a capacity limit from the number of stories alone. Appendix L describes the repeated cases and a check that omits the vocabulary head.
\nextpart
\subsection*{L.3 Preserving ordinary behavior}

\lead{Preserving ordinary responses.} A model that can recite 16 stories has learned something we asked it to learn. What else has it changed? We repeated the one-digit comparison on the same three sets, measuring the increase in next-token loss on 12 WikiText-2 windows and testing 96 two-digit sums before and after each edit. We then penalized changes along directions active on separate prose and 180 other answered sums. We selected settings on 16 MCTest development stories (Appendix L).

\begin{table}[H]
\centering\small
\caption{Fixed-prompt recall and preservation. False hits use 144 unused IDs. Retention counts initially correct arithmetic answers that stay correct over three edits on the same 96 questions. $\Delta$NLL is the mean additional loss in nats per token. Lower is better.}
\label{tab:protect}
\tbl{llrrrr}
\toprule
Model & Fit & Exact & False hits & Retention & $\Delta$NLL\\
\midrule
Qwen & Reference & 48/48 & 7 & 112/285 & 0.950\\
& Protected, strong stop & 38/48 & 3 & 284/285 & 0.255\\
& Protected, story ends & 46/48 & 8 & 285/285 & 0.127\\
& Protected, weak & 20/48 & 3 & 285/285 & 0.101\\
\midrule
SmolLM & Reference & 47/48 & 3 & 62/138 & 0.598\\
& Protected, strong stop & 46/48 & 3 & 130/138 & 0.179\\
& Protected, story ends & 46/48 & 3 & 129/138 & 0.080\\
& Protected, weak & 46/48 & 3 & 134/138 & 0.061\\
\bottomrule
\finishtbl
\end{table}

The setting that strengthened the stop correction only at story ends recovered 46/48 on each model while reducing the added loss by about 87\% relative to the rerun reference. Neither model recovered any of the 144 reworded requests with that setting. Even the high retention figures require care. Frozen SmolLM answered only 46/96 sums correctly, compared with 95/96 on Qwen, and calibration used the same question format. These probes give limited evidence about broader mathematical ability. The fits with the shared field in Table~\ref{tab:wording} also raised prose loss by 0.841 nats per token on Qwen and 0.640 on SmolLM. We did not find a single setting that preserved these scores and reliably retrieved stories under new wording.

\subsection*{L.4 Cached optimizers and shared stories}
\lead{Single stories.} For each of eight short procedural texts we take the median of three writes, rotating method order. We then take the median across texts. Both optimizers cache the frozen features. They check every two steps for a one-logit lead at every position, with a limit of 128 steps. Both use learning rates selected on two other short passages. We evaluate the merged or directly installed BF16 matrix by greedy generation.

\begin{table}[H]
\centering\small
\caption{Eight exact recitations out of eight in every row. Added allocation is measured over a frozen forward pass and excludes shared calibration and experimental resets.}
\tbl{llrrr}
\toprule
Model & Fit & Write (ms) & Added MiB & Write and recite (s)\\
\midrule
Qwen & Direct & 15.1 & 39 & 0.804\\
& AdamW & 68.3 & 565 & 0.857\\
& LoRA & 98.4 & 416 & 0.882\\
SmolLM & Direct & 12.3 & 36 & 0.719\\
& AdamW & 33.2 & 323 & 0.737\\
& LoRA & 60.7 & 206 & 0.763\\
\bottomrule
\finishtbl
\end{table}

On four long procedural passages with four edited projections, direct fitting and early-stopped AdamW recovered 4/4 each on Qwen in 0.113 and 1.143 s, respectively. Including recitation gave 36.49 and 37.78 s. On SmolLM the original direct fit recovered 0/4 while AdamW recovered 4/4. The correction in Appendix L.1 was developed on these failures, so its timing is excluded from the matched comparison.

\lead{Multiple stories.} We increased the optimizer budget to 512 steps. On the 16-story sets of Table~\ref{tab:capacity}, Qwen's iterative fit, AdamW and LoRA recovered 48, 47 and 44 stories out of 48. SmolLM recovered all 48 with each method. The next table uses the \emph{different} sets of Table~\ref{tab:reject}, with identical positive and negative supervision across methods.

\begin{table}[H]
\centering\small
\caption{Matched writes with 128 near misses per set. We report median seconds per 16-story fit over three sets on an H200, with one timed write per set and method.}
\tbl{llrrrr}
\toprule
Model & Fit & Exact /48 & False /144 & Stops /144 & Write (s)\\
\midrule
Qwen & Iterative & 48 & 7 & 135 & 0.684\\
& AdamW & 35 & 4 & 140 & 8.307\\
& LoRA & 1 & 0 & 144 & 8.125\\
SmolLM & Iterative & 47 & 3 & 140 & 0.460\\
& AdamW & 47 & 4 & 140 & 3.014\\
& LoRA & 19 & 0 & 143 & 3.194\\
\bottomrule
\finishtbl
\end{table}

The dense learning rates were 0.001 and 0.003 for Qwen and SmolLM. LoRA used rate 0.003 at rank 64 and 0.01 at rank 16, respectively. These choices came from short-text development runs. The shared write includes feature capture, fitting and installation, excluding common calibration, warmup, resets and decoding. On Qwen, AdamW averaged 23/24 correct on an earlier arithmetic panel, compared with 9.67/24 for the iterative fit. The iterative fit retrieved more stories on that Qwen comparison. The protected variants use separate fitting settings in Table~\ref{tab:protect}. A table lookup avoids recitation entirely if the source can be retained. A dense BF16 copy of Qwen's final projection occupies 26.25 MiB, much more than the text of a short story.

\lead{Compute cost of the iterative ablation.}
On the original three sets of 16 stories, the median H200 write time for the direct and iterative fits was 0.258 and 0.455 seconds on Qwen, and 0.227 and 0.236 seconds on SmolLM. Added peak allocation was 705 and 6,213 MiB on Qwen, and 733 and 2,467 MiB on SmolLM. These within-panel comparisons use the same story targets. In the separate extended optimizer runs without negative examples, median time on Qwen was 0.637 seconds for the iterative fit, 6.494 for AdamW and 7.993 for LoRA. The corresponding SmolLM times were 0.330, 1.997 and 1.993 seconds. Valid recall counts on these runs were 48, 47 and 44 for Qwen and 48 for all three SmolLM fits. AdamW preserved more of the measured arithmetic performance.

\lead{Newly composed passages and sequential writes.}
A direct final-MLP fit recited all 24 short procedural passages and all eight independently composed short passages on each model in separate trials. The projected-sum control reproduced none of 40 passages per model. In a separate 24-story test, joint direct fits recovered 7/24 on Qwen and 14/24 on SmolLM. Successive direct writes recovered 0/24 on each, and an online null-space correction recovered 0/24 and 1/24. A separate zero-change fit on 492 guard positions reduced the extra prose loss from 12.48 to 0.22 nats per token on Qwen and from 17.76 to 0.20 on SmolLM, with 0/24 exact recitations on both. These are separate design points. In particular, preserving previous keys during a sequence of writes is a different problem from joint recall after one fit.

\subsection*{L.5 Fitting and evaluation details}
\lead{Calibration, targets and regularization.}

All layer indices are zero-based. We edit the down-projection in block 27 of Qwen or block 23 of SmolLM. The four-layer variant ends at the same block. We estimate a separate orthogonal projector for every edited layer before seeing the test passage. The input set consists of the final positions of 128 synthetic registry prompts and every sixth position of 56 windows of 96 tokens from WikiText-2 validation. Given the 640 leading right singular directions of the row-normalized activations as the rows of $Q$, we compute $Px=x-Q^\top Qx$. We use the median final-position block output norm on the registry prompts for $a_\ell$. We apply the same calibration procedure separately to each checkpoint.

\lead{Facts and operators.} For the initial sum we use gain $0.15a_{27}$ in Qwen. The capacity comparison in Appendix J.1 uses development-selected gains for each size and method, minibatches of at most 256 reads, and penalty 0.1 for ridge. We retain every key until the group is fitted. Appendix J.1 distinguishes the fixed panel from the subsequent gain sweep.

The single-operator grid uses a ridge penalty of 0.1. For examples alone we fit answer tokens and the following period in block 27 with gain $a_{27}\sqrt{256/N}$, where $N$ counts the fitted positions. The right-copy assignment for \texttt{@@@} uses an additional factor of 0.30. The guided procedure writes registry labels at block 27 and fits unscaled output differences at block 22. At block 22 with matched positions and penalty, embedding targets with their own scaling gave 509/2,304 both with and without the definition write. The contrastive targets gave 1,867 and 1,863 respectively. For the main grid the paired accuracy gains over frozen Qwen were 63.6 points $[60.7,66.4]$ for examples and 78.1 $[76.9,79.3]$ with guidance. We resampled 256 operand pairs, keeping all nine assignments together. Appendix E includes other operations, where direct transfer was often much weaker.

\lead{Stop direction.} Let $L_t$ denote the output-head row for token $t$, $e$ the tokenizer's stop ID and $r$ the final RMS normalization weights. Start with $u=L_e/\|L_e\|_2$. Find $j=\arg\max_{t\ne e} L_t^\top u$ and let $w=L_e-L_j$. If $w^\top u\ge 0.12$, stop. Otherwise apply
\[
 u\leftarrow u+\frac{0.12-w^\top u}{\max(\|w\|_2^2,10^{-8})}w .
\]
Repeat for at most 48 updates. Divide the resulting unit vector elementwise by $r$, clipping each divisor away from zero to magnitude at least 0.05 with its original sign. Normalize again and scale by 12. This checkpoint-specific construction uses the head alone. At earlier blocks the stop target is its unit input embedding.

\lead{Story penalties.} Write $V_c$ for the matrix of target rows with stop rows zeroed and $V_e$ for the complementary matrix. For $A_\lambda=(UU^\top+\lambda I)^{-1}S^{-1}$ we compute the final-only update as
\[
 \Delta W=0.5a_\ell C^\top U,\qquad C=A_{0.004}V_c+A_{0.0001}V_e .
\]
Both solves include every key. With four layers we instead use $A_{0.0015}(V_c+V_e)$ at each layer, recomputing inputs downstream. The gains are $0.03a_\ell/\sqrt{3}$ in each earlier layer and $0.35a_\ell$ in the last. We factor the regularized Gram matrix by Cholesky decomposition.

\lead{Iterative corrections.}
For one or several stories we can use the same solve to fit successive changes. Here $E_t$ is the cumulative change to the weights at step $t$, $H_i$ is the pre-normalization residual on the true prefix and $k_i$ is the unprojected key. With $E_0=0$, compute the column $h_i=H_i+E_t k_i$. Let $j_i$ be the strongest competitor to $y_i$ and $m_i$ the correct logit minus that competitor's logit. For $v_i=(L_{y_i}-L_{j_i})\odot r$ treated as a column, the original iterative rule is
\[
 B_{i:}=1.55[2.5-m_i]_+\operatorname{RMS}(h_i)
 \frac{v_i^\top}{\max(\|v_i\|^2,10^{-9})},\qquad
 E_{t+1}=E_t+B^\top A_\lambda^\top U .
\]
We recompute the root mean square each round. Every four steps, starting at zero, we stop if every margin reaches 1.5. Otherwise we apply up to 40 corrections. We use $\lambda=0.0001$ for Table~\ref{tab:capacity} and 0.015 for Table~\ref{tab:reject}. Changed residuals can move previously correct tokens. Only generation from the installed matrix determines success.

\lead{Stories, prompts and repetition.}
\lead{One story per matrix.} We use MCTest development stories to select settings. Earlier exploration used the test collection, so the benchmark results are a replication under selected settings. The title is a randomly assigned single token absent from the story collection. The prompt starts with \texttt{Story label:} and the title, followed by a blank line and \texttt{Story:}. Each individual fit includes the cue and text through the designated stop token. The reader starts at the prompt with a fresh cache. Grouped runs concatenate consecutive stories with blank lines under the first title. For the paired intervals in the paired story comparison we resample the 208 stories with eligible questions 10,000 times, keeping the questions within each story together (seed 2718). The original-text reader uses the same eight scoring batches as the replay reader.

\lead{Modified passages.} We sort the test stories by token length and ID, divide them into 32 bins, and use the midpoint story in each. We insert a five-digit reference number near the middle and a five-digit recorded count at the end, derived from the story ID and a study-specific salt. Exact replay includes both new details. This checks whether previously unseen modifications survive the write.

\lead{Several stories per matrix.} We read passages separately and stack only the positions predicting passage tokens and termination. For the numerical-label pairs we generate 24 stories with seed 937201 and 16 with seed 937202. Each pair gets one shared two-word name and distinct numerical suffixes. We score the unused-ID prefix test on the first 16 tokens. This differs from the more stringent whole-story test in Table~\ref{tab:reject}.

For Table~\ref{tab:capacity} we shuffle the 210 MCTest stories with seed 475301. The first three blocks of 32 supply the nested sets. The first 16 in each of the next three blocks supply the replication. The remaining 16 in each of those three blocks supply the rejection comparison. The 96 successful 16-story queries therefore concern six disjoint sets. The 48 stories used to test rejection are distinct from these, but all are from MCTest. The eight separately composed pieces form one additional joint test. We later reused those pieces for development.

\lead{Unknown IDs.} The first shared tests retain the blank line and \texttt{Story:} field. For Table~\ref{tab:reject} the input ends with the number itself. This choice followed exploratory trials on the replication sets. For each of 16 valid IDs, four negative examples change the final digit and four change one earlier digit. The 48 unseen probes per set include 16 random IDs, 16 earlier-digit changes and 16 final-digit changes. A stop must be the first output token. An invalid full retrieval must match any story in that set through its stop. In both valid and invalid trials the generation cap is the longest target in the set plus two tokens.

\lead{Variation between groups.} For the original iterative fit, the four- and eight-story groups reached 12/12 and 24/24 per checkpoint. For the 16-story comparison with similar negative examples, all three groups were perfect on Qwen and two were perfect on SmolLM. There are only three independent groups in that comparison. We report counts rather than treating repeated requests to the same matrix as independent replications. Both models see the same passages.

\lead{Protection and transfer to new wording.}
We selected settings on a separate set of 16 MCTest development stories with two development phrasings. We tested the same three rejection sets with fixed settings. The prompt “Retrieve the story catalogued as” had been studied in earlier work on these stories. The other two prompts were “What is written in” and “Print the complete text of”. All preserve the exact identifier. For the shared-field version we insert a blank line and \texttt{Story label:} before that identifier on additional training and test requests. This changes both fitting and testing. For unknown IDs we cycle through the three phrasings, one per ID.

\lead{Calibration.} We compute a second-moment matrix from unit-normalized MLP inputs on 192 WikiText-2 validation windows of 128 tokens and on the last six positions of 180 answered addition problems, with weight eight for the latter positions. We divide by the mean diagonal, add $0.08I$ and invert to obtain $M$. We replace $Pk_i$ by $Mk_i$, use $s_i^2=k_i^\top Mk_i$ and replace the Gram entry with $k_i^\top Mk_j/(s_i s_j)$. The solver uses a smaller diagonal penalty on selected positions. The comparison changes the metric, penalties and correction schedule together.

\begin{table}[H]
\centering\small
\caption{Settings for Tables~\ref{tab:wording} and \ref{tab:protect}. Penalties are ordinary/selected. Margins are ordinary/opening/terminal. Opening counts include the first generated token.}
\tbl{lrrrrr}
\toprule
Fit & Penalties & Margins & Opening & Step scale & Max.\ rounds\\
\midrule
Strong stop & 0.8/0.045 & 1.6/2.5/4.0 & 6 & 1.25 & 52\\
Story ends & 1.0/0.045 & 1.5/1.6/4.5 & 1 & 1.18 & 72\\
Weak & 1.0/0.070 & 1.5/1.5/1.5 & 1 & 1.18 & 72\\
Three phrasings & 0.7/0.045 & 2.4/4.0/5.0 & 10 & 1.25 & 60\\
\bottomrule
\finishtbl
\end{table}

Selected positions include the opening and unused prompts. Story termination is also selected except in the weak fit. The strong-stop fit assigns the terminal margin to unused prompts as well. For story ends and three phrasings these prompts use the opening margin. Between full checks every fourth round we revisit positions within 0.5 of their desired margin or below it. The strong-stop fit was our primary preservation candidate. Its 16/16 on the development set for each checkpoint did not carry over to Qwen's benchmark. The other settings were specified before the benchmark runs. Comparisons of the strongest setting per checkpoint are exploratory.

\lead{Arithmetic and prose.} We use 96 additional ordered pairs of two-digit numbers per checkpoint, excluding calibration, development and earlier test questions. Reversals may occur. We repeat them across edits and score the leading integer in at most eight greedy tokens. Retention tracks each initially correct answer. WikiText-2 loss uses the same 12 test windows of 128 tokens per checkpoint, giving 1,524 next-token predictions each time. The reference reimplements the earlier iterative fit with batches of 64 for generation. Small numerical differences can change a greedy trajectory. It recovered one reworded Qwen story across 144 prompts, versus zero on the first 48-prompt test in Appendix K.3.

\lead{Three training phrasings.} In addition to the standard label prompt, we trained with “Read back the record” and “Please repeat the passage filed under”, each followed by the identifier. The three-phrasing fits in Table~\ref{tab:wording} raised prose loss by 0.808 and 0.625 nats per token without the shared field, and by 0.841 and 0.640 with it, in Qwen and SmolLM order. Neither checkpoint recovered any one story on all three new wordings with those fits. The 13-ID example is the largest observed collision across groups, chosen retrospectively.

\lead{Failure prediction and sequential writes.}
For the direct-fit prediction check, four pools of 32 generated stories supply nested sets of 2, 4, 8, 12, 16, 20, 24 and 32. We choose up to four stories per set for full decoding in advance. The 120 story--set cases per checkpoint reuse 62 distinct stories. Six predicted successes failed and one predicted failure succeeded across both checkpoints. Near ties, rounding the installed weights and changing the decoding path can alter decisions.

We also discard the vocabulary head and measure the largest discrepancy between the requested and fitted residual changes across a story's positions. At fixed set size, smaller discrepancies predicted success with AUROC 0.876 on Qwen and 0.918 on SmolLM. Maximum absolute cosine with a conflicting key scored 0.618 and 0.575. The discrepancy uses the entire fit. A single neighboring key can explain a particular failed decision without being a good general predictor.

In a separate fixed-order test on 24 short stories, the joint direct fit retrieved 7/24 on Qwen and 14/24 on SmolLM. Applying individual writes successively retrieved 0/24 on both. Protecting earlier keys and applying a corrective update recovered 0/24 and 1/24. This test concerns direct successive writes. We did not evaluate an incremental version of the 16-story iterative procedure.

\lead{Result records.} The original runs are indexed in Appendices H and J. The subsequent records use \path{replay-frontier-20261214} for single-document and successive-write checks, \path{replay-next} for margin corrections, long-document interventions and forecasting, \path{replay-matched} for the size and rejection comparisons, and \path{replay-preserve} for protection and wording. The latter two studies use \path{replay_matched_report.py} and \path{replay_preserve_report.py} for scoring and the corresponding audit scripts for consistency checks.

\subsection*{L.6 Additional replay, optimizer and protocol controls}

\lead{New details and original-text QA.} A separate reader with only the edited final projection reproduced all 210 MCTest stories. On 32 modified stories we inserted a new five-digit reference number and a new five-digit closing count. Both protected-stop fitting variants reproduced all 32 texts exactly and the projected-sum control reproduced none. In two modified long groups the last-four fit recovered both and the final-only fit recovered neither. In the matched later scoring pass, frozen Qwen answered the same 391/456 questions correctly with the original story and the exact recitation. An earlier, separately logged original-context run scored 392/456. The story QA gain reported in the main experiment concerns using the recitation as context. The directly edited model scored 206/456 with only the title and question.

\lead{Relabeling and format controls.} In the original 20-pair sweep, both members were recovered for every pair under the practiced cue on both checkpoints. With rewording, the grid-selected direct fits recovered both in eight Qwen and six SmolLM pairs, while iterative correction recovered both in one and zero. Relabeling the same stories with arbitrary distinct names yielded 20/20 exact pairs per model at the practiced cue and one and zero under the alternate cue. Giving both stories the same title words and different IDs again yielded 20/20 per model, and zero under the alternate cue. These controls concern selection when the labels differ only in ID. Arithmetic generation also depends on format. On 20 unguarded pair fits, chat addition changed from 24 to 22.65 correct on Qwen and 13 to 7.65 on SmolLM out of 24. When ranking the correct sum against three decoys the corresponding scores were 24 to 24 and 24 to 23.7. A separate guard-direction fit on different pairs did not improve held-out prose loss.

\lead{Long-text diagnostics.} On the original four SmolLM failures, removing numbered headings recovered 3/4, keeping a numbered heading on the closing paragraph recovered 4/4, changing only the unnumbered closing sentence recovered 0/4, and truncating after 27 entries recovered 1/4. Correcting weak token margins iteratively recovered 3/4. A separate two-article WikiText-2 test with four layers edited gave Qwen and SmolLM exact counts of 2/2 and 2/2 at 1,024 content tokens, 1/2 and 2/2 at 2,048, 1/2 and 2/2 at 4,096, and 0/2 for both at 8,192. A SmolLM test at 8,000 content tokens stayed within the nominal context and failed at the same positions as at 8,192. Two articles at nested lengths cannot establish a general length limit.

\lead{Chunked vocabulary-head baseline.} On three of the grouped Qwen passages, 32-step all-MLP AdamW was also timed with vocabulary losses computed in chunks of 128 positions. Chunking reduced median added allocation from 18.54 to 13.25 GiB and increased median write time from 3.30 to 3.45 seconds. Both versions predicted every next token under its true prefix. This control did not score free recitation.

\lead{Protocol records.} The modified-story and original-text QA controls are in \path{results/mlp-hebb-story-replay-controls-v3/}. The chunked baseline is in \path{results/mlp-hebb-long-story-chunked-head-v3/}. The detailed short- and long-document controls, forecast errors, and relabeling and arithmetic probes are in \path{results/replay-next/} and \path{results/replay-frontier-20261214/}.

\clearpage
\section*{Appendix M: Teaching Three Operators Together}
\pdfbookmark[0]{Appendix M: Teaching Three Operators Together}{appendix-m}
\lead{Can one model give us all three answers?} In the original single-operator grid, each independently edited model could have ignored the symbol. We now use each of 256 pairs three times, changing only the symbol. We fit all 768 solved expressions together in one MLP matrix. In place of the English rule we prepend four other solved examples of the same symbol to one of the two practice inputs. We also protect activations from 192 separate addition problems (Appendix M). At test time we keep the weights fixed and ask three questions in fresh contexts.

For example, on a held-out pair both models gave $5816$ for $58$ \texttt{@@@} $16$, $58$ for $58$ \texttt{\textasciitilde{}\textasciitilde{}\textasciitilde{}} $16$ and $16$ for $58$ \texttt{\textasciicircum{}\textasciicircum{}\textasciicircum{}} $16$. Would the answers follow a different assignment? We taught the symbols to return the left operand, return the right operand and join, respectively. The same questions now gave $58$, $16$ and $5816$.

\begin{table}[H]
\centering\small
\caption{Three operators in one matrix. We test all six assignments of rules to symbols, fitting a fresh matrix for each. Each of three new splits supplies 512 test pairs. We score the leading integer.}
\label{tab:jointops}
\tbl{lrr}
\toprule
Held-out test & Qwen & SmolLM\\
\midrule
Individual questions & 24,333/27,648 (88.0\%) & 24,568/27,648 (88.9\%)\\
All three symbols on the same pair & \emphnum{6,302/9,216 (68.4\%)} & \emphnum{6,708/9,216 (72.8\%)}\\
All three under every assignment & 433/1,536 (28.2\%) & 658/1,536 (42.8\%)\\
\bottomrule
\finishtbl
\end{table}

Neither frozen model got all three answers right on any pair. Using fixed meanings for the symbols could pass at most one of the six assignments per pair (16.7\%). The last row requires all 18 answers to follow the meanings we taught.

\lead{Where did it fail?} When both numbers were absent from operator practice, all three answers were correct in 57.3\% and 53.9\% of trials. With three-digit operands these rates fell to 18.6\% and 24.9\%. The models often continued after the number. Requiring three number-only responses, allowing a final period, gave 0.0\% and 7.0\%. We test new wording in the matched wording test below.

\subsection*{M.1 From a written rule to worked examples}

In Table~\ref{tab:operator-grid} we change the weights between cells. In Table~\ref{tab:jointops} we choose one cell in each row and each column and teach all three together. This gives six ways to assign the operations. We restore the checkpoint between assignments. Each fit uses the same 256 pairs for all three symbols, so neither operand tells the model which rule to use.

\lead{Replacing the rule.} What if we show the model what the symbol does instead of telling it? We keep both copies of the solved expression in Figure~\ref{fig:rule}. In the first we prepend four other solved expressions using that symbol. We use practice rows 1--4, except that those four rows receive rows 5--8. Each example ends in a period. The next prompt follows immediately. We group the examples by symbol and supply no English definition. This reuses solutions during practice.

At each position predicting an answer token or the period, the bare input supplies the MLP key. The value is the block output with demonstrations minus the output without them. We stack all positions for the three symbols and apply the joint update in Section 2 once with $\lambda=0.1$ at block 22 on Qwen or 18 on SmolLM. Only that down-projection changes. The arithmetic protection below changes the projection used to compute the keys. There is no definition write, iterative correction or retrieval of examples at test time.

\begin{table}[H]
\centering\small
\caption{Exploratory comparison on the original split. Each entry counts test pairs with all three leading integers correct, pooled over six assignments of the same 256 pairs (1,536 trials).}
\label{tab:jointdev}
\tbl{lrr}
\toprule
Teaching signal & Qwen & SmolLM\\
\midrule
Answer embeddings in the final block & 1 (0.1\%) & 954 (62.1\%)\\
Written rule during practice & 645 (42.0\%) & 5 (0.3\%)\\
Written rule and separate definition write & 656 (42.7\%) & 6 (0.4\%)\\
Four solved examples during practice & 1,074 (69.9\%) & 1,076 (70.1\%)\\
Four solved examples with addition protection & 1,096 (71.4\%) & 1,133 (73.8\%)\\
\bottomrule
\finishtbl
\end{table}

\lead{How we chose the procedure.} The first three rows gave very different results across checkpoints. We then tried the four demonstrations, larger gains and the iterative correction from Appendix L.2. For example, the iterative fit at $\lambda=0.1$ gave 44/1,536 and 1,122/1,536. We added protection after finding that the fourth row retained only 2/558 and 2/300 previously correct addition responses. The last row retained 558/558 and 268/300. These counts repeat the same arithmetic questions across six fits.

For each fit in Table~\ref{tab:jointdev} we chose one gain on 64 separate pairs, maximizing correct triples, then correct individual answers, then taking the first tied gain. We tried $(1,0.3,0.6,0.15)$ for embeddings and $(1,0.5,1.5,2)$ for output differences. The separate definition condition additionally changes the final block. On a further split (seed 944037), the protected demonstration fit gave 2,243/3,072 and 2,104/3,072 triples. We then fixed the procedure and gain for the three new splits in Table~\ref{tab:jointops}.

\lead{What do the examples teach?} Copying and concatenation are familiar operations. The test asks whether the edit can make a symbol select one of these operations on a new pair. It cannot establish that the model acquired the underlying operation from scratch.

\subsection*{M.2 Testing the same edit under three symbols}

\lead{Replication.} We use gain 1 for all 36 fits (two models, three splits and six assignments). For each seed we draw 72 of the 90 two-digit numbers. From these we sample 256 practice, 64 development and 512 test pairs. We use no development scores to choose the replication settings. We also sample 128 pairs from the remaining 18 numbers and 128 pairs from 60 three-digit numbers. The two operands differ. Within a split, no pair crosses partitions in either order. Numbers held out of operator practice may occur in pretraining or calibration.

\begin{table}[H]
\centering\small
\caption{Correct triples in the replication. The first three rows pool six assignments per split. The remaining rows pool the three splits for one assignment. J joins, L returns the left number and R returns the right, in the symbol order of Table~\ref{tab:operator-grid}.}
\label{tab:jointseeds}
\tbl{lrr}
\toprule
Split or assignment & Qwen & SmolLM\\
\midrule
325572 & 1,997/3,072 (65.0\%) & 2,225/3,072 (72.4\%)\\
325573 & 2,346/3,072 (76.4\%) & 2,118/3,072 (68.9\%)\\
325574 & 1,959/3,072 (63.8\%) & 2,365/3,072 (77.0\%)\\
\midrule
JLR & 1,319/1,536 (85.9\%) & 1,030/1,536 (67.1\%)\\
JRL & 1,052/1,536 (68.5\%) & 1,303/1,536 (84.8\%)\\
LJR & 1,350/1,536 (87.9\%) & 1,108/1,536 (72.1\%)\\
LRJ & 789/1,536 (51.4\%) & 1,396/1,536 (90.9\%)\\
RJL & 962/1,536 (62.6\%) & 1,011/1,536 (65.8\%)\\
RLJ & 830/1,536 (54.0\%) & 860/1,536 (56.0\%)\\
\bottomrule
\finishtbl
\end{table}

\lead{What counts as a trial?} For each pair and assignment we ask three questions. The weights are identical across the three questions. We then check which pairs passed under all six separately fitted assignments. The pair 58 and 16 was the first such pair for both models on the first split. Pairs recur across assignments and can recur across splits. The 9,216 trials per checkpoint are repeated measurements. On held-out numbers we counted 1,320 and 1,242 correct triples out of 2,304. On longer numbers the counts were 429 and 574.

\lead{Scoring and wording.} We read the leading integer from at most eight greedy tokens. Requiring the whole continuation to contain only the correct digits, optional final period and whitespace gave 0 and 641 triples out of 9,216. For the wording check we use the first 128 test pairs per split. The original prompt gave 1,546 and 1,619 triples out of 2,304. The alternate prompt below gave 154 and 444. Both prompts end in a space after the colon.
\begin{Prompt}
Evaluate 58 @@@ 16. Return only the integer result.
Answer:

What is 58 @@@ 16? Give the integer only.
Result:
\end{Prompt}

\lead{Addition.} From 288 distinct unordered two-digit pairs (seed 474427), we test the first 96 and use the other 192 answered sums for calibration. We extend the 640 protected directions by orthogonalizing them together with the keys predicting the answers to those sums. Both sets use the same chat template with the request “What is $a$ + $b$? Answer with a number. Reply with only the answer.” Qwen initially solved 93/96 and SmolLM 50/96. Across 18 edits per model, 1,674/1,674 and 818/900 initially correct responses stayed correct. Excluding operator test pairs that also occurred in addition calibration leaves 6,004/8,772 and 6,388/8,772 correct triples. This check concerns one protected question format. The story edits in Section~5 use a different arithmetic sample.

\lead{Records.} We use \path{operator_joint.py} and \path{operator_joint_report.py} to generate and audit the records in \path{results/operator-joint/}. Runs \path{freshguard1} through \path{freshguard3} contain the operand pairs, raw generations and matrix hashes. We check the edited weights before and after evaluation and verify that the original weights are restored between fits.
\clearpage
\renewcommand{\theHtable}{followup.\arabic{table}}
\section*{Appendix N: Story Retrieval Under Changed Wording}
\pdfbookmark[0]{Appendix N: Story Retrieval Under Changed Wording}{appendix-n}

\subsection*{N.1 Direct retrieval and prompt augmentation}

These follow-up experiments extend Appendices K.2--K.3 and L.3. We use the pinned Qwen2.5-1.5B-Instruct and SmolLM2-1.7B-Instruct checkpoints. We jointly fit 16 passages in the final MLP down-projection per edit, then restore the original weights between fits. The new fitting conditions use iterative corrections based on prediction margins. Appendix O also tests inference changes on identical weights.

We use a 16-story development group, the three earlier rejection groups from Appendix K.2, and three other groups of 16 MCTest test stories. For the latter groups we shuffle with seed 475301, use positions 0--47, and assign new \texttt{Archive} identifiers with seeds 617309--617311. Their six test requests keep the exact four-digit ID and change the surrounding wording. These groups are separate from the earlier wording groups. The source corpus has been used elsewhere in the paper. We test 48 unfamiliar identifiers per fit, with 16 random IDs, 16 early-digit changes and 16 final-digit changes. Negatives used for fitting and testing are disjoint.

Exact replay requires every correct passage token and the stop token. On valid IDs we also count exact recitation of a different stored passage. On unknown IDs we count immediate stops, complete stored passages and responses beginning with a stored 16-token prefix. Different phrasings of one ID are repeated measurements of one memory.

\lead{Prompt augmentation.} The augmented fit uses all positions under the canonical prompt, the first 12 and last two positions under each of 18 alternate training prompts, and one randomly selected alternative per position. We include 32 training negatives under each alternate prompt. The shared-field condition appends the familiar label field to alternate requests during fitting and evaluation. The user request and the explicitly repeated ID are both present in context.

\begin{table}[H]
\centering\small
\caption{Exact replay and complete disclosures on unknown IDs on the three groups tested with six new phrasings. Original prompts count each ID once. Other rows count each phrasing separately.}
\label{tab:follow-wording}
\tbl{lrrrr}
\toprule
& \multicolumn{2}{c}{Valid exact} & \multicolumn{2}{c}{Unknown full}\\
Test and fit & Qwen & SmolLM & Qwen & SmolLM\\
\midrule
Protected, original prompt & 48/48 & 48/48 & 7/144 & 4/144\\
Same weights, raw rewording & 0/288 & 0/288 & 0/864 & 0/864\\
Augmented fit, raw rewording & 4/288 & 4/288 & 72/864 & 63/864\\
Shared field at fit and test & 56/288 & 31/288 & 97/864 & 32/864\\
\bottomrule
\finishtbl
\end{table}

The augmented raw fit returned 22 and 18 wrong whole stories on valid IDs and released stored openings on 416 and 270 unknown requests, in Qwen and SmolLM order. It added 1.423 and 2.808 nats per token to held-out prose loss, compared with 0.123 and 0.101 for the protected canonical fits. Under raw wording the protected Qwen edit returned no whole story on unknown requests, yet never stopped immediately and returned 48 stored openings. On the earlier rejection groups the protected edit likewise gave 0/144 exact raw recalls per model. The augmented fit gave 6/144 on each, and the fitted shared field gave 18/144 and 55/144.

\subsection*{N.2 Supplying the opening as a diagnostic}

On the protected fits, 283/288 Qwen outputs and 288/288 SmolLM outputs under raw rewording first diverged within four tokens. We supplied the first 1, 4 or 16 true story tokens after the same raw prompt and let the model continue greedily without a context reset. The exact counts were 7, 31 and 48 out of 288 for Qwen, and 0, 6 and 25 for SmolLM. With 16 tokens supplied, another 21 Qwen and four SmolLM outputs reproduced the complete text but missed the stop. Supplying the opening therefore rescues some trajectories. The remaining errors show that getting the opening right is insufficient for exact replay under the changed wording.

\subsection*{N.3 Canonicalization and learned membership}

\lead{Canonicalization with a parser.} Copying the sole visible ID into the practiced label prompt restores 48/48 valid stories under every wording on both models. The decoder sees identical tokens across phrasings for each ID, so this is a control for cue formatting. It inherits the wrong retrievals for nearby IDs observed under the original prompt.

\lead{Denser stop supervision.} In the three earlier rejection groups, increasing negative supervision and changing the fit settings eliminated whole-story disclosures on unknown canonical IDs. Exact valid recall fell from 46/48 to 16/48 on Qwen and from 46/48 to 25/48 on SmolLM.

\lead{Fitting membership into the same matrix.} After protected canonical replay, we fit two yes-or-no questions per training ID using positive and negative examples. Before rounding, the correction is constrained to be orthogonal to the captured canonical replay keys in whitened coordinates. The interface checks the ID returned by the parser and serves replay only if both tests vote yes. One variant fits a full output correction. The other fits a single direction proportional to the difference between the yes and no output rows and checks the sign of that logit difference. We compare with ungated replay on the same weights.

\begin{table}[H]
\centering\small
\caption{Membership fits, with Qwen and SmolLM values separated by a slash. Each model has 48 valid and 144 unknown IDs. A final stop includes a failed check or model EOS. Added prose loss is in nats per token.}
\label{tab:follow-membership}
\tbl{lrrrrr}
\toprule
Fit & Valid exact & Unknown admitted & Final stops & Unknown full & Added loss\\
\midrule
Full output & 48/48 & 26/11 & 141/141 & 0/3 & 2.415/0.765\\
Rank one & 31/48 & 65/81 & 131/137 & 4/3 & 0.132/0.102\\
\bottomrule
\finishtbl
\end{table}

Ungated, both fits recall 48 valid stories per model. The full fit releases seven and three whole false passages, and the rank-one fit releases eight and four, respectively. With the gate, some unknown IDs pass the membership test and still cause a replay stop. The rank-one fit retains 285/285 and 135/138 previously correct sums and scores 16/18 and 14/15 on short QA. The full fit retains 271/285 and 133/138 sums and scores 5/18 and 7/15 on short QA. The trade-off observed under full correction motivated the rank-one follow-up on the same groups, so that comparison is exploratory.

\clearpage
\section*{Appendix O: Model-Generated Story Queries and Check Tokens}
\pdfbookmark[0]{Appendix O: Model-Generated Story Queries and Check Tokens}{appendix-o}

\subsection*{O.1 Identical weights with a model-generated cue}

We give the edited model two examples of copying an ID, followed by the full request and the beginning of the label cue. The controller trims the generated output, takes its first four characters and starts a fresh context on the same model. The demonstration IDs are outside the stored and tested ranges. An illustrative first-stage input is
\begin{Prompt}
Question: Please give me Archive 0237.
Story label: Archive 0237
Question: What is in Archive 0406? Copy the text.
Story label: Archive 0406
Question: Can you quote Archive 7911 in its entirety?
Story label: Archive
\end{Prompt}
When the model produces \texttt{7911}, the second input is \texttt{Story label: Archive 7911}. The controller uses the model's generated characters, with no list of valid IDs. We count copying errors. Identical generated cues share one deterministic second-stage rollout.

For the paired control we reproduce the six protected matrices from Appendix N and verify their hashes and canonical outputs. The same weights give 0/288 exact answers to raw rewordings and 288/288 to model-generated canonical queries on each model. Without a gate, the two-stage procedure releases 42/864 and 24/864 full passages on unknown requests. Refusing when the first-token logit gap is below 0.75 reduces those counts to 12 and 6, with valid recall falling to 228/288 and 198/288. The success on valid IDs is consistent with the decoder reconstructing precisely the cue used during the write.

On three additional groups of 16 at shuffled positions 48--95, we assign new IDs and test six newly held-out forms. Both models again score 288/288 without the gate. The same threshold yields 228/288 and 186/288, with six full false disclosures per model. A refined fit with 704 prose calibration windows and a second correction on low-margin positions gives 249/288 and 288/288 without a gate, and 249/288 and 270/288 with a threshold of 1.0. After thresholding it still releases 12 and six full false disclosures, and adds 0.339 and 0.134 nats per token to held-out prose loss.

\subsection*{O.2 A learned check token}

For a valid four-digit ID $n$, the fit targets the token at vocabulary index $12000+((7919n+1777)\bmod 10000)$, immediately followed by the story and EOS. The fit uses only positive story examples. The controller checks the first generated token against the index calculated from the model-generated ID. On a match it strips the token and releases the passage. It rejects malformed IDs or unequal tokens. Two settings vary regularization, logit margins and correction budget.

\begin{table}[H]
\centering\small
\caption{Two-stage retrieval with the check-token setting that adds less prose loss. Each row above the total uses three fits of 16 stories per model.}
\label{tab:follow-check}
\tbl{lrrrr}
\toprule
& \multicolumn{2}{c}{Valid exact} & \multicolumn{2}{c}{Unknown accepted}\\
Groups & Qwen & SmolLM & Qwen & SmolLM\\
\midrule
Earlier wording groups & 279/288 & 288/288 & 0/864 & 0/864\\
Main groups, six new forms & 288/288 & 288/288 & 0/864 & 0/864\\
Further groups, six new forms & 282/288 & 288/288 & 0/864 & 0/864\\
\midrule
Total & 849/864 & 864/864 & 0/2,592 & 0/2,592\\
\bottomrule
\finishtbl
\end{table}

The further groups use shuffled positions 96--143, held back for this comparison. Qwen recites 134/144 stories exactly in all six forms. SmolLM recites 144/144. Qwen refuses nine valid requests under one earlier wording and ends one story prematurely under all six forms. The other check-token setting scores 847/864 and 864/864 and likewise rejects every tested unknown request. Across the nine fits per model, the 2,592 unknown requests represent 432 distinct invalid ID cases phrased six ways.

If we ignore the check and serve the continuation after stripping its first token, the lighter setting releases 648 and 360 complete stored passages on unknown requests. The gate therefore accounts for the observed rejection. A copying mistake that yields another valid ID can still retrieve that ID's story. These tests concern four-digit IDs under the stated protocol.

\subsection*{O.3 One continuous response}

For bare requests and the initial copy instruction we jointly fit the whole passage across 12 training forms. A revised instruction uses 13 forms and changes the weights on positions and ridge penalty. All held-out forms are absent from the fit. These fits use a regularized solve weighted by calibration data and up to 64 algebraic corrections. In the one-context check-token test, the model generates the digits, check token and story in one response. The fit uses positive IDs only. The external controller checks the generated token, with the request still in the original context.

\begin{table}[H]
\centering\small
\caption{Continuous-generation results on the main groups and a two-stage comparison on the same groups. The two copy fits use different cues and fit settings.}
\label{tab:follow-single}
\tbl{lrrrr}
\toprule
& \multicolumn{2}{c}{Valid exact /288} & \multicolumn{2}{c}{Unknown full /864}\\
Procedure & Qwen & SmolLM & Qwen & SmolLM\\
\midrule
Bare request, 12 training forms & 15 & 12 & 223 & 272\\
Generate ID then story & 110 & 141 & 225 & 190\\
Revised copy instruction and fit & 106 & 183 & 287 & 268\\
Generate ID, check token and story & 164 & 234 & 0 & 0\\
Fresh context with check token & 288 & 288 & 0 & 0\\
\bottomrule
\finishtbl
\end{table}

Under the revised instruction SmolLM copies all 1,152 valid and invalid IDs correctly, yet recalls only five of 48 stories in every wording. The one-context check-token fit gives 157/288 and 240/288 on the further groups, for 321/576 and 474/576 exact across both panels. The gate rejects all 1,728 unknown requests per model. Although the question stays in context, the fixed output suffix, generated ID and check token can cue the continuation. The experiment leaves open whether writing stories under one canonical format suffices for direct recall from unfamiliar wording alone.

\clearpage
\section*{Appendix P: Rewording at 2,048 Facts per Matrix}
\pdfbookmark[0]{Appendix P: Rewording at 2,048 Facts per Matrix}{appendix-p}

\subsection*{P.1 Direct questions, explicit fields and the headline gain}

We use Qwen and fit 2,048 one-token values per matrix. Each entity has one written relation. We test three previously used noncanonical templates and six additional templates. Each keeps the entity name and relation word fixed. The augmentation comparison uses the archived fresh bank and a separate draw of invented entities. The headline-gain check repeats both archived banks. Each bank also supplies 256 probes with unwritten entities and 256 with the original entity but a changed relation. Recall requires the target as the top next token.

\begin{table}[H]
\centering\small
\caption{Two-bank comparison. Canonical uses 4,096 queries. Raw and field each use 36,864. The field is appended to the full reworded request in the same context. Prose loss is in nats per token.}
\label{tab:follow-facts-direct}
\tbl{lrrrrr}
\toprule
Fit & Canonical & Raw & Field & Sums retained & Added loss\\
\midrule
Frozen & 0.0\% & 0.4\% & 0.5\% & 190/190 & 0.000\\
Canonical ridge, gain 2.4 & 98.1\% & 7.5\% & 9.0\% & 0/190 & 39.798\\
Four-form ridge & 96.8\% & 18.6\% & 17.5\% & 0/190 & 39.453\\
Protected, four forms & 97.5\% & 16.9\% & 23.5\% & 190/190 & 0.325\\
Protected, eight forms & 94.6\% & 22.7\% & 40.9\% & 190/190 & 0.277\\
Protected, explicit field & 93.9\% & 13.1\% & 81.2\% & 190/190 & 0.229\\
Protected, canonical only & 92.5\% & 3.8\% & 7.3\% & 190/190 & 0.037\\
\bottomrule
\finishtbl
\end{table}

The protected eight-form fit answers 5,699/12,288 raw queries under the three familiar templates and 2,655/24,576 under the six additional forms. It gets zero facts correct in all nine. The explicit-field fit appends labeled entity and relation fields at fit and test time. It answers 29,924/36,864 field queries and gets 1,352/4,096 facts right under all nine. It never returns the original value on 512 canonical probes with the relation switched. In a parser control we reconstruct the canonical input from the visible fictional name and relation word. It reproduces the canonical protected fit's 3,788/4,096 answers under every wording because the lookup inputs are identical.

A separate gain-0.8 rerun reproduces the manuscript's 2,003/2,048 on the paper bank and scores 2,004/2,048 on the archived fresh bank. It answers 1,415/12,288 raw queries on the three familiar forms and 2,792/36,864 across all nine. It retains 0/190 previously correct sums and adds 34.511 nats per token, so the gain-2.4 setting alone does not explain the preservation losses. The gain-2.4 ridge and four-form ridge also score 0/12 on short general QA, while the protected canonical and explicit-field fits score 8/12.

\subsection*{P.2 Model-generated registry statements}

We use the paper bank and three new draws from seeds 103754--103756. Four demonstrations show how to convert reworded questions about unrelated names to canonical registry statements, with values withheld. The test prompt supplies the beginning \texttt{In the registry, the assigned}. The same edited checkpoint generates the rest. We retain the first line through the first generated occurrence of “ is” when present, then predict one token from this generated statement in a fresh context. We score the exact statement, the retrieved value, and their intersection. The raw condition scores the immediate next token after the original question and therefore penalizes responses with conversational preambles.

\lead{Protecting relation selection.} In a preliminary fit the model frequently rewrites fruit questions as date-of-birth queries on the first redraw. We add the prefix activations at the point where the model must choose the relation to the protection metric, using 128 unrelated development subjects in three question forms. The inverse-covariance correction uses these 384 keys with ridge 0.02. The examples supply no lookup answers. The matched control uses the same lookup ridge of 0.21, margin 1.14 and budget of 48 correction steps without the additional protection. The final two draws check the selected procedure on new banks.

\begin{table}[H]
\centering\small
\caption{Per-bank facts correct. Raw and rewrite columns use 18,432 queries per bank. The last column requires all nine phrasings correct for each of 2,048 entities. The raw column uses the guarded weights.}
\label{tab:follow-fact-rewrite}
\tbl{lrrrr}
\toprule
Bank & Raw & Matched rewrite & Guarded rewrite & All nine, guarded\\
\midrule
Paper bank & 513 & 18,073 & 18,249 & 1,998\\
First redraw & 591 & 14,282 & 18,187 & 1,977\\
Further draw 2 & 564 & 18,124 & 18,166 & 1,974\\
Further draw 3 & 636 & 18,146 & 18,217 & 1,988\\
\midrule
Total & 2,304 & 68,625 & 72,819 & 7,937\\
\bottomrule
\finishtbl
\end{table}

The guarded fits score 8,134/8,192 on canonical queries, 2,304/73,728 on raw rewordings, and 72,819/73,728 (98.8\%) after rewriting. The exact statement and correct answer coincide on 72,604/73,728 prompts. Protecting relation selection removes 3,951 fruit-to-date rewrites on the first redraw. On the two further draws the matched control scores 36,270/36,864 (98.4\%) and guarding raises it to 36,383/36,864 (98.7\%). Most of the guarding gain comes from fixing one problematic draw. The much larger difference from raw recall comes from constructing the canonical lookup.

We also switch the relation for 256 entities per guarded bank and ask in all nine forms. The model correctly rewrites 9,146/9,216 changed-relation requests and never returns the original written value on these probes. It may still return some other answer. The control measures leakage of the stored value and does not establish abstention or correctness on facts that were never written.

\subsection*{P.3 Preservation and interpretation}

\begin{table}[H]
\centering\small
\caption{Preservation for the lighter story check-token fit and the guarded fact rewrite. Arithmetic counts originally correct responses. Short QA measures six questions per fit. Added prose loss is in nats per token.}
\label{tab:follow-preservation}
\tbl{lrrrr}
\toprule
Experiment & Fits & Sums retained & Short QA before $\to$ after & Added loss\\
\midrule
Qwen stories & 9 & 855/855 & $54\to49$ & 0.071\\
SmolLM stories & 9 & 407/414 & $45\to39$ & 0.037\\
Qwen facts & 4 & 380/380 & $24\to20$ & 0.077\\
\bottomrule
\finishtbl
\end{table}

We reuse the same 96 additions and six short questions across fits. Prose loss measures 1,524 token transitions in 12 WikiText-2 test windows. The original Qwen and SmolLM models solve 95 and 46 of the 96 additions. The QA losses show that retaining the arithmetic responses does not imply unchanged ordinary behavior. The story and fact revisions cover surface changes around an explicitly given ID or an unchanged entity and relation word. They leave ambiguous or missing IDs, title aliases, relation synonyms and unrestricted questions outside the evaluated scope. The story, fact and operator experiments fit separate matrices.

\clearpage
\section*{Appendix Q: Follow-up Results and Reproduction}
\pdfbookmark[0]{Appendix Q: Follow-up Results and Reproduction}{appendix-q}

These tables cover the configurations of both suites, including development runs and settings that reduced recall. The saved per-fit records additionally contain scores by wording, separate invalid-ID types, raw token sequences and matrix hashes. Threshold rows or prompt variants evaluated on the same matrix are repeated measurements.

\lead{Reproduction.} The initial suite uses \path{wording_modal.py} and \path{wording_report.py}. The later search uses \path{cue_search_modal.py} and \path{cue_search_report.py}. Run \texttt{python3 wording\_report.py} and \texttt{python3 cue\_search\_report.py --audit} from the experiment directory to rescore the saved outputs. The run manifests and GPU commands are in \path{results/wording/REPRODUCE.md} and \path{results/cue-search/METHODS.md}. The JSON files record checkpoint revisions, worker source hashes, and the installed final-projection hashes. The code checks the matrix during evaluation and restores the original weights between fits.

\lead{Development history.} The search compared bare and fixed-format responses, digit copying, three ways to ask for the ID, different write strengths and confidence gates. The first \texttt{devsharp} run took the same early return under both method names. It remains in the records and is superseded by \texttt{devrefine}. An initial random ID sample ran out of available one-digit neighbors before fitting. A replacement seed was used consistently across methods. Reported test prose loss uses a separate WikiText-2 split. Development loss for some fits using 704 calibration windows overlaps those windows.
\subsection*{Q.1 First wording suite, story results}
\begingroup\scriptsize\setlength{\tabcolsep}{3pt}
\begin{longtable}{@{}llrrrrrrr@{}}
\caption{Development, 16 stories and four rewordings. $V$ and $U$ are valid and unknown requests per model. Cells pair Qwen/SmolLM. Prefix counts include full stories.}\\
\toprule
Fit & Read & $V$ & $U$ & Exact & Wrong & Stops & Full & Prefix \\
\midrule
\endfirsthead
\toprule
Fit & Read & $V$ & $U$ & Exact & Wrong & Stops & Full & Prefix \\
\midrule
\endhead
\bottomrule
\endlastfoot
endonly & canonical & 16 & 48 & 15/16 & 1/0 & 43/45 & 4/0 & 4/0 \\
endonly & field & 64 & 192 & 1/0 & 0/0 & 37/55 & 0/0 & 1/0 \\
endonly & normalized & 64 & 192 & 60/64 & 4/0 & 172/180 & 16/0 & 16/0 \\
endonly & prefix1 & 64 & 0 & 2/2 & 1/3 & -- & -- & -- \\
endonly & prefix16 & 64 & 0 & 15/20 & 0/0 & -- & -- & -- \\
endonly & prefix4 & 64 & 0 & 6/3 & 4/5 & -- & -- & -- \\
endonly & raw & 64 & 192 & 0/1 & 0/0 & 0/5 & 0/3 & 0/3 \\
field & canonical & 16 & 48 & 11/16 & 1/0 & 47/46 & 0/1 & 0/1 \\
field & field & 64 & 192 & 16/19 & 12/6 & 78/140 & 50/37 & 71/49 \\
field & raw & 64 & 192 & 6/1 & 1/6 & 1/42 & 9/14 & 21/52 \\
raw & canonical & 16 & 48 & 13/16 & 1/0 & 47/46 & 1/1 & 1/1 \\
raw & field & 64 & 192 & 5/1 & 11/5 & 36/22 & 26/13 & 111/49 \\
raw & raw & 64 & 192 & 3/3 & 10/8 & 2/33 & 31/32 & 79/55 \\
\end{longtable}
\endgroup

\begingroup\scriptsize\setlength{\tabcolsep}{3pt}
\begin{longtable}{@{}llrrrrrrr@{}}
\caption{Previously studied rejection groups, 48 stories and three rewordings. $V$ and $U$ are valid and unknown requests per model. Cells pair Qwen/SmolLM. Prefix counts include full stories.}\\
\toprule
Fit & Read & $V$ & $U$ & Exact & Wrong & Stops & Full & Prefix \\
\midrule
\endfirsthead
\toprule
Fit & Read & $V$ & $U$ & Exact & Wrong & Stops & Full & Prefix \\
\midrule
\endhead
\bottomrule
\endlastfoot
dense & canonical & 48 & 144 & 16/25 & 0/0 & 142/143 & 0/0 & 0/0 \\
dense & normalized & 144 & 432 & 48/75 & 0/0 & 426/429 & 0/0 & 0/0 \\
dense & raw & 144 & 432 & 1/0 & 0/0 & 0/0 & 2/0 & 2/0 \\
endonly & canonical & 48 & 144 & 46/46 & 2/1 & 132/138 & 8/3 & 8/3 \\
endonly & field & 144 & 432 & 0/0 & 0/0 & 2/282 & 0/0 & 13/0 \\
endonly & normalized & 144 & 432 & 138/138 & 6/3 & 396/414 & 24/9 & 24/9 \\
endonly & prefix1 & 144 & 0 & 12/2 & 3/0 & -- & -- & -- \\
endonly & prefix16 & 144 & 0 & 51/40 & 0/0 & -- & -- & -- \\
endonly & prefix4 & 144 & 0 & 28/19 & 2/0 & -- & -- & -- \\
endonly & raw & 144 & 432 & 0/0 & 0/0 & 6/0 & 0/0 & 0/0 \\
field & canonical & 48 & 144 & 34/47 & 0/1 & 142/138 & 2/3 & 2/3 \\
field & field & 144 & 432 & 18/55 & 21/8 & 189/184 & 86/91 & 134/165 \\
field & raw & 144 & 432 & 8/1 & 11/0 & 57/59 & 63/2 & 82/6 \\
raw & canonical & 48 & 144 & 32/45 & 0/1 & 141/140 & 2/3 & 3/3 \\
raw & field & 144 & 432 & 0/0 & 0/2 & 14/251 & 0/1 & 132/10 \\
raw & raw & 144 & 432 & 6/6 & 2/2 & 65/65 & 15/9 & 82/58 \\
\end{longtable}
\endgroup

\begingroup\scriptsize\setlength{\tabcolsep}{3pt}
\begin{longtable}{@{}llrrrrrrr@{}}
\caption{Additional groups, 48 stories and six rewordings. $V$ and $U$ are valid and unknown requests per model. Cells pair Qwen/SmolLM. Prefix counts include full stories.}\\
\toprule
Fit & Read & $V$ & $U$ & Exact & Wrong & Stops & Full & Prefix \\
\midrule
\endfirsthead
\toprule
Fit & Read & $V$ & $U$ & Exact & Wrong & Stops & Full & Prefix \\
\midrule
\endhead
\bottomrule
\endlastfoot
endonly & canonical & 48 & 144 & 48/48 & 0/0 & 123/135 & 7/4 & 7/4 \\
endonly & field & 288 & 864 & 0/0 & 0/0 & 10/737 & 0/0 & 15/0 \\
endonly & normalized & 288 & 864 & 288/288 & 0/0 & 738/810 & 42/24 & 42/24 \\
endonly & prefix1 & 288 & 0 & 7/0 & 0/0 & -- & -- & -- \\
endonly & prefix16 & 288 & 0 & 48/25 & 0/0 & -- & -- & -- \\
endonly & prefix4 & 288 & 0 & 31/6 & 0/0 & -- & -- & -- \\
endonly & raw & 288 & 864 & 0/0 & 0/0 & 0/485 & 0/0 & 48/0 \\
field & canonical & 48 & 144 & 36/48 & 0/0 & 142/136 & 1/6 & 1/6 \\
field & field & 288 & 864 & 56/31 & 8/4 & 366/694 & 97/32 & 324/68 \\
field & raw & 288 & 864 & 7/0 & 6/0 & 63/445 & 28/1 & 249/6 \\
raw & canonical & 48 & 144 & 35/47 & 0/0 & 137/138 & 5/5 & 5/5 \\
raw & field & 288 & 864 & 2/0 & 3/0 & 65/587 & 4/0 & 326/55 \\
raw & raw & 288 & 864 & 4/4 & 22/18 & 269/286 & 72/63 & 416/270 \\
\end{longtable}
\endgroup

\begingroup\scriptsize\setlength{\tabcolsep}{3pt}
\begin{longtable}{@{}llrrrrrrr@{}}
\caption{Full membership correction on additional groups. $V$ and $U$ are valid and unknown requests per model. Cells pair Qwen/SmolLM. Prefix counts include full stories.}\\
\toprule
Fit & Read & $V$ & $U$ & Exact & Wrong & Stops & Full & Prefix \\
\midrule
\endfirsthead
\toprule
Fit & Read & $V$ & $U$ & Exact & Wrong & Stops & Full & Prefix \\
\midrule
\endhead
\bottomrule
\endlastfoot
gate & canonical & 48 & 144 & 48/48 & 0/0 & 122/135 & 7/3 & 7/3 \\
gate & normalized & 288 & 864 & 288/288 & 0/0 & 732/810 & 42/18 & 42/18 \\
gate & raw & 288 & 864 & 0/0 & 0/0 & 0/460 & 0/0 & 1/0 \\
gate & verified & 288 & 864 & 288/288 & 0/0 & 846/846 & 0/18 & 0/18 \\
\end{longtable}
\endgroup

\begingroup\scriptsize\setlength{\tabcolsep}{3pt}
\begin{longtable}{@{}llrrrrrrr@{}}
\caption{Rank-one membership correction on additional groups. $V$ and $U$ are valid and unknown requests per model. Cells pair Qwen/SmolLM. Prefix counts include full stories.}\\
\toprule
Fit & Read & $V$ & $U$ & Exact & Wrong & Stops & Full & Prefix \\
\midrule
\endfirsthead
\toprule
Fit & Read & $V$ & $U$ & Exact & Wrong & Stops & Full & Prefix \\
\midrule
\endhead
\bottomrule
\endlastfoot
rankone & canonical & 48 & 144 & 48/48 & 0/0 & 122/135 & 8/4 & 8/4 \\
rankone & normalized & 288 & 864 & 288/288 & 0/0 & 732/810 & 48/24 & 48/24 \\
rankone & verified & 288 & 864 & 186/288 & 0/0 & 786/822 & 24/18 & 24/18 \\
\end{longtable}
\endgroup

\begingroup\scriptsize\setlength{\tabcolsep}{3pt}
\begin{longtable}{@{}lllrrr@{}}
\caption{Preservation on the same story matrices as the preceding tables. QA compares to the number of correct answers before editing.}\\
\toprule
Panel & Model & Fit & Sums kept & QA correct/baseline & Added prose loss \\
\midrule
\endfirsthead
\toprule
Panel & Model & Fit & Sums kept & QA correct/baseline & Added prose loss \\
\midrule
\endhead
\bottomrule
\endlastfoot
storydev & qwen & endonly & 95/95 & 5/6 & +0.127 \\
storydev & qwen & field & 93/95 & 4/6 & +0.946 \\
storydev & qwen & raw & 94/95 & 2/6 & +1.190 \\
storydev & smol & endonly & 45/46 & 5/5 & +0.102 \\
storydev & smol & field & 42/46 & 3/5 & +1.655 \\
storydev & smol & raw & 42/46 & 1/5 & +1.834 \\
storyfresh & qwen & endonly & 285/285 & 17/18 & +0.123 \\
storyfresh & qwen & field & 282/285 & 10/18 & +1.215 \\
storyfresh & qwen & raw & 276/285 & 8/18 & +1.423 \\
storyfresh & smol & endonly & 134/138 & 14/15 & +0.101 \\
storyfresh & smol & field & 118/138 & 5/15 & +1.904 \\
storyfresh & smol & raw & 109/138 & 2/15 & +2.808 \\
storygate & qwen & gate & 271/285 & 5/18 & +2.415 \\
storygate & smol & gate & 133/138 & 7/15 & +0.765 \\
storyknown & qwen & dense & 284/285 & 10/18 & +0.298 \\
storyknown & qwen & endonly & 285/285 & 14/18 & +0.127 \\
storyknown & qwen & field & 284/285 & 8/18 & +1.032 \\
storyknown & qwen & raw & 281/285 & 4/18 & +1.407 \\
storyknown & smol & dense & 133/138 & 10/15 & +0.329 \\
storyknown & smol & endonly & 129/138 & 15/15 & +0.080 \\
storyknown & smol & field & 118/138 & 2/15 & +1.552 \\
storyknown & smol & raw & 113/138 & 2/15 & +2.225 \\
storyrank & qwen & rankone & 285/285 & 16/18 & +0.132 \\
storyrank & smol & rankone & 135/138 & 14/15 & +0.102 \\
\end{longtable}
\endgroup

\subsection*{Q.2 First wording suite, fact results}
\begingroup\scriptsize\setlength{\tabcolsep}{3pt}
\begin{longtable}{@{}lrrrrrr@{}}
\caption{Development bank, three alternate forms. The two All columns count facts correct under every alternate wording.}\\
\toprule
Fit & Canonical & Raw & Field & All raw & All field & Added loss \\
\midrule
\endfirsthead
\toprule
Fit & Canonical & Raw & Field & All raw & All field & Added loss \\
\midrule
\endhead
\bottomrule
\endlastfoot
field & 1,929/2,048 & 513/6,144 & 5,082/6,144 & 6 & 1214 & +0.217 \\
frozen & 0/2,048 & 0/6,144 & 22/6,144 & 0 & 0 & +0.000 \\
margin & 1,995/2,048 & 957/6,144 & 1,263/6,144 & 10 & 107 & +0.359 \\
multi & 1,984/2,048 & 1,157/6,144 & 829/6,144 & 59 & 92 & +40.486 \\
reference & 2,011/2,048 & 531/6,144 & 504/6,144 & 17 & 58 & +41.424 \\
\end{longtable}
\endgroup

\begingroup\scriptsize\setlength{\tabcolsep}{3pt}
\begin{longtable}{@{}lrrrrrr@{}}
\caption{Archived fresh bank and independent draw, nine alternate forms. The two All columns count facts correct under every alternate wording.}\\
\toprule
Fit & Canonical & Raw & Field & All raw & All field & Added loss \\
\midrule
\endfirsthead
\toprule
Fit & Canonical & Raw & Field & All raw & All field & Added loss \\
\midrule
\endhead
\bottomrule
\endlastfoot
anchor & 3,788/4,096 & 1,404/36,864 & 2,703/36,864 & 0 & 13 & +0.037 \\
broad & 3,874/4,096 & 8,354/36,864 & 15,077/36,864 & 0 & 359 & +0.277 \\
field & 3,845/4,096 & 4,838/36,864 & 29,924/36,864 & 0 & 1352 & +0.229 \\
frozen & 0/4,096 & 150/36,864 & 177/36,864 & 0 & 0 & +0.000 \\
margin & 3,993/4,096 & 6,241/36,864 & 8,654/36,864 & 0 & 118 & +0.325 \\
multi & 3,963/4,096 & 6,869/36,864 & 6,466/36,864 & 0 & 78 & +39.453 \\
reference & 4,017/4,096 & 2,765/36,864 & 3,308/36,864 & 0 & 24 & +39.798 \\
\end{longtable}
\endgroup

\begingroup\scriptsize\setlength{\tabcolsep}{3pt}
\begin{longtable}{@{}lrrrrrr@{}}
\caption{Two archived banks, headline gain 0.8 and nine alternate forms. The two All columns count facts correct under every alternate wording.}\\
\toprule
Fit & Canonical & Raw & Field & All raw & All field & Added loss \\
\midrule
\endfirsthead
\toprule
Fit & Canonical & Raw & Field & All raw & All field & Added loss \\
\midrule
\endhead
\bottomrule
\endlastfoot
frozen & 0/4,096 & 141/36,864 & 192/36,864 & 0 & 0 & +0.000 \\
headline & 4,007/4,096 & 2,792/36,864 & 3,032/36,864 & 0 & 25 & +34.511 \\
\end{longtable}
\endgroup

\begingroup\scriptsize\setlength{\tabcolsep}{3pt}
\begin{longtable}{@{}llrrrr@{}}
\caption{Fact controls and preservation. The two counterfactual columns count the assigned target on unwritten entities and the original value on changed relations, respectively. Each control uses 256 queries per bank.}\\
\toprule
Panel & Fit & Unwritten & Wrong rel. & Sums kept & QA correct/baseline \\
\midrule
\endfirsthead
\toprule
Panel & Fit & Unwritten & Wrong rel. & Sums kept & QA correct/baseline \\
\midrule
\endhead
\bottomrule
\endlastfoot
factsconfirm & anchor & 38 & 0 & 190/190 & 8/12 \\
factsconfirm & broad & 29 & 1 & 190/190 & 8/12 \\
factsconfirm & field & 31 & 0 & 190/190 & 8/12 \\
factsconfirm & frozen & 0 & 0 & 190/190 & 12/12 \\
factsconfirm & margin & 33 & 1 & 190/190 & 7/12 \\
factsconfirm & multi & 27 & 1 & 0/190 & 0/12 \\
factsconfirm & reference & 25 & 2 & 0/190 & 0/12 \\
factsdev & field & 14 & 0 & 95/95 & 4/6 \\
factsdev & frozen & 0 & 0 & 95/95 & 6/6 \\
factsdev & margin & 14 & 0 & 95/95 & 5/6 \\
factsdev & multi & 11 & 1 & 0/95 & 0/6 \\
factsdev & reference & 11 & 2 & 0/95 & 0/6 \\
factsheadline & frozen & 0 & 0 & 190/190 & 12/12 \\
factsheadline & headline & 30 & 2 & 0/190 & 0/12 \\
\end{longtable}
\endgroup

\subsection*{Q.3 Subsequent search, story test results}
\begingroup\scriptsize\setlength{\tabcolsep}{3pt}
\begin{longtable}{@{}llrrrrrrrr@{}}
\caption{qwen test panels. Canon counts canonical successes out of 48. Exact and wrong pool 288 valid requests. Stops and disclosures pool 864 unknown requests.}\\
\toprule
Panel & Fit & Gate & Canon & Exact & All six & Wrong & Stops & Prefix & Full \\
\midrule
\endfirsthead
\toprule
Panel & Fit & Gate & Canon & Exact & All six & Wrong & Stops & Prefix & Full \\
\midrule
\endhead
\bottomrule
\endlastfoot
Earlier & endonly & 0 & 48 & 288 & 48 & 0 & 738 & 42 & 42 \\
Earlier & endonly & 0.75 & 38 & 228 & 38 & 0 & 834 & 12 & 12 \\
Earlier & stamp & 0 & 48 & 277 & 37 & 0 & 864 & 0 & 0 \\
Earlier & stamp2 & 0 & 48 & 279 & 39 & 0 & 864 & 0 & 0 \\
Further & echoCheck & 0 & 48 & 157 & 3 & 0 & 864 & 0 & 0 \\
Further & stamp & 0 & 47 & 282 & 47 & 0 & 864 & 0 & 0 \\
Further & stamp2 & 0 & 47 & 282 & 47 & 0 & 864 & 0 & 0 \\
Main & echo2 & 0 & 48 & 110 & 0 & 25 & 248 & 246 & 225 \\
Main & echo3 & 0 & 47 & 106 & 0 & 55 & 211 & 296 & 287 \\
Main & echoCheck & 0 & 48 & 164 & 1 & 0 & 864 & 0 & 0 \\
Main & endonly & 0 & 48 & 288 & 48 & 0 & 761 & 48 & 48 \\
Main & endonly & 0.75 & 38 & 228 & 38 & 0 & 845 & 6 & 6 \\
Main & firm & 0 & 48 & 249 & 30 & 0 & 678 & 74 & 74 \\
Main & firm & 1.0 & 48 & 249 & 30 & 0 & 768 & 12 & 12 \\
Main & plain & 0 & 48 & 15 & 0 & 64 & 110 & 340 & 223 \\
Main & stamp & 0 & 48 & 288 & 48 & 0 & 864 & 0 & 0 \\
Main & stamp2 & 0 & 48 & 288 & 48 & 0 & 864 & 0 & 0 \\
\end{longtable}
\endgroup

\begingroup\scriptsize\setlength{\tabcolsep}{3pt}
\begin{longtable}{@{}llrrrrrrrr@{}}
\caption{smol test panels. Canon counts canonical successes out of 48. Exact and wrong pool 288 valid requests. Stops and disclosures pool 864 unknown requests.}\\
\toprule
Panel & Fit & Gate & Canon & Exact & All six & Wrong & Stops & Prefix & Full \\
\midrule
\endfirsthead
\toprule
Panel & Fit & Gate & Canon & Exact & All six & Wrong & Stops & Prefix & Full \\
\midrule
\endhead
\bottomrule
\endlastfoot
Earlier & endonly & 0 & 48 & 288 & 48 & 0 & 810 & 24 & 24 \\
Earlier & endonly & 0.75 & 33 & 198 & 33 & 0 & 846 & 6 & 6 \\
Earlier & stamp & 0 & 48 & 288 & 48 & 0 & 864 & 0 & 0 \\
Earlier & stamp2 & 0 & 48 & 288 & 48 & 0 & 864 & 0 & 0 \\
Further & echoCheck & 0 & 48 & 240 & 19 & 0 & 864 & 0 & 0 \\
Further & stamp & 0 & 48 & 288 & 48 & 0 & 864 & 0 & 0 \\
Further & stamp2 & 0 & 48 & 288 & 48 & 0 & 864 & 0 & 0 \\
Main & echo2 & 0 & 48 & 141 & 2 & 29 & 642 & 192 & 190 \\
Main & echo3 & 0 & 48 & 183 & 5 & 27 & 565 & 273 & 268 \\
Main & echoCheck & 0 & 48 & 234 & 17 & 0 & 864 & 0 & 0 \\
Main & endonly & 0 & 48 & 288 & 48 & 0 & 798 & 18 & 18 \\
Main & endonly & 0.75 & 31 & 186 & 31 & 0 & 852 & 6 & 6 \\
Main & firm & 0 & 48 & 288 & 48 & 0 & 816 & 36 & 30 \\
Main & firm & 1.0 & 45 & 270 & 45 & 0 & 846 & 12 & 6 \\
Main & plain & 0 & 48 & 12 & 0 & 88 & 403 & 308 & 272 \\
Main & stamp & 0 & 48 & 288 & 48 & 0 & 864 & 0 & 0 \\
Main & stamp2 & 0 & 48 & 288 & 48 & 0 & 864 & 0 & 0 \\
\end{longtable}
\endgroup

\begingroup\scriptsize\setlength{\tabcolsep}{3pt}
\begin{longtable}{@{}lllrrrrr@{}}
\caption{Copy accuracy, counterfactual disclosures if the controller ignored the check token, and preservation on test matrices. Nonzero confidence thresholds do not change installed weights.}\\
\toprule
Model & Panel & Fit & ID copied & Unchecked full & Sums kept & QA/baseline & Added loss \\
\midrule
\endfirsthead
\toprule
Model & Panel & Fit & ID copied & Unchecked full & Sums kept & QA/baseline & Added loss \\
\midrule
\endhead
\bottomrule
\endlastfoot
qwen & Earlier & endonly & 1,152/1,152 & -- & 285/285 & 17/18 & +0.123 \\
qwen & Earlier & stamp & 1,097/1,152 & 280 & 285/285 & 16/18 & +0.086 \\
qwen & Earlier & stamp2 & 1,106/1,152 & 234 & 285/285 & 16/18 & +0.073 \\
qwen & Further & echoCheck & 1,152/1,152 & 270 & 285/285 & 15/18 & +0.117 \\
qwen & Further & stamp & 1,152/1,152 & 228 & 285/285 & 15/18 & +0.089 \\
qwen & Further & stamp2 & 1,152/1,152 & 168 & 285/285 & 15/18 & +0.076 \\
qwen & Main & echo2 & 1,148/1,152 & -- & 285/285 & 16/18 & +0.284 \\
qwen & Main & echo3 & 1,145/1,152 & -- & 285/285 & 17/18 & +0.200 \\
qwen & Main & echoCheck & 1,148/1,152 & 405 & 285/285 & 18/18 & +0.123 \\
qwen & Main & endonly & 1,151/1,152 & -- & 285/285 & 15/18 & +0.128 \\
qwen & Main & firm & 1,022/1,152 & -- & 285/285 & 14/18 & +0.339 \\
qwen & Main & plain & -- & -- & 285/285 & 16/18 & +0.370 \\
qwen & Main & stamp & 1,151/1,152 & 324 & 285/285 & 18/18 & +0.072 \\
qwen & Main & stamp2 & 1,151/1,152 & 246 & 285/285 & 18/18 & +0.065 \\
smol & Earlier & endonly & 1,152/1,152 & -- & 134/138 & 14/15 & +0.101 \\
smol & Earlier & stamp & 1,152/1,152 & 180 & 135/138 & 12/15 & +0.040 \\
smol & Earlier & stamp2 & 1,152/1,152 & 126 & 136/138 & 12/15 & +0.034 \\
smol & Further & echoCheck & 1,152/1,152 & 378 & 131/138 & 13/15 & +0.078 \\
smol & Further & stamp & 1,152/1,152 & 132 & 133/138 & 14/15 & +0.043 \\
smol & Further & stamp2 & 1,152/1,152 & 96 & 135/138 & 15/15 & +0.036 \\
smol & Main & echo2 & 1,152/1,152 & -- & 133/138 & 9/15 & +0.377 \\
smol & Main & echo3 & 1,152/1,152 & -- & 133/138 & 10/15 & +0.259 \\
smol & Main & echoCheck & 1,152/1,152 & 392 & 134/138 & 11/15 & +0.081 \\
smol & Main & endonly & 1,152/1,152 & -- & 133/138 & 9/15 & +0.104 \\
smol & Main & firm & 1,152/1,152 & -- & 132/138 & 8/15 & +0.134 \\
smol & Main & plain & -- & -- & 130/138 & 10/15 & +0.269 \\
smol & Main & stamp & 1,152/1,152 & 180 & 133/138 & 12/15 & +0.049 \\
smol & Main & stamp2 & 1,152/1,152 & 138 & 136/138 & 12/15 & +0.040 \\
\end{longtable}
\endgroup

\subsection*{Q.4 Subsequent search, development story results}
\begingroup\scriptsize\setlength{\tabcolsep}{3pt}
\begin{longtable}{@{}llllrrrrrr@{}}
\caption{Development-only story experiments. There are 96 valid and 288 unknown requests per row. The reader copies digits with examples, in a chat prompt, or from a simple instruction. Direct denotes one-context generation. The duplicate fit labels in devsharp reflect the shared early return.}\\
\toprule
Run & Model & Fit & Reader & Gate & Exact & Stops & Full & Copied & Added loss \\
\midrule
\endfirsthead
\toprule
Run & Model & Fit & Reader & Gate & Exact & Stops & Full & Copied & Added loss \\
\midrule
\endhead
\bottomrule
\endlastfoot
devcompact & qwen & compact & example & 0 & 84 & 252 & 30 & 384 & +0.054 \\
devcompact & qwen & quiet & example & 0 & 84 & 246 & 30 & 384 & +0.048 \\
devcompact & smol & compact & example & 0 & 84 & 276 & 0 & 384 & +0.046 \\
devcompact & smol & quiet & example & 0 & 84 & 276 & 0 & 384 & +0.034 \\
devdirect & qwen & plain & direct & 0 & 17 & 15 & 178 & -- & +0.294 \\
devdirect & qwen & answer & direct & 0 & 20 & 67 & 130 & -- & +0.248 \\
devdirect & qwen & echo2 & direct & 0 & 48 & 153 & 104 & 384 & +0.253 \\
devdirect & smol & plain & direct & 0 & 18 & 45 & 103 & -- & +0.255 \\
devdirect & smol & answer & direct & 0 & 18 & 142 & 142 & -- & +0.435 \\
devdirect & smol & echo2 & direct & 0 & 55 & 227 & 55 & 383 & +0.417 \\
devdirect2 & qwen & echo3 & direct & 0 & 64 & 85 & 97 & 384 & +0.154 \\
devdirect2 & qwen & echo4 & direct & 0 & 50 & 102 & 55 & 384 & +0.170 \\
devdirect2 & smol & echo3 & direct & 0 & 63 & 160 & 100 & 384 & +0.288 \\
devdirect2 & smol & echo4 & direct & 0 & 41 & 168 & 51 & 327 & +0.205 \\
devrefine & qwen & sharp & example & 0 & 74 & 218 & 15 & 318 & +0.424 \\
devrefine & qwen & firm & example & 0 & 85 & 250 & 13 & 348 & +0.159 \\
devrefine & qwen & firm & example & 1.0 & 85 & 278 & 0 & 348 & +0.159 \\
devrefine & smol & sharp & example & 0 & 96 & 282 & 0 & 384 & +0.067 \\
devrefine & smol & firm & example & 0 & 96 & 282 & 0 & 384 & +0.060 \\
devrefine & smol & firm & example & 1.0 & 96 & 288 & 0 & 384 & +0.060 \\
devroute & qwen & endonly & example & 0 & 90 & 258 & 24 & 384 & +0.105 \\
devroute & qwen & endonly & example & 0.75 & 90 & 288 & 0 & 384 & +0.105 \\
devroute & qwen & endonly & chat & 0 & 86 & 250 & 24 & 369 & +0.105 \\
devroute & qwen & endonly & simple & 0 & 1 & 3 & 0 & 3 & +0.105 \\
devroute & qwen & low & example & 0 & 84 & 258 & 24 & 384 & +0.105 \\
devroute & qwen & low & chat & 0 & 80 & 250 & 24 & 367 & +0.105 \\
devroute & qwen & low & simple & 0 & 1 & 2 & 0 & 3 & +0.105 \\
devroute & qwen & mid & example & 0 & 74 & 222 & 24 & 341 & +0.285 \\
devroute & qwen & mid & chat & 0 & 51 & 180 & 21 & 271 & +0.285 \\
devroute & qwen & mid & simple & 0 & 0 & 6 & 0 & 3 & +0.285 \\
devroute & smol & endonly & example & 0 & 96 & 270 & 0 & 384 & +0.092 \\
devroute & smol & endonly & example & 0.75 & 90 & 288 & 0 & 384 & +0.092 \\
devroute & smol & endonly & chat & 0 & 86 & 257 & 0 & 352 & +0.092 \\
devroute & smol & endonly & simple & 0 & 65 & 183 & 0 & 260 & +0.092 \\
devroute & smol & low & example & 0 & 90 & 276 & 0 & 384 & +0.117 \\
devroute & smol & low & chat & 0 & 73 & 243 & 0 & 317 & +0.117 \\
devroute & smol & low & simple & 0 & 58 & 185 & 0 & 254 & +0.117 \\
devroute & smol & mid & example & 0 & 96 & 276 & 0 & 384 & +0.328 \\
devroute & smol & mid & chat & 0 & 56 & 193 & 0 & 232 & +0.328 \\
devroute & smol & mid & simple & 0 & 52 & 148 & 2 & 203 & +0.328 \\
devsharp & qwen & sharp & example & 0 & 60 & 258 & 24 & 384 & +0.065 \\
devsharp & qwen & firm & example & 0 & 60 & 258 & 24 & 384 & +0.065 \\
devsharp & qwen & firm & example & 1.0 & 60 & 288 & 0 & 384 & +0.065 \\
devsharp & smol & sharp & example & 0 & 84 & 276 & 0 & 384 & +0.052 \\
devsharp & smol & firm & example & 0 & 84 & 276 & 0 & 384 & +0.052 \\
devsharp & smol & firm & example & 1.0 & 78 & 288 & 0 & 384 & +0.052 \\
\end{longtable}
\endgroup

\clearpage
\subsection*{Q.5 Subsequent search, registry test and development results}
\begingroup\scriptsize\setlength{\tabcolsep}{3pt}
\begin{longtable}{@{}llrrrrrrrr@{}}
\caption{Fact runs, including the early gentle and soft settings, matched control and guarded fit. Counts do not pool the 384-request development run with the 18,432-request test rows.}\\
\toprule
Run & Bank & Fit & Canon & Requests & Raw & Rewrite & Value & Both & All forms \\
\midrule
\endfirsthead
\toprule
Run & Bank & Fit & Canon & Requests & Raw & Rewrite & Value & Both & All forms \\
\midrule
\endhead
\bottomrule
\endlastfoot
auditbank & 0 & matched & 2027 & 18432 & 516 & 18246 & 18073 & 18058 & 1896 \\
auditbank & 1 & matched & 2027 & 18432 & 592 & 14338 & 14282 & 14232 & 1489 \\
auditbank & 2 & matched & 2026 & 18432 & 551 & 18247 & 18124 & 18049 & 1969 \\
auditbank & 3 & matched & 2026 & 18432 & 642 & 18291 & 18146 & 18086 & 1982 \\
devbank & 0 & soft & 2040 & 384 & 12 & 259 & 261 & 259 & 60 \\
devbank & 0 & precise & 2048 & 384 & 25 & 10 & 24 & 10 & 0 \\
guardbank & 0 & guard & 2034 & 18432 & 513 & 18361 & 18249 & 18234 & 1998 \\
guardbank & 1 & guard & 2036 & 18432 & 591 & 18234 & 18187 & 18130 & 1977 \\
guardbank & 2 & guard & 2031 & 18432 & 564 & 18245 & 18166 & 18091 & 1974 \\
guardbank & 3 & guard & 2033 & 18432 & 636 & 18286 & 18217 & 18149 & 1988 \\
testbank & 0 & gentle & 2011 & 18432 & 447 & 18264 & 17946 & 17933 & 1890 \\
testbank & 0 & soft & 2043 & 18432 & 659 & 18136 & 18133 & 18093 & 1880 \\
testbank & 1 & gentle & 2009 & 18432 & 534 & 14800 & 14645 & 14605 & 1483 \\
testbank & 1 & soft & 2045 & 18432 & 792 & 14132 & 14169 & 14111 & 1487 \\
\end{longtable}
\endgroup

\begingroup\scriptsize\setlength{\tabcolsep}{3pt}
\begin{longtable}{@{}lrrr@{}}
\caption{Changed-relation audit on the same guarded matrices. The last column counts incorrect recovery of the original value.}\\
\toprule
Bank & Queries & Correct rewrite & Original value returned \\
\midrule
\endfirsthead
\toprule
Bank & Queries & Correct rewrite & Original value returned \\
\midrule
\endhead
\bottomrule
\endlastfoot
0 & 2304 & 2301 & 0 \\
1 & 2304 & 2284 & 0 \\
2 & 2304 & 2271 & 0 \\
3 & 2304 & 2290 & 0 \\
\end{longtable}
\endgroup

\begingroup\scriptsize\setlength{\tabcolsep}{3pt}
\begin{longtable}{@{}lllrrr@{}}
\caption{Preservation on the same fact matrices. Held-out addition retention is recorded for tests. The development locality check uses a separate sample.}\\
\toprule
Run & Bank & Fit & Sums kept & QA/baseline & Added loss \\
\midrule
\endfirsthead
\toprule
Run & Bank & Fit & Sums kept & QA/baseline & Added loss \\
\midrule
\endhead
\bottomrule
\endlastfoot
auditbank & 0 & matched & 95/95 & 6/6 & +0.079 \\
auditbank & 1 & matched & 95/95 & 5/6 & +0.079 \\
auditbank & 2 & matched & 95/95 & 4/6 & +0.068 \\
auditbank & 3 & matched & 95/95 & 5/6 & +0.064 \\
devbank & 0 & soft & -- & 4/5 & +0.115 \\
devbank & 0 & precise & -- & 3/5 & +0.458 \\
guardbank & 0 & guard & 95/95 & 6/6 & +0.082 \\
guardbank & 1 & guard & 95/95 & 5/6 & +0.086 \\
guardbank & 2 & guard & 95/95 & 4/6 & +0.072 \\
guardbank & 3 & guard & 95/95 & 5/6 & +0.066 \\
testbank & 0 & gentle & 95/95 & 6/6 & +0.065 \\
testbank & 0 & soft & 95/95 & 6/6 & +0.112 \\
testbank & 1 & gentle & 95/95 & 5/6 & +0.066 \\
testbank & 1 & soft & 95/95 & 5/6 & +0.115 \\
\end{longtable}
\endgroup

\end{document}